\RequirePackage{fix-cm}
\documentclass[a4paper]{onethree}
\usepackage{enumitem,float,needspace,multicol}
\usepackage{flexpt-layout}
\usepackage{amsmath,amssymb,mathtools,amsthm}
\usepackage{mathrsfs}
\usepackage{bm}
\usepackage{booktabs,tabularx,array,longtable}
\usepackage{colortbl}
\definecolor{tableheader}{HTML}{F3F4F5}
\definecolor{tablesection}{HTML}{EDEFF1}
\definecolor{tableours}{HTML}{E4F1FA}
\definecolor{tableline}{HTML}{202020}
\newcolumntype{O}{>{\columncolor{tableours}}c}
\newcolumntype{N}{>{\columncolor{tableours}}r}
\newcolumntype{F}{>{\raggedleft\arraybackslash}X}
\newcolumntype{G}{>{\centering\arraybackslash}X}
\newcolumntype{U}{>{\columncolor{tableours}\raggedleft\arraybackslash}X}
\newcolumntype{Q}{>{\columncolor{tableours}\centering\arraybackslash}X}
\arrayrulecolor{tableline}

\usepackage{algorithm}
\usepackage{algpseudocode}
\newcommand{\R}{\mathbb R}
\newcommand{\SE}{\mathrm{SE}}

\newcommand{\tr}{\operatorname{tr}}
\newcommand{\diag}{\operatorname{diag}}
\newcommand{\KNN}{\operatorname{KNN}}
\newcommand{\bx}{\bm x}
\newcommand{\bz}{\bm z}
\newcommand{\br}{\bm r}
\newcommand{\bn}{\bm n}
\newcommand{\bu}{\bm u}
\newcommand{\bv}{\bm v}

\newcommand{\bg}{\bm g}
\newcommand{\bc}{\bm c}
\newcommand{\bxi}{\bm\xi}
\newcommand{\bomega}{\bm\omega}

\newcommand{\bzeta}{\bm\zeta}
\newcommand{\calM}{\mathcal M}

\newcommand{\dd}{\mathrm d}

\newtheorem{lemma}{Lemma}
\theoremstyle{remark}

\hypersetup{pdftitle={Finite-Patch CVO for Sampling-Aware Local Point Cloud Registration},pdfauthor={Qinghe Liu, Shuai Zhang, Yuhang Yan, Qingyu Li}}
\begin{document}
\noindent\includegraphics[width=59mm]{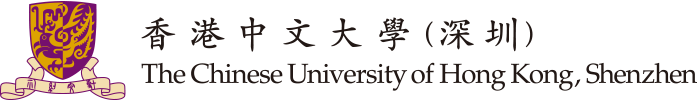}\par
\vspace{5pt}
{\color{onethreeblue}\hrule height .5pt}
\vspace{13pt}
\begin{center}
{\sffamily\fontsize{19}{22}\selectfont
Finite-Patch CVO for Sampling-Aware\\
Local Point Cloud Registration\par}
\vspace{12pt}
{\sffamily\fontsize{10}{12}\selectfont
Qinghe Liu$^{1,*}$\quad Shuai Zhang$^{2,*}$\quad
Yuhang Yan$^1$\quad Qingyu Li$^{1,\dagger}$\par}
\vspace{7pt}
{\fontfamily{bytesansmedium}\fontsize{9}{11.5}\selectfont
$^1$The Chinese University of Hong Kong, Shenzhen\\
$^2$The Hong Kong University of Science and Technology (Guangzhou)\par}
\vspace{5pt}
{\fontsize{8.6}{11}\selectfont $^*$Equal contribution.\quad
$^\dagger$Corresponding author.\\[2pt]
\href{mailto:qingheliu@link.cuhk.edu.cn}{qingheliu@link.cuhk.edu.cn}\quad
\href{mailto:liqingyu@cuhk.edu.cn}{liqingyu@cuhk.edu.cn}\\[3pt]
\href{https://github.com/Ben-Lau1/FP-CVO/releases}{\textcolor{onethreeblue}{Code and benchmark releases on GitHub}}\par}
\end{center}
\vspace{2pt}
\begin{tcolorbox}[enhanced,frame hidden,colback=abstractbg,arc=8pt,
left=4.5mm,right=4.5mm,top=3.5mm,bottom=3.5mm,boxsep=0pt,
before skip=0pt,after skip=0pt]
{\centering\sffamily\color{onethreeblue}\fontsize{11.5}{13}\selectfont Abstract\par}
\vspace{6pt}
{\fontsize{10}{12.4}\selectfont Point cloud registration estimates the relative pose between scans.
Kernel-based methods score alignment through pairwise matching responses.
Different viewpoints sample the same surface at different locations and densities,
which can weaken these responses even at correct alignment.
Our key insight is that the matching kernel should accommodate sampling
offsets through geometry-dependent displacements of both observations.
We introduce Finite-Patch CVO, representing each observation as a finite patch
with locally constrained, adjustable representatives.
Its displacement costs decouple normal tolerance from tangential sampling
variation, while neighborhood constraints guide these shifts to reduce
the influence of sampling imbalance on pose estimation.
These costs define matching kernels, aggregated in a normalized bidirectional
objective to balance asymmetric support between scans.
A displacement-based trust-region solver optimizes this objective,
controlling pose updates as support changes.
Experiments on five benchmarks show 20.6\% lower mean translational error
on KITTI and 70.5\% lower mean absolute pose error on ETH3D than the
respective runners-up. Controlled tests further show
reduced sensitivity to resampling and regional density changes.
Our solver reduces mean objective evaluations by 38.2\% relative to
Gauss--Newton in the ablation study. In a KITTI 04 timing sweep,
FP-CVO also achieves substantially faster pose optimization than
second-order G-CVO.
\par}
\end{tcolorbox}
\vspace{12pt}
\noindent\begin{minipage}{\textwidth}
  \centering
    \includegraphics[width=\linewidth]{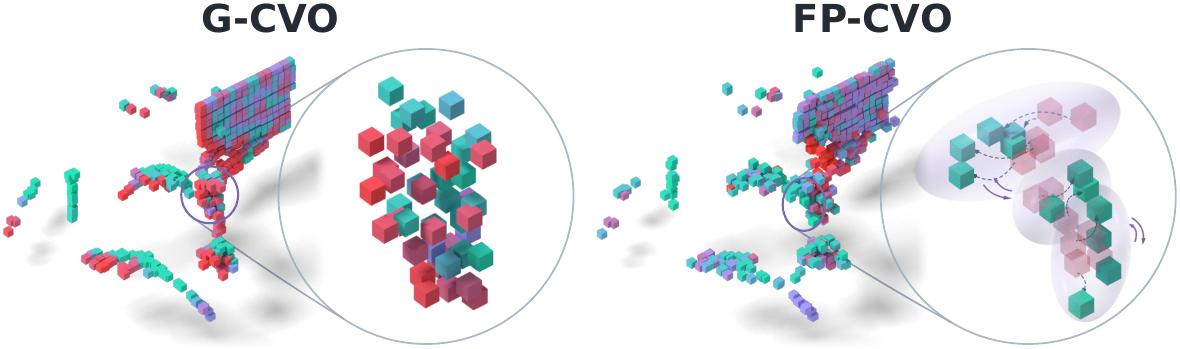}
    \captionof{figure}{\textbf{Sampling bias in kernel matching.}
  At a common pose, red per-point contributions oppose the translation
  correction toward ground truth, green support it, and purple are weak
  or negligible. FP-CVO mitigates this bias through locally constrained
  representative displacements within finite patches. In its inset,
  translucent cubes mark observations, solid cubes their representatives,
  and dashed curves their displacements, exaggerated for visibility.}
  \label{fig:teaser}
  \end{minipage}

\clearpage

\section{Introduction}
\label{sec:intro}

Point cloud registration is a fundamental problem in 3D computer vision
and robotics, underpinning autonomous navigation~\cite{cadena2016slam,zhang2014loam},
LiDAR and RGB-D odometry~\cite{shan2018lego,behley2018suma,MGhaffari-RSS-19},
and surface reconstruction~\cite{vizzo2021poisson}. By estimating the relative
rigid transformation between scans, registration enables trajectory
tracking and consistent scene mapping.
We focus on local pairwise registration, which refines an initial relative
pose between two overlapping scans. Even at the correct pose, however,
points from the same surface region may not coincide: different viewpoints
sample that surface at different locations and local
densities~\cite{segal2009gicp,lawin2018density}.

In point-to-point registration, residuals between associated samples reflect
both pose errors and sampling offsets~\cite{besl1992icp}.
Point-to-plane registration, GICP, and symmetric ICP incorporate
local geometry to tolerate tangential offsets while constraining normal
displacement~\cite{chen1992object,segal2009gicp,rusinkiewicz2019symmetric}.
Continuous kernel registration instead evaluates alignment without
committing to explicit correspondences~\cite{tsin2004correlation}.
Continuous Visual Odometry (CVO) embeds scans in a reproducing kernel
Hilbert space and maximizes their cross-inner product, a sum of pairwise
kernel responses~\cite{MGhaffari-RSS-19,clarkmaani20}. G-CVO incorporates
local geometry through anisotropic kernels~\cite{zhang2026gcvo}.
However, these kernels still penalize sampling offsets as registration
residuals, potentially weakening support on the same surface. Uneven
density can also bias aggregate responses.

\looseness=-1
Our key insight is that \textbf{the matching kernel should accommodate
sampling offsets through geometry-dependent displacements of both
observations}. We propose \textbf{Finite-Patch CVO (FP-CVO)}, which
represents each observation as a locally constrained finite patch with
adjustable representative positions.
Using geometry from surrounding points, its displacement costs decouple
normal tolerance from tangential sampling variation. Minimizing these costs
yields pairwise matching energies that accommodate along-surface offsets
while retaining normal penalties. Its neighborhood constraints guide
representative displacements across candidates, retaining pair-specific freedom
while reducing the influence of uneven sampling on pose estimation.
Together, these costs and constraints define its matching kernels.
Figure~\ref{fig:teaser} illustrates sampling-offset compensation
and pose contributions at a common pose.

Estimating pose from these kernels in one direction can amplify bias from
asymmetric sampling. We therefore average response sums within each scan
and weight both directions equally.
As pose updates change neighborhoods and representative displacements,
our displacement-based trust-region solver~\cite{nocedal2006numerical,sola2018micro}
controls induced point motion and checks updates against the full objective.

We evaluate KITTI~\cite{geiger2012kitti}, ETH3D~\cite{schops2019badslam},
nuScenes~\cite{caesar2020nuscenes}, Waymo~\cite{sun2020waymo},
and ModelNet40~\cite{wu2015shapenets}.
FP-CVO reduces mean KITTI translational
error by 20.6\% and ETH3D absolute pose error by 70.5\% against the respective
runners-up. Against point-to-plane
ICP, translational trajectory RMSE falls by 68.5\% on nuScenes and 82.1\%
on the fixed shared subset of 184 Waymo contexts.
Controlled tests show reduced sensitivity to resampling and regional density
changes. On the same objective, our trust-region solver averages 38.2\% fewer
evaluations than Gauss--Newton. In the KITTI 04 timing sweep, FP-CVO optimizes
poses substantially faster than second-order G-CVO.

\noindent Our contributions are:
\begin{itemize}
    \item A \textbf{finite-patch representation} that decouples normal tolerance
    from tangential sampling variation and uses neighborhood-constrained
    representative displacements to construct matching kernels.
    \item A \textbf{bidirectional registration objective} that normalizes
    query responses within each scan and weights both directions equally
    to balance asymmetric matching support.
    \item A \textbf{displacement-based trust-region solver} that controls
    induced point motion and reduces objective evaluations compared with
    Gauss--Newton on the same objective.
\end{itemize}

\section{Related Work}
\label{sec:related_work}

\paragraph{Geometric registration.}
\looseness=-1
Iterative Closest Point (ICP) alternates nearest-neighbor association and
point-to-point residual minimization~\cite{besl1992icp}. Extensions improve metrics,
optimization, and correspondence selection~\cite{censi2008icp,bhattacharya2019efficient,vizzo2023kiss}.
Robust losses~\cite{babin2019robust,barron2019robust}, robust estimators,
spatial compatibility graphs, and branch-and-bound searches reduce
sensitivity to false associations and
initialization~\cite{zhou2016fast,yang2020teaser,Chen_2022_sc2pcr,yang2024mac,yang2015go}.
Point-to-plane registration measures residuals along normals~\cite{chen1992object};
Generalized ICP (GICP) uses anisotropic covariances from both scans~\cite{segal2009gicp},
with efficient voxelized variants~\cite{koide2021voxelized}. Symmetric ICP combines matched
normals, extending the zero-residual property to quadratic
surfaces~\cite{rusinkiewicz2019symmetric}. These models also underpin
scan-to-model odometry and surface
mapping~\cite{zhang2014loam,shan2018lego,wang2021floam,koide2021gicpcost,deschaud2018imls,behley2018suma,vizzo2021poisson}.
FP-CVO evaluates geometry-dependent kernels instead of residuals over selected correspondences.

\paragraph{Probabilistic registration and sampling.}
\looseness=-1
Multiscale EM-ICP and Coherent Point Drift (CPD) model correspondence
uncertainty through latent variables~\cite{granger2002multiscale_em_icp,myronenko2010cpd};
on-manifold probabilistic ICP incorporates sensor
uncertainty~\cite{breux2022manifold}. Spatial mixture models~\cite{jian2011gmm_registration,campbell2015adaptive_registration}
include the local Gaussians of Normal Distributions Transform (NDT)
and its compact and segmented variants~\cite{biber2003ndt,stoyanov2012compact_ndt,das2014scan}.
Hierarchical Gaussian mixtures support multiscale
matching~\cite{eckart2018hgmr}, while FilterReg accelerates soft assignment
through Gaussian filtering~\cite{gao2019filterreg}. LSG-CPD uses anisotropic
covariances~\cite{liu2021lsg_cpd}, while DARE distinguishes scene surfaces
from nonuniform sampling density~\cite{lawin2018density}. FP-CVO combines
multiple candidates through geometrically constrained representative displacements.

\paragraph{Features and learned matching.}
\looseness=-1
Geometric descriptors handle large initial misalignments, from handcrafted
FPFH to learned 3DMatch and FCGF
representations~\cite{rusu2009fpfh,zeng20173dmatch,choy2019fcgf}. For
low-overlap and ambiguous scenes, PREDATOR and CoFiNet introduce overlap
prediction and coarse-to-fine correspondence
pipelines~\cite{huang2021predator,yu2021cofinet}, while GeoTransformer uses
geometric attention to match superpoint patches~\cite{qin2023geotransformer}.
Equivariant networks improve rotation
robustness~\cite{lin2024se3et,zhu2023e2pn}, and equivariant implicit
representations enable correspondence-free alignment~\cite{zhu2022so3}.
Regor progressively regenerates correspondences~\cite{zhao2025regent}.
For sparse or imbalanced sampling, P2NCorr combines soft matching with
surface-thickness supervision~\cite{tian2026p2ncorr}. FP-CVO instead constructs
finite patches from neighboring-point geometry without learned descriptors.

\paragraph{Continuous kernel registration.}
\looseness=-1
Kernel correlation evaluates scan similarity without explicit
correspondences~\cite{tsin2004correlation}.
Continuous Visual Odometry (CVO) embeds clouds in a reproducing kernel
Hilbert space (RKHS) and maximizes their
cross-inner product~\cite{MGhaffari-RSS-19,clarkmaani20}. Subsequent extensions
incorporate semantic information, learned equivariant features, and
multi-view bundle
adjustment~\cite{zhang2021new,zhang2024correspondence,zhang2025rkhs}.
MMD-Reg uses maximum mean discrepancy with random Fourier features for
scalable optimization~\cite{crane2026mmdreg}.
G-CVO~\cite{zhang2026gcvo} constructs spatially varying anisotropic kernels
from empirical neighborhood covariances. FP-CVO uses finite patches with
normal and tangential displacement scales set by point spacing and
neighborhood geometry. Candidate patches constrain representative
displacements to accommodate differences in surface sampling.

\section{Preliminaries}
\label{sec:prelim}

\subsection{Problem Setup}
\label{sec:notation}

Let $X=\{\bx_i\}_{i=1}^{N_X}$ and $Z=\{\bz_j\}_{j=1}^{N_Z}$ denote
reference and moving clouds in $\R^3$, with possibly different point counts.
A rigid pose $T=(R,\bm t)\in G=\SE(3)$ maps moving points by
$T\bz=R\bz+\bm t$. Local registration refines an initial pose between
overlapping scans by solving
\begin{equation}
T^{*}
=
\arg\min_{T\in\mathcal D}
\mathcal J(T;X,Z).
\label{eq:registration_problem}
\end{equation}
where $\mathcal J$ is the registration objective and $\mathcal D\subseteq G$
is its domain. For $A\succ0$, we write
$\|\bm u\|_A^2=\bm u^\top A\bm u$.

The pose increment $\bxi=[\bomega^\top,\bv^\top]^\top\in\R^6$ combines
rotation and translation. The hat map sends it to $\mathfrak{se}(3)$;
exponentiation gives the right update
$T^+=T\exp(\bxi^\wedge)$~\cite{sola2018micro}. Pose gradients are taken
with respect to $\bxi$ at zero.

\subsection{Kernel-based Registration}
\label{sec:gcvo}

Following CVO~\cite{MGhaffari-RSS-19,clarkmaani20},
G-CVO~\cite{zhang2026gcvo} embeds both clouds in an RKHS and maximizes
their cross-inner product
\begin{equation}
f_{\mathrm G}(T)=\sum_{i=1}^{N_X}\sum_{j=1}^{N_Z}
c_{ij}\,k_{ij}^{\mathrm G}(T),
\label{eq:gcvo_objective}
\end{equation}
where $c_{ij}$ is feature similarity ($c_{ij}=1$ for geometry alone).
For this formulation, $\mathcal J=-f_{\mathrm G}$ and $\mathcal D=G$.
The spatial kernel evaluates the reference-frame residual
\begin{equation}
\br_{ij}(T)
=
\bx_i-T\bz_j
=
\bx_i-R\bz_j-\bm t
\label{eq:residual}
\end{equation}
using local neighborhood covariances. For $\bx_i\in X$, define
\begin{equation}
\Sigma(\bx_i;X)
=
\frac{1}{n-1}
\sum_{\bx\in \mathcal N_X(\bx_i)}
(\bx-\bx_i)(\bx-\bx_i)^\top,
\label{eq:gcvo_local_cov}
\end{equation}
where $\mathcal N_X(\bx_i)$ contains the $n$ nearest neighbors of $\bx_i$. The moving covariance $\Sigma(\bz_j;Z)$ follows analogously, giving the reference-frame combination
\begin{equation}
\Sigma_{ij}(T)
\triangleq
\Sigma(\bx_i;X)
+
R\,\Sigma(\bz_j;Z)\,R^\top.
\label{eq:gcvo_pair_cov}
\end{equation}
The resulting G-CVO kernel, with amplitude $\sigma^2>0$, is
\begin{equation}
k_{ij}^{\mathrm G}(T)
=
\sigma^2
\exp\!\left[
-\frac{1}{2}
\br_{ij}(T)^\top
\Sigma_{ij}(T)^{-1}
\br_{ij}(T)
\right].
\label{eq:gcvo_kernel}
\end{equation}
The combined covariance weights residual directions, but the residual
contains both pose error and sampling offsets. Our finite-patch kernel
accommodates these offsets through representative displacements constrained
by local geometry and neighboring candidates.

\section{Method}
\label{sec:method}

\begin{figure}[!b]
  \centering
  \includegraphics[width=\textwidth]{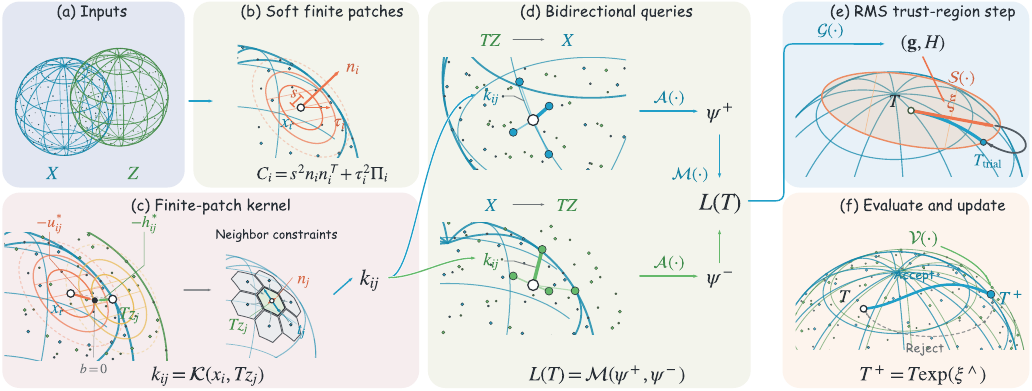}
  \caption{\textbf{Overview of Finite-Patch CVO.}
  (a,b) Input scans and directional displacement scales.
  (c) Independent initialization: arrows
  $-\bu_{ij}^{*}$ and $-\bm h_{ij}^{*}$ meet at $b=0$.
  Neighbor constraints couple query displacements through their shared
  component to shape $k_{ij}$. Double arrows denote directional scales;
  inward links denote neighborhood influence.
  (d) $\mathcal A$ forms negative response sums $\psi^+$ and $\psi^-$ for
  forward/reverse queries. $\mathcal M$ normalizes by full scan counts
  and weights directions equally to form $L(T)$
  (Sec.~\ref{sec:main_objective}).
  (e,f) $\mathcal{G}$ constructs the local model, $\mathcal{S}$ solves the
  trust region, and $\mathcal{V}$ checks trial acceptance
  (Sec.~\ref{sec:main_optimizer}). Contours illustrate directional penalties;
  surfaces and pose charts are schematic.}
  \label{fig:overview}
\end{figure}

\subsection{Overview}
\label{sec:method_overview}

We model each observation as a finite patch with directional displacement
costs (Fig.~\ref{fig:overview}). Neighborhood constraints guide representative
adjustments to yield matching kernels (Sec.~\ref{sec:main_patches}).
Bidirectional aggregation balances support between scans
(Sec.~\ref{sec:main_objective}). A displacement-based trust region controls
pose updates as this support changes (Sec.~\ref{sec:main_optimizer}).
We use \mbox{geometry alone ($c_{ij}=1$)}.

\subsection{Finite-Patch Representation}
\label{sec:main_patches}

\paragraph{Directional displacement model.}
We first specify the cost of moving a representative.
For $\bx_i$ with unit normal $\bn_i$, let
$\Pi_i=I_3-\bn_i\bn_i^\top$. Normal and tangential scales define
\begin{equation}
 C_i=s^2\bn_i\bn_i^\top+\tau_i^2\Pi_i,
 \qquad \tau_i\geq s>0.
\label{eq:main_patch}
\end{equation}
We decouple normal displacement tolerance from local tangential sampling
variation: the shared scale $s=\sqrt{d_Xd_Z}$ uses the scans' median
nearest-neighbor spacings, while $\tau_i$ follows local spacing
(Appendix~\ref{sec:patch}). The displacement penalty
$\tfrac12\|\bm d\|_{C_i^{-1}}^2$ defines bounded ellipsoidal cost contours
over $\R^3$. With $\tau_i>s$, we accommodate along-surface sampling
offsets at lower cost while preserving the normal displacement penalty.
The moving patch geometry in the reference frame is $D_j=RC_jR^\top$.

\paragraph{Pairwise representative displacements.}
Directional costs accommodate offsets within each pair. Uneven sampling
also changes how candidates support a match. To reduce the resulting pose
bias, we let neighboring candidates jointly constrain a shared query
displacement while retaining pair-specific freedom.
For query $\bz_j$, let $\calM_j(T)$ contain up to $K$ nearest candidate
patches in $X$ within radius $\ell$ (Appendix~\ref{sec:conditional}).
The representatives $\bx_i-\bu_{ij}$ and
$T\bz_j-\bm h_j-\bm d_{ij}$ satisfy
$\bu_{ij}-\bm h_j-\bm d_{ij}+\bm e_{ij}=\br_{ij}$.
Here $\bm e_{ij}$ is the representative gap and $\bu_{ij}$ the
candidate-side displacement. The total query
displacement $\bm h_{ij}=\bm h_j+\bm d_{ij}$ combines the shared query
component $\bm h_j$ and candidate-specific query component $\bm d_{ij}$.
Their scale matrices are $\eta D_j$ and
$(1-\eta)D_j$, respectively, for $0<\eta<1$.

For fixed $\bm h$, we allocate $\br_{ij}+\bm h$ by minimizing the remaining
displacement and gap penalties. Analytically eliminating these variables
and adding the shared-component penalty gives
\begin{equation}
 Q_{ij}(\bm h;T)=\frac{\|\bm h\|_{D_j^{-1}}^2}{2\eta}
 +\frac{\|\br_{ij}+\bm h\|_{W_{ij}}^2}{2},
\label{eq:main_internal_minimization}
\end{equation}
where $W_{ij}=[C_i+(1-\eta)D_j+b^2I_3]^{-1}$.
The gap bandwidth is $b\geq0$; at $b=0$, representatives coincide
(derivation in Appendix~\ref{sec:profile}).

\paragraph{Soft constraints within the patch.}
\label{sec:main_internal}
Minimizing each candidate's cost in isolation gives its preferred shared
component. With $P_{ij}=(C_i+D_j+b^2I_3)^{-1}$,
\begin{equation}
\begin{aligned}
 Q_{ij}^{(0)}&=\tfrac12\br_{ij}^{\top}P_{ij}\br_{ij},\\
 \bm h_{j\mid i}^{*}&=-\eta D_jP_{ij}\br_{ij}.
\end{aligned}
\label{eq:main_independent_minimum}
\end{equation}
With $B_{ij}=(\eta D_j)^{-1}+W_{ij}$, completing the square gives
\begin{equation}
 Q_{ij}(\bm h;T)=Q_{ij}^{(0)}
 +\tfrac12\|\bm h-\bm h_{j\mid i}^{*}\|_{B_{ij}}^2,
\label{eq:main_neighbor_constraint}
\end{equation}
Each candidate supplies a soft constraint with stiffness $B_{ij}$ around
its preferred component. We maximize their combined support:
\begin{equation}
 \max_{\bm h\in\R^3}\;
 \sum_{i\in\calM_j(T)}
 \exp\!\left[-\frac{Q_{ij}(\bm h;T)}{\vartheta}\right].
\label{eq:main_shared_update}
\end{equation}
We approximate this maximization with eight reweighted \mbox{$3\times3$} updates.
Temperature $\vartheta>0$ controls selectivity. From $c_{ij}^{(0)}=Q_{ij}^{(0)}$,
we form weights
$p_{ij}^{(r)}\propto e^{-c_{ij}^{(r)}/\vartheta}$, normalized over
$i\in\calM_j$. The weighted quadratic update solves
\begin{equation}
 \Bigl(\sum_i p_{ij}^{(r)}B_{ij}\Bigr)
 \widetilde{\bm h}_j^{(r+1)}
 =-\sum_i p_{ij}^{(r)}W_{ij}\br_{ij}.
\label{eq:main_reweighted_update}
\end{equation}
We damp all but the first update and refresh costs at each displacement.
The eighth defines $\bm h_j$ (Appendix~\ref{app:gibbs}); the default is $\eta=0.1$.

\paragraph{Finite-patch matching kernel.}
Using \eqref{eq:main_neighbor_constraint}, the response
$\exp[-Q_{ij}(\bm h_j;T)/\vartheta]$ factors into the independent seed
$k_{ij}^{(0)}=\exp[-Q_{ij}^{(0)}/\vartheta]$ and a neighborhood factor:
\begin{equation}
 k_{ij}(T)=k_{ij}^{(0)}(T)
 \exp\!\left[-\frac{
 \|\bm h_j-\bm h_{j\mid i}^{*}\|_{B_{ij}}^2}{2\vartheta}\right].
\label{eq:main_patch_kernel}
\end{equation}
The seed scores pairwise displacement costs; the second factor attenuates
candidates whose preferred shifts disagree with $\bm h_j$. Neighbors can change
$k_{ij}$ at fixed $\br_{ij}$, $C_i$, and $D_j$.
For one candidate, $\bm h_j=\bm h_{j\mid i}^{*}$ and this factor is one.
Appendix~\ref{app:independent_limit} gives the seed's G-CVO limit.

\subsection{Representation-Induced Objective}
\label{sec:main_objective}

The forward construction gives $k_{ij}^{+}(T)$. Exchanging query and
candidate roles gives $k_{ij}^{-}(T)$, with a separate representative
solve. Sampling differences change query neighborhoods and can produce
different responses for the same pair. An empty neighborhood contributes zero.

One-sided support can amplify sampling bias. We balance both scans by minimizing
\begin{equation}
\begin{aligned}
 L(T)={}&-\frac{1}{2N_Z}\sum_{j=1}^{N_Z}
           \sum_{i\in\calM_j^+(T)}k_{ij}^{+}(T)\\
       &-\frac{1}{2N_X}\sum_{i=1}^{N_X}
           \sum_{j\in\calM_i^-(T)}k_{ij}^{-}(T).
\end{aligned}
\label{eq:main_objective}
\end{equation}
This sets $\mathcal J=L$ on $\mathcal D=G$. Each direction averages response
sums over all input queries, fixing the denominators at current and trial poses
(Appendix~\ref{sec:conditional}).

\subsection{Pose Optimization}
\label{sec:main_optimizer}

To update the pose, we build a local quadratic model with fixed candidates.
Trial poses can change neighborhoods and representative displacements,
so a displacement-based trust region checks updates against the full
objective in \eqref{eq:main_objective}.

\paragraph{Local pose model.}
For the right update (Sec.~\ref{sec:notation}), we differentiate
the internal updates with fixed candidate identities:
\begin{equation}
 \bg_j=\frac1{\vartheta}\sum_{i\in\calM_j}
 k_{ij}(T)\,\nabla_{\bxi}Q_{ij}\big|_{\bxi=0}.
\label{eq:main_total_gradient}
\end{equation}
Here $Q_{ij}=Q_{ij}(\bm h_j(T);T)$ retains derivatives through the computed
shared component and rotated geometry (forward/reverse derivations in
Appendix~\ref{app:pose_derivatives}).

Using $J_{ij}=[R\bz_j^\wedge,-R]$ and seed precision $P_{ij}$,
we form the positive-semidefinite model
\begin{equation}
 H_j=\frac1{\vartheta}\sum_{i\in\calM_j}
 k_{ij}(T)J_{ij}^{\top}P_{ij}J_{ij},\qquad H_j\succeq0.
\label{eq:main_local}
\end{equation}
Combining this approximate Hessian and the full gradient
\eqref{eq:main_total_gradient} as in \eqref{eq:main_objective} gives $\bg$, $H$, and
$m(\bxi)=\bg^\top\bxi+\tfrac12\bxi^\top H\bxi$.

\paragraph{Displacement-based trust region.}
We measure rotation and translation by their induced point motion,
controlling both on a common spatial scale.
The first-order motion of $\bz_j$ is $-RB_j\bxi$, with
$B_j=[\bz_j^\wedge,-I_3]$. Since rotation preserves Euclidean length,
\begin{equation}
\begin{aligned}
 M&=\frac1{N_Z}\sum_j B_j^\top B_j,\\
 \bxi^\top M\bxi&=\frac1{N_Z}\sum_j\|B_j\bxi\|^2.
\end{aligned}
\label{eq:main_metric}
\end{equation}
Using trust radius $\Delta$ and regularized metric $M_\epsilon$
(Appendix~\ref{sec:metric}), we solve
\begin{equation}
 \min_{\bxi}\ \bg^\top\bxi+\tfrac12\bxi^\top H\bxi
 \quad\text{s.t.}\quad \bxi^\top M_\epsilon\bxi\leq\Delta^2.
\label{eq:main_trust_region}
\end{equation}
At each trial, we refresh candidates and patch rotations, repeat the
internal solves, and evaluate $L(T_{\mathrm{trial}})$.
For finite evaluations with predicted decrease $-m(\bxi)>0$, the ratio
$\rho=[L(T)-L(T_{\mathrm{trial}})]/[-m(\bxi)]$ determines acceptance and
the next trust radius~\cite{nocedal2006numerical}.
Appendix~\ref{sec:solver} details the solver. Scene-scale benchmarks use
$b>0$, then $b=0$ for refinement at fixed voxel resolution
(Appendix~\ref{app:preprocessing}).

\FloatBarrier
\section{Experiments}
\label{sec:experiments}

We evaluate scene and object registration on KITTI, ETH3D, nuScenes,
Waymo, and ModelNet40. Sampling tests and ablations examine geometry,
neighborhood coupling, and aggregation; evaluation counts and timing assess the solver.
FP-CVO uses XYZ coordinates and initializes each pair independently at identity.
We compare against ICP variants~\cite{besl1992icp,chen1992object,segal2009gicp,koide2021voxelized},
NDT~\cite{biber2003ndt}, CVO~\cite{MGhaffari-RSS-19},
first- and second-order G-CVO (G-CVO-1, G-CVO-2)~\cite{zhang2026gcvo},
GeoTransformer~\cite{qin2023geotransformer}, and MMD-Reg~\cite{crane2026mmdreg}.
CPU runs use eight threads per process by default and four for timing
comparisons. GPU runs use a single NVIDIA RTX 5880 Ada.
Preprocessing and protocols appear in Appendix~\ref{app:experiment_settings};
further results and maps in
Appendices~\ref{app:per_scene_results}, \ref{app:extended_results},
and~\ref{app:qualitative_maps}.

\begin{figure}[!t]
  \centering
  \includegraphics[width=\textwidth]{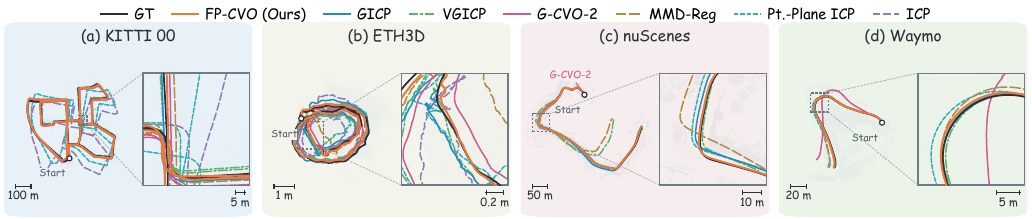}
  \caption{\textbf{Trajectory comparisons across four datasets.}
  FP-CVO (orange), ground truth (black), and baselines, with local enlargements;
  gray clouds use ground-truth poses. KITTI shares a common origin; ETH3D uses
  rigid APE alignment. nuScenes scenes 0420--0427 and two Waymo contexts form
  additional training routes, accumulated across boundaries from one anchor.}
  \label{fig:trajectories}
  \label{fig:trajectories_kitti_eth3d}
  \label{fig:trajectories_nuscenes_waymo}
\end{figure}

\begin{table}[!tb]
\begin{minipage}[t]{0.49\textwidth}
\centering
\caption{KITTI: mean $\pm$ population standard deviation over 11 sequences. Best means are bold.}
\label{tab:kitti_main}
\footnotesize
\renewcommand{\arraystretch}{1.05}
\setlength{\tabcolsep}{2pt}
\begin{tabularx}{\linewidth}{lFF}
\toprule
\rowcolor{tableheader}
\textbf{Method} & \textbf{Trans. (\%)} & \textbf{Rot. (deg/m)} \\
\midrule
ICP & $8.9059\pm4.6226$ & $0.030500\pm0.010164$ \\
NDT & $71.3922\pm15.1562$ & $0.202400\pm0.092963$ \\
GICP & $37.5082\pm29.5868$ & $0.020000\pm0.023804$ \\
CVO-1 & $1.9744\pm1.0511$ & $0.011600\pm0.002928$ \\
Fast-VGICP & $1.8329\pm2.1210$ & $0.006000\pm0.001092$ \\
G-CVO-1 & $1.3927\pm0.6881$ & $0.007800\pm0.003752$ \\
G-CVO-2 & $1.2319\pm0.4454$ & $0.005200\pm0.001945$ \\
MMD-Reg & $3.9498\pm7.4775$ & $0.011100\pm0.002460$ \\
\midrule
\rowcolor{tableours}
\textbf{FP-CVO (Ours)} & $\mathbf{0.9784}\pm0.6264$ & $\mathbf{0.003623}\pm0.001406$ \\
\bottomrule
\end{tabularx}
\par\smallskip
\raggedright\scriptsize
Full sequence results and baseline settings appear in Appendix~\ref{app:sequence_details}.
\end{minipage}\hfill
\begin{minipage}[t]{0.49\textwidth}
\centering
\caption{ETH3D: mean $\pm$ population standard deviation over five sequences. Best means are bold.}
\label{tab:eth3d_main}
\footnotesize
\renewcommand{\arraystretch}{1.05}
\setlength{\tabcolsep}{2pt}
\begin{tabularx}{\linewidth}{lFF}
\toprule
\rowcolor{tableheader}
\textbf{Method} & \textbf{RPE} & \textbf{APE} \\
\midrule
ICP & $0.037904\pm0.017023$ & $0.600739\pm0.296929$ \\
Pt.-Plane ICP & $0.053667\pm0.033682$ & $0.570485\pm0.200318$ \\
GICP & $0.019929\pm0.007771$ & $0.226013\pm0.118271$ \\
VGICP & $0.028316\pm0.011432$ & $0.421749\pm0.114504$ \\
Fast-VGICP & $0.067129\pm0.044992$ & $0.809022\pm0.379378$ \\
G-CVO-2 & $0.009170\pm0.003267$ & $0.299388\pm0.210879$ \\
MMD-Reg & $0.088485\pm0.099468$ & $0.742949\pm0.573254$ \\
\midrule
\rowcolor{tableours}
\textbf{FP-CVO (Ours)} & $\mathbf{0.005566}\pm0.001475$ & $\mathbf{0.066726}\pm0.049164$ \\
\bottomrule
\end{tabularx}
\par\smallskip
\raggedright\scriptsize
RPE uses $\Delta=1$; APE uses rigid alignment without scale correction.
\end{minipage}
\end{table}

\begin{table}[!tb]
\begin{minipage}[t]{0.56\textwidth}
\centering
\caption{nuScenes validation: 150 scenes, 5,869 pairs. Trans. is in m and Rot. in deg, for both edge means and trajectory RMSE; Succ. is edge success (\%).}
\label{tab:nuscenes_main}
\scriptsize
\setlength{\tabcolsep}{2pt}
\begin{tabularx}{\linewidth}{l*{5}{F}}
\toprule
 & \multicolumn{2}{c}{Edge mean} & \multicolumn{2}{c}{Traj. RMSE} & \\
\cmidrule(lr){2-3}\cmidrule(lr){4-5}
\rowcolor{tableheader}
\textbf{Method} & \textbf{Trans.} & \textbf{Rot.} & \textbf{Trans.} & \textbf{Rot.} & \textbf{Succ.} \\
\midrule
Pt.-Plane ICP & 0.1207 & 0.2283 & 4.0130 & 2.5480 & 93.25 \\
GICP & 0.1166 & 0.1674 & 4.3200 & 1.5940 & 96.68 \\
VGICP & 1.6686 & 0.3377 & 49.8980 & 8.9090 & 55.85 \\
Fast-VGICP & 1.6540 & 0.2548 & 50.1630 & 5.5150 & 56.67 \\
G-CVO-2 & 0.6273 & 0.1635 & 33.3020 & 5.9370 & 83.25 \\
MMD-Reg & 1.2232 & 0.5866 & 42.1860 & 7.0440 & 63.84 \\
\rowcolor{tableours}
\textbf{FP-CVO (Ours)} & \textbf{0.0546} & \textbf{0.1118} & \textbf{1.2630} & \textbf{0.9120} & \textbf{98.14} \\
\bottomrule
\end{tabularx}
\par\smallskip
\raggedright\scriptsize
Success: translation $<0.2$ m and rotation $<1^\circ$; missing outputs fail.
All methods return all 5,869 estimates and complete all 150 trajectories
(Table~\ref{tab:nuscenes_per_scene}).
\end{minipage}\hfill
\begin{minipage}[t]{0.41\textwidth}
\centering
\caption{Waymo validation: 202 contexts, 39,785 pairs. Trans. and Rot. are trajectory RMSE in m and deg; Succ. is pair success (\%).}
\label{tab:waymo_main}
\scriptsize
\setlength{\tabcolsep}{2pt}
\begin{tabularx}{\linewidth}{l*{3}{F}}
\toprule
\rowcolor{tableheader}
\textbf{Method} & \textbf{Trans.} & \textbf{Rot.} & \textbf{Succ.} \\
\midrule
Pt.-Plane ICP & 8.8000 & 1.2670 & 98.90 \\
GICP & 19.4970 & 0.9520 & 99.06 \\
VGICP & 33.5550 & 0.9350 & 97.99 \\
Fast-VGICP & 27.5450 & 0.6230 & 98.46 \\
G-CVO-2 & 21.7680 & 3.6470 & 98.46 \\
MMD-Reg & 26.4520 & 1.2880 & 97.73 \\
\rowcolor{tableours}
\textbf{FP-CVO (Ours)} & \textbf{1.3380} & \textbf{0.5780} & \textbf{99.96} \\
\bottomrule
\end{tabularx}
\par\smallskip
\raggedright\scriptsize
Success uses all 39,785 pairs and the thresholds in Table~\ref{tab:nuscenes_main}; missing outputs fail.
G-CVO-2/MMD-Reg complete 201/202 contexts; others complete 202/202.
RMSE uses completed contexts; Table~\ref{tab:waymo_per_context} compares the shared 184.
\end{minipage}
\end{table}

\subsection{LiDAR Odometry on KITTI}
\label{sec:exp_kitti}
We compose independent relative poses over KITTI~\cite{geiger2012kitti}
sequences \texttt{00--10} (23,190 consecutive pairs), weighting sequences
equally (Appendix~\ref{app:settings_kitti}).

FP-CVO achieves the lowest mean translational and rotational errors of
$0.9784\%$ and $0.003623\,\mathrm{deg}/\mathrm m$, improving on G-CVO-2,
the runner-up, by $20.6\%$ and $30.3\%$, respectively
(Table~\ref{tab:kitti_main}). In
Figure~\ref{fig:trajectories_kitti_eth3d}(a), FP-CVO closely follows ground
truth through repeated passages around a turn in sequence \texttt{00},
where several baselines exhibit offsets. The gains recur across sequences:
FP-CVO ranks first in translation on seven of the 11 sequences and in
rotation on ten (Appendix~\ref{app:sequence_details}). Sampling tests and
ablations below examine the roles of patch geometry and neighborhood constraints.

\subsection{Indoor Registration on ETH3D}
\label{sec:exp_eth3d}
We evaluate five ETH3D~\cite{schops2019badslam} RGB-D sequences
(2,798 pairs). Every method receives the same 5k-point inputs for each pair.
Table~\ref{tab:eth3d_main}
averages unitless full-pose RPE and APE from evo~\cite{grupp2017evo} equally
across sequences (Appendix~\ref{app:settings_eth3d}). G-CVO-2 uses native
sequence initialization. Other methods start from identity.

FP-CVO improves both adjacent-frame motion and trajectory consistency
after rigid alignment. Its mean RPE and APE of $0.005566$ and $0.066726$
are the lowest among the evaluated methods, improving on the respective
runners-up, G-CVO-2 and GICP, by $39.3\%$ and $70.5\%$.
In the enlarged \texttt{sfm\_bench} view in
Figure~\ref{fig:trajectories_kitti_eth3d}(b), FP-CVO follows the ground-truth
trajectory where several baselines
deviate.
Both metrics remain lowest on all five sequences
(Appendix~\ref{app:sequence_details}).

\begin{figure}[!t]
  \centering
  \begin{minipage}{\columnwidth}
  \centering
  \footnotesize
  \setlength{\tabcolsep}{0pt}
  \begin{tabular}{@{}c@{\hspace{0.01\linewidth}}c@{\hspace{0.01\linewidth}}c@{}}
  Ground truth & G-CVO-2 & \textbf{FP-CVO (Ours)} \\[-1pt]
  \multicolumn{3}{@{}l@{}}{\textbf{(a) KITTI 07}} \\[1pt]
  \includegraphics[width=0.32666\linewidth]{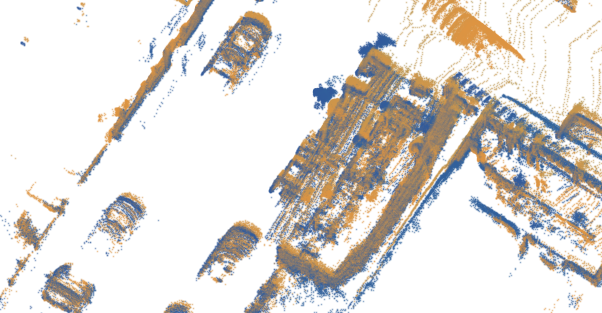} &
  \includegraphics[width=0.32666\linewidth]{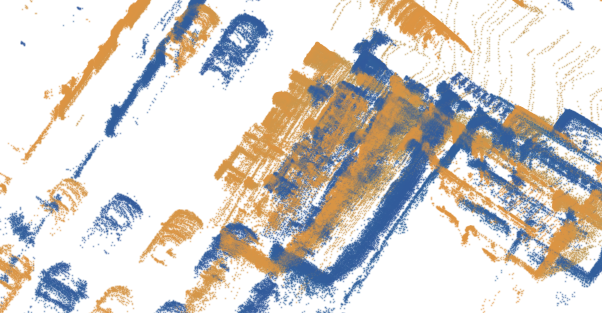} &
  \includegraphics[width=0.32666\linewidth]{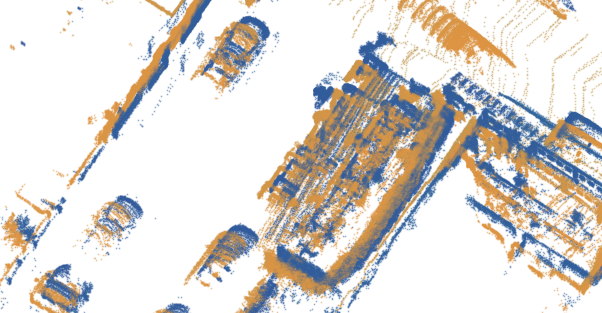} \\[2pt]
  \multicolumn{3}{@{}l@{}}{\textbf{(b) ETH3D \texttt{sfm\_bench}}} \\[1pt]
  \includegraphics[width=0.32666\linewidth]{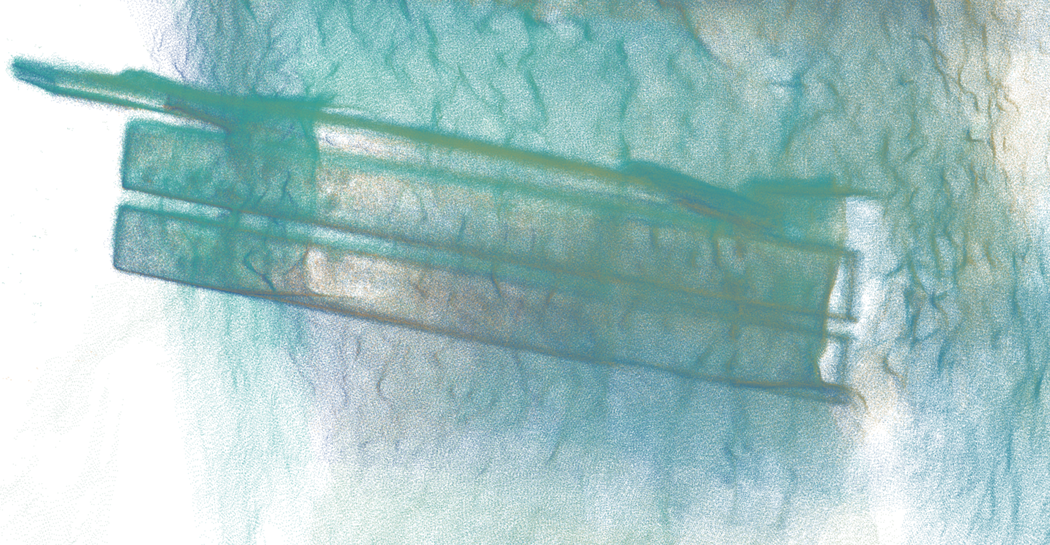} &
  \includegraphics[width=0.32666\linewidth]{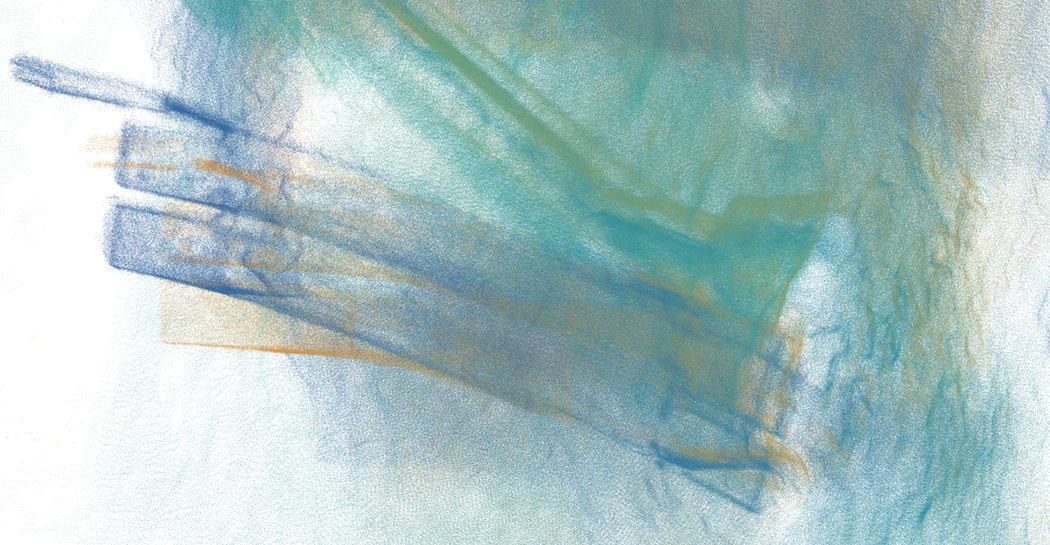} &
  \includegraphics[width=0.32666\linewidth]{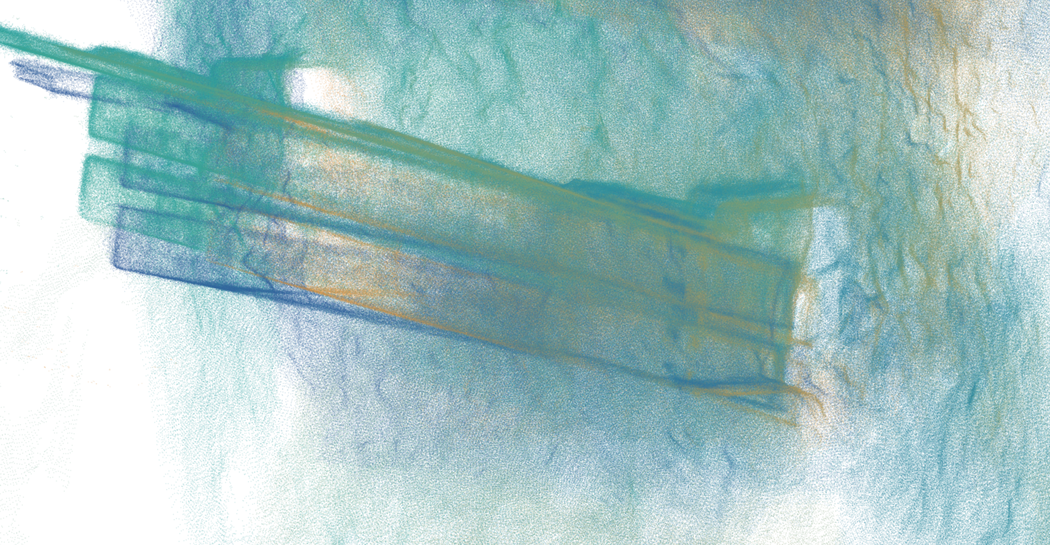}
  \end{tabular}
  \end{minipage}
  \caption{\textbf{Accumulated map details.}
  Matched crops colored by acquisition time from blue to orange.
  Full maps in Appendix~\ref{app:qualitative_maps}.}
  \label{fig:map_details}
\end{figure}

Figure~\ref{fig:map_details} shows reduced contour duplication in
FP-CVO's accumulated KITTI and ETH3D maps.

\subsection{Registration on nuScenes and Waymo}
\label{sec:exp_scenes}
On 150 nuScenes~\cite{caesar2020nuscenes} validation scenes and
202 Waymo~\cite{sun2020waymo} contexts
(Appendices~\ref{app:settings_nuscenes} and~\ref{app:settings_waymo}),
we report pair success (fraction passing both error thresholds) and
first-frame-anchored trajectory RMSE (accumulated error).
On both datasets, G-CVO-2 uses the preceding estimated relative pose to
initialize each pair after the first; other methods start from identity.

On nuScenes, FP-CVO combines the lowest trajectory RMSE
($1.2630\,\mathrm m$, $0.9120^\circ$) with the highest pair success rate
($98.14\%$, Table~\ref{tab:nuscenes_main}). Translational RMSE is
$68.5\%$ lower than for runner-up point-to-plane ICP.
FP-CVO has lower translational RMSE than G-CVO-2 in 123 of 150 scenes.
Across all 150, its median and maximum are
$0.6340\,\mathrm m$ and $4.5280\,\mathrm m$
(Table~\ref{tab:nuscenes_per_scene}).

\Needspace{2\baselineskip}
\looseness=-1
On Waymo, FP-CVO completes all 202 contexts with the highest full-split
pair success rate of $99.96\%$ (Table~\ref{tab:waymo_main}). On the fixed
subset of 184 contexts completed by all methods, it achieves $1.2100\,\mathrm m$ /
$0.5940^\circ$ versus $6.7480\,\mathrm m$ / $1.2450^\circ$ for
point-to-plane ICP, reducing translational trajectory RMSE by $82.1\%$
(Table~\ref{tab:waymo_per_context}).

\Needspace{2\baselineskip}
On additional training routes accumulated across scene boundaries from one
anchor (Figure~\ref{fig:trajectories_nuscenes_waymo}(c,d)), FP-CVO tracks
the ground-truth turns while several baselines drift.

\begin{table}[!tb]
\centering
\caption{ModelNet40 registration under four perturbations (2,468 pairs each). Rot.: mean rotation error (deg); Trans.: mean translation error in unit-radius normalized coordinates; Succ.: success rate (\%). Best values are bold.}
\label{tab:modelnet40_main}
\scriptsize
\setlength{\tabcolsep}{2pt}
\begin{tabularx}{\textwidth}{l*{12}{F}}
\toprule
 & \multicolumn{3}{c}{Noise} & \multicolumn{3}{c}{Outlier}
 & \multicolumn{3}{c}{Crop (slab)} & \multicolumn{3}{c}{Crop (random)}\\
\cmidrule(lr){2-4}\cmidrule(lr){5-7}\cmidrule(lr){8-10}\cmidrule(lr){11-13}
\rowcolor{tableheader}
\textbf{Method} & \textbf{Rot.} & \textbf{Trans.} & \textbf{Succ.} & \textbf{Rot.} & \textbf{Trans.} & \textbf{Succ.} & \textbf{Rot.} & \textbf{Trans.} & \textbf{Succ.} & \textbf{Rot.} & \textbf{Trans.} & \textbf{Succ.} \\
\midrule
ICP & 15.10 & 0.1155 & 37.10 & 33.52 & 0.2345 & 0.20 & 35.98 & 0.3606 & 1.70 & 15.71 & 0.1174 & 34.10 \\
Pt.-Plane ICP & 14.72 & 0.1118 & 48.50 & 34.74 & 0.2437 & 0.60 & 41.54 & 0.3869 & 1.80 & 15.90 & 0.1181 & 43.40 \\
GICP & 21.52 & 0.1678 & 15.60 & 37.94 & 0.2783 & 0.90 & 43.48 & 0.4020 & 0.60 & 22.49 & 0.1733 & 13.00 \\
VGICP & 43.79 & 0.4655 & 0.00 & 45.20 & 0.4772 & 0.00 & 48.69 & 0.4877 & 0.00 & 45.77 & 0.4744 & 0.00 \\
Fast-VGICP & 44.33 & 0.4701 & 0.00 & 45.28 & 0.4748 & 0.00 & 48.41 & 0.4910 & 0.00 & 45.63 & 0.4733 & 0.00 \\
GeoTransformer & 43.69 & 0.3443 & 2.20 & 65.49 & 0.5332 & 0.30 & 45.72 & 0.3896 & 0.80 & 45.25 & 0.3469 & 2.30 \\
G-CVO-2 & 13.79 & 0.1147 & 58.30 & 15.42 & 0.1202 & 43.60 & \textbf{32.43} & \textbf{0.3234} & \textbf{5.60} & 16.75 & 0.1371 & 47.60 \\
MMD-Reg & \textbf{7.10} & \textbf{0.0542} & 82.00 & 10.20 & 0.0706 & \textbf{72.30} & 53.33 & 0.4061 & 4.70 & 9.12 & 0.0667 & 71.10 \\
\rowcolor{tableours}
\textbf{FP-CVO (Ours)} & 7.80 & 0.0559 & \textbf{85.20} & \textbf{9.85} & \textbf{0.0699} & 70.90 & 38.60 & 0.3610 & 4.10 & \textbf{8.17} & \textbf{0.0577} & \textbf{84.00} \\
\bottomrule
\end{tabularx}
\par\smallskip
\begin{minipage}{\textwidth}\scriptsize
Success: rotation error $\leq5^\circ$ and translation error $\leq0.1$; missing outputs count as failures.
Mean errors use each method's valid outputs.
Additional statistics: Table~\ref{tab:modelnet40_full}.
\end{minipage}
\end{table}

\Needspace{7\baselineskip}
\subsection{Object Registration on ModelNet40}
\label{sec:exp_modelnet}
We evaluate all 2,468 ModelNet40~\cite{wu2015shapenets} test meshes with noise,
outliers, and missing samples. Every condition includes Gaussian noise
($\sigma=0.1$); success is defined in Table~\ref{tab:modelnet40_main}
and settings in Appendix~\ref{app:settings_modelnet}.

\Needspace{2\baselineskip}
FP-CVO achieves the highest noise success rate ($85.20\%$) and lowest
outlier mean errors ($9.85^\circ$, $0.0699$). Random cropping retains
$84.00\%$ success, close to the noise-only result despite $30\%$ point removal.
FP-CVO leads in all three random-crop metrics, exceeding runner-up MMD-Reg's
$71.10\%$ success (Table~\ref{tab:modelnet40_main}).

Removing the same $30\%$ as a contiguous slab yields $4.10\%$ success for
FP-CVO; G-CVO-2 leads at $5.60\%$. The spatial pattern matters: random
removal preserves coverage, whereas slabs remove entire regions, limiting
alignment constraints for all methods despite equal point counts.

\begin{table}[!tb]
\centering
\caption{Component ablation of the complete FP-CVO model on KITTI \texttt{04}.
Means equally weight two resampling conditions ($q=50\%,100\%$) and two
density imbalances ($r=2,4$), using successes for errors and all 240 pairs
for objective evaluations (60 per condition). Lower is better.}
\label{tab:unified_ablation_core}
\footnotesize
\renewcommand{\arraystretch}{1.04}
\setlength{\tabcolsep}{2.5pt}
\begin{tabularx}{\columnwidth}{@{}l>{\raggedright\arraybackslash}Xrrr@{}}
\toprule
\rowcolor{tableheader}
ID & Component change & Trans. (mm) & Rot. (deg) & Evals. \\
\midrule
\rowcolor{tableours}
Full & Full FP-CVO (Sec.~\ref{sec:method}) & $14.03$ & $0.1047$ & $44.20$ \\
\midrule
\multicolumn{5}{l}{\textit{A. Geometry and kernel coupling (Sec.~\ref{sec:main_patches})}} \\
G1 & Empirical covariance & $16.52$ & $0.1212$ & $47.30$ \\
G2 & Isotropic geometry ($C_i=s^2 I_3$) & $19.52$ & $0.1406$ & $51.40$ \\
K0 & Empirical seed (G-CVO form) & $18.88$ & $0.1330$ & $50.30$ \\
U1 & Uncoupled seed kernel & $16.44$ & $0.1170$ & $42.20$ \\
\midrule
\multicolumn{5}{l}{\textit{B. Internal displacement solve (Sec.~\ref{sec:main_patches})}} \\
P1 & Single internal update & $14.50$ & $0.1083$ & $43.40$ \\
P2 & Shared query displacement ($\eta{=}1$) & $15.60$ & $0.1133$ & $44.70$ \\
P3 & Uniform internal weights & $15.90$ & $0.1150$ & $45.45$ \\
P4 & Hard candidate selection & $27.15$ & $0.1699$ & $38.80$ \\
\midrule
\multicolumn{5}{l}{\textit{C. Objective and aggregation (Sec.~\ref{sec:main_objective})}} \\
D1 & Forward-only aggregation & $15.03$ & $0.1110$ & $43.75$ \\
D2 & Reverse-only aggregation & $15.13$ & $0.1115$ & $43.55$ \\
\midrule
\multicolumn{5}{l}{\textit{D. Optimization}} \\
O1 & Gauss--Newton (line search) & $14.89$ & $0.1105$ & $71.50$ \\
O2 & Isotropic pose metric ($M_{\rm iso}$) & $14.77$ & $0.1095$ & $44.45$ \\
\bottomrule
\end{tabularx}
\par\smallskip
\begin{minipage}{\columnwidth}\footnotesize
Per-condition values and complete aggregation details appear in
Appendix~\ref{app:unified_ablation}.
\end{minipage}
\end{table}

\subsection{Controlled Sampling Tests}
\label{sec:exp_sampling}
\looseness=-1
We choose KITTI \texttt{04} for its relatively sparse features, which make
correspondences difficult to establish~\cite{zhang2026gcvo}. In three fixed
regions, we vary sample locations and regional density while retaining scene
geometry, ground-truth poses, and optimization settings.
All methods align identical 2,048-point inputs from identity.
We test 13 fractions $q$ of replaced sample indices and 13 density ratios $r$,
with 20 paired repetitions per region and condition. Density tests
redistribute each cloud's fixed point budget between two halves with
opposing ratios $(r,1)$ and $(1,r)$.
Figure~\ref{fig:sampling_tests} reports mean errors
(settings and variability in Appendix~\ref{app:sampling_tests}).

FP-CVO leads all seven methods in mean rotation and translation error
at every tested sampling level. With complete resampling,
it yields $0.1007^\circ$ and $1.24$\,cm, compared with $0.1655^\circ$ and
$2.40$\,cm for runner-up G-CVO-2. At maximum regional imbalance
($r=4$), errors are $0.1527^\circ$ and $2.27$\,cm, versus
$0.2766^\circ$ and $6.02$\,cm.

With disjoint samples, increasing imbalance from $r=1$ to $r=4$ raises
translation error by $1.03$\,cm for FP-CVO and $3.62$\,cm for G-CVO-2.
This smaller increase shows reduced sensitivity to regional density changes.

\begin{figure}[!t]

  \centering
  \includegraphics[width=\textwidth]{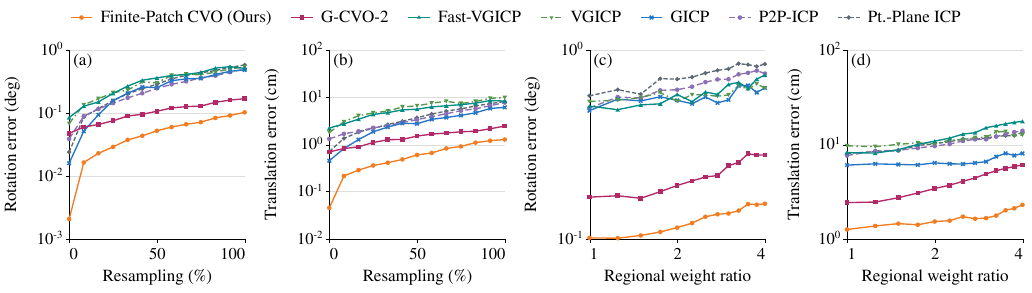}
  \caption{\textbf{Controlled sampling tests on KITTI 04.}
  (a,b) The moving cloud replaces a fraction $q$ of its sampled indices.
  (c,d) The two clouds use opposing regional sampling weights $(r,1)$ and $(1,r)$.
  Curves average three regions over 20 paired repetitions; vertical axes are logarithmic.
  Settings and mean $\pm$ standard deviation tables: Appendix~\ref{app:sampling_tests}.}
  \label{fig:sampling_tests}
\end{figure}

\subsection{Controlled Sampling Ablation}
\label{sec:exp_ablation}
\looseness=-1
We next test which components reduce sensitivity to these changes, using
four conditions from the same KITTI \texttt{04} inputs with balanced resampling
($q=50\%,100\%$, $r=1$) and density imbalance ($r=2,4$, disjoint $q=100\%$).
Each condition has 60 registrations (20 repetitions in three regions),
with identity initialization and matched preprocessing and precision.
Table~\ref{tab:unified_ablation_core} weights conditions equally, using successful
registrations for errors and all pairs for objective evaluations
(Appendix~\ref{app:unified_ablation}).

\looseness=-1
\noindent\textbf{Geometry and neighborhood coupling.}
Normal--tangent geometry and neighborhood coupling provide complementary gains.
Full and G1 couple candidates using normal--tangent geometry and empirical
covariance; U1 and K0 are uncoupled seed variants.
Normal--tangent geometry lowers mean translation error by $2.44$\,mm
without coupling (K0 to U1) and $2.49$\,mm with coupling (G1 to Full).
Coupling lowers it by $2.36$\,mm with empirical geometry (K0 to G1)
and $2.41$\,mm with normal--tangent geometry (U1 to Full).
The coupling gain from U1 to Full grows from $1.20$\,mm at $q=50\%$
to $4.06$\,mm at $r=4$,
directly addressing the sampling bias motivating Sec.~\ref{sec:intro}.

\looseness=-1
The isotropic control (G2) retains the normal scale in every direction,
raising translation error to $19.52$\,mm and rotation error to $0.1406^\circ$.
This favors normal--tangent geometry, which accommodates larger tangential
sampling offsets while retaining the original normal displacement penalty.

\Needspace{5\baselineskip}
\noindent\textbf{Internal displacement solve.}
Removing the query's pair-specific component ($\eta=1$, P2) raises translation
error from $14.03$ to $15.60$\,mm. Shared neighborhood constraints work better when each
pair retains room to adjust its representative position within the patch.

\looseness=-1
Uniform internal weights (P3) raise translation error to $15.90$\,mm. Keeping
the lowest-cost candidate in both the internal solve and kernel sum (P4)
raises it to $27.15$\,mm. These controls favor combining candidates according
to their support. One update (P1) gives $14.50$ vs.\ $14.03$\,mm for Full
with fewer evaluations ($43.40$ vs $44.20$), indicating a smaller gain
from iterative reweighting.

\noindent\textbf{Bidirectional aggregation.}
Forward- and reverse-only variants (D1/D2) trade accuracy for fewer queries,
raising translation error to $15.03$ and $15.13$\,mm versus $14.03$\,mm for Full.
Using both directions helps balance asymmetric support: each scan contributes
its own query neighborhoods, reducing reliance on either scan's sampling pattern.

\Needspace{7\baselineskip}
\looseness=-1
\noindent\textbf{Pose optimization.}
Trust-region optimization reduces objective evaluations by $38.2\%$, from
$71.50$ for Gauss--Newton (O1) to $44.20$ for Full. Evaluation reductions
range from $37.5\%$ to $38.9\%$ across conditions, with lower errors in each.
Measuring induced point motion lowers translation error from $14.77$\,mm
with the isotropic pose metric (O2) to $14.03$\,mm.

\subsection{Pose-Optimization Efficiency}
\begin{figure}[!htbp]
  \centering
  \includegraphics[width=.72\linewidth]{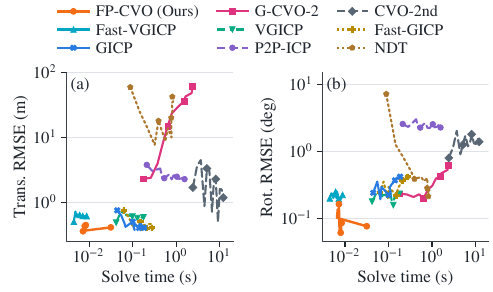}
  \caption{\textbf{Pose optimization on KITTI 04.}
  Trajectory RMSE versus mean pose-optimization time over 100 consecutive pairs,
  excluding I/O and preprocessing. Translation (a) and rotation (b) use
  13 point budgets (8k--32k), with logarithmic axes.}
  \label{fig:efficiency}
  \end{figure}

\label{sec:exp_efficiency}
Figure~\ref{fig:efficiency} compares trajectory RMSE and mean pose-optimization
time on 100 KITTI \texttt{04} pairs at 13 input point budgets (8k--32k).
Timing includes FP-CVO's internal patch solve and excludes I/O and preprocessing
(Appendix~\ref{app:settings_efficiency}).

FP-CVO achieves
the lowest rotational RMSE at all 13 budgets and the lowest translational
RMSE at eight, with substantially lower pose-optimization time than G-CVO-2 and
scalar-kernel second-order CVO (CVO-2nd). From 10k to 32k points, mean
optimization time remains below 10\,ms per pair, close to Fast-VGICP.

\par
\Needspace{4\baselineskip}
\section{Conclusion}
\label{sec:conclusion}
Finite-Patch CVO builds sampling-aware kernels from locally constrained
patches. Decoupled normal and tangential costs allow
along-surface adjustment while preserving normal constraints. Neighborhood
coupling reduces sensitivity to uneven sampling, and bidirectional averaging
balances support between scans. Experiments show improved accuracy.
Our displacement-based trust-region solver reduces objective evaluations
relative to Gauss--Newton. FP-CVO also optimizes poses substantially faster
than second-order G-CVO in the KITTI 04 timing sweep.

Contiguous surface loss remains challenging in ModelNet40. We will
investigate adaptive patch support for incomplete surfaces, lower overlap,
larger initial misalignment, and integration into complete odometry systems.

\FloatBarrier
\bibliographystyle{ieeenat_fullname}
\bibliography{main,references_related_work}

\clearpage
\newgeometry{top=22mm,bottom=22mm,left=20mm,right=20mm,footskip=11mm}
\appendix
\newenvironment{supplementarytext}{}{}
\setlength{\LTpre}{6pt}
\setlength{\LTpost}{8pt}
\captionsetup[table]{skip=5pt}

\section{Method Details and Derivations}
\label{app:derivatives}
This appendix expands the formulation in Sec.~\ref{sec:method}:
patch construction, representative allocation, the internal soft constraints,
and pose derivatives. The complete internal solve is specified in
Appendix~\ref{app:implementation}. The total query displacement combines
a shared query component with a candidate-specific query component.

\subsection{Base Geometry of a Finite Patch}
\label{sec:patch_representation}

For each $\bx_i\in X$, let $\bn_i$ denote its local surface normal and
let
\begin{equation}
\Pi_i=I_3-\bn_i\bn_i^\top
\label{eq:tangent_projector}
\end{equation}
be the projector onto the tangential directions. The base geometry around
$\bx_i$ has finite directional scales encoded by
\begin{equation}
C_i=s^2\bn_i\bn_i^\top+\tau_i^2\Pi_i,
\label{eq:finite_patch}
\end{equation}
where $s>0$ is the patch scale along the surface normal and $\tau_i>0$
is the scale along the tangential directions. The corresponding
quantities for $\bz_j\in Z$ are defined analogously in the moving frame.
This matrix supplies the geometric part of the finite-patch definition.
Its neighborhood constraints determine the shared query component used
in the final kernel responses in \eqref{eq:main_patch_kernel}.
Candidate-specific query components retain local flexibility.
Displacements range over $\R^3$, with finite directional scales penalizing
their magnitude along the normal and tangential directions.

For a local displacement $\bm d\in\R^3$ from the sampled point,
\begin{equation}
\bm d^\top C_i^{-1}\bm d
=
\frac{(\bn_i^\top\bm d)^2}{s^2}
+
\frac{\|\Pi_i\bm d\|^2}{\tau_i^2}.
\label{eq:patch_directional_scale}
\end{equation}
Thus, displacement is penalized more strongly along directions with a
smaller patch scale and more weakly along directions with a larger patch
scale. The normal scale is no larger than the tangential scale;
neighborhood support further shapes the
full patch's energy contours. The surface normals
and the scales $s$ and $\tau_i$ are estimated directly from the input
point clouds in Sec.~\ref{sec:patch}.

\subsection{Estimating the Base Geometry}
\label{sec:patch}

The representation in Sec.~\ref{sec:main_patches} combines local scale
matrices, neighborhood-constrained representatives, and additive responses.
We construct the scale matrices from the two input clouds using the shared
sampling scale $s$ as the normal displacement scale and a local tangential scale
for each point.

\paragraph{A shared sampling scale.}
Let $d_X$ and $d_Z$ denote the median nearest-neighbor spacings of the
two input point clouds, respectively. We define the shared sampling
scale as
\begin{equation}
s=\sqrt{d_Xd_Z}.
\label{eq:sampling_scale}
\end{equation}
The geometric mean treats the two sampling scales symmetrically and
provides the common normal scale used by both point clouds.

\paragraph{Surface normal and tangential scale.}
We estimate the unit surface normal $\bn_i$ from
the smallest-eigenvalue eigenvector of a local preprocessing covariance.
We request ten nearest neighbors, exclude the query itself and duplicates
with squared distance at most $10^{-16}$, and denote the remaining
neighbors by $\{\bx_{i_k}\}_{k=1}^{m_i}$. We define
\begin{equation}
\tau_i^2
=
\max\!\left\{
s^2,\;
\frac{1}{2m_i}
\sum_{k=1}^{m_i}
\|\bx_{i_k}-\bx_i\|^2
\right\}.
\label{eq:tangential_scale}
\end{equation}
The factor $1/2$ follows from the two tangential directions of a local
surface. If a tangential displacement $\bm d$ satisfies
$\mathbb E[\bm d\bm d^\top]=\tau^2\Pi_i$, then
\begin{equation}
\mathbb E\|\bm d\|^2
=
\tr(\tau^2\Pi_i)
=
2\tau^2.
\label{eq:tangent_moment}
\end{equation}
The implementation uses the three-dimensional neighbor distances in
\eqref{eq:tangential_scale} as a local estimate of this tangential
scale. We construct $\bn_j$ and $\tau_j$ in the same way for the moving
point cloud. Substituting these quantities into \eqref{eq:finite_patch}
determines $C_i$ and $C_j$. Since $\tau_i^2\ge s^2>0$, the resulting
patch matrices are positive definite. During a pose solve, they remain
fixed in their native frames; only the moving patch is rotated with $T$.

\subsection{Analytic Pairwise Representative Allocation}
\label{sec:profile}
\label{app:independent_limit}

We retain $T\bz_j=R\bz_j+\bm t$, $\br_{ij}=\bx_i-T\bz_j$,
and $D_j=RC_jR^\top$. Displacements are expressed in reference coordinates.
The representatives are $\bx_i-\bu_{ij}$ and
$T\bz_j-(\bm h_j+\bm d_{ij})$. Here $\bu_{ij}$ is the candidate-side
displacement, $\bm h_j$ the shared query component, and $\bm d_{ij}$
the candidate-specific query component. For fixed $\bm h_j$,
allocate the remaining displacements and gap by
\begin{equation}
\begin{aligned}
 \min_{\bu_{ij},\bm d_{ij},\bm e_{ij}}\quad&
 \tfrac12\|\bu_{ij}\|_{C_i^{-1}}^2
 +\tfrac12\|\bm d_{ij}\|_{[(1-\eta)D_j]^{-1}}^2\\
 &+\tfrac1{2b^2}\|\bm e_{ij}\|^2
 +\tfrac12\|\bm h_j\|_{(\eta D_j)^{-1}}^2\\
 \text{subject to}\quad&
 \bu_{ij}-\bm d_{ij}+\bm e_{ij}=\br_{ij}+\bm h_j.
\end{aligned}
\label{eq:pairwise_allocation}
\end{equation}
At $b=0$, fix $\bm e_{ij}=0$ and omit its penalty.
At $\eta=1$, fix $\bm d_{ij}=0$ and omit its penalty, as in ablation P2.

\paragraph{Eliminating pairwise variables.}
For $\bm y=\br_{ij}+\bm h_j$ and
$W_{ij}=[C_i+(1-\eta)D_j+b^2I_3]^{-1}$, a Lagrange multiplier gives
\begin{equation}
\begin{aligned}
 \bu_{ij}&=C_iW_{ij}\bm y,\\
 \bm d_{ij}&=-(1-\eta)D_jW_{ij}\bm y,\qquad
 \bm e_{ij}=b^2W_{ij}\bm y.
\end{aligned}
\label{eq:candidate_solution}
\end{equation}
Substitution gives $Q_{ij}(\bm h_j;T)$ in
\eqref{eq:main_internal_minimization}. The total query displacement is
$\bm h_{ij}=\bm h_j+\bm d_{ij}$, so each candidate retains its own query
representative through $\bm d_{ij}$. At $b=0$, the two
representatives of each individual pair coincide.

\begin{lemma}[Independent pairwise reduction]
\label{lem:independent_quadratic}
If the shared query component is allowed to vary independently for each pair,
then, with $P_{ij}=(C_i+D_j+b^2I_3)^{-1}$,
\begin{equation}
\begin{aligned}
 \bm h_{j\mid i}^{*}&=-\eta D_jP_{ij}\br_{ij},\\
 \bu_{ij}^{*}&=C_iP_{ij}\br_{ij},\qquad
 \bm h_{ij}^{*}=-D_jP_{ij}\br_{ij},\\
 \bm e_{ij}^{*}&=b^2P_{ij}\br_{ij}.
\end{aligned}
\label{eq:independent_representative}
\end{equation}
Here $\bm h_{j\mid i}^{*}$ is the shared query component preferred by
candidate $i$, while $\bm h_{ij}^{*}$ is its corresponding total query
displacement. The minimum is
\begin{equation}
 Q_{ij}^{(0)}(T)=\min_{\bm h}Q_{ij}(\bm h;T)
 =\tfrac12\br_{ij}^{\top}P_{ij}\br_{ij}.
\label{eq:independent_cost}
\end{equation}
\end{lemma}
\begin{proof}
Let $A=(\eta D_j)^{-1}$. The normal equation is
$(A+W_{ij})\bm h=-W_{ij}\br_{ij}$, whose unique solution is
$-\eta D_jP_{ij}\br_{ij}$. Substitution into
\eqref{eq:candidate_solution} yields the listed offsets and
$\bm d_{ij}^{*}=-(1-\eta)D_jP_{ij}\br_{ij}$.
The shared and candidate-specific query costs sum to the penalty with total
scale $D_j$. Substituting all offsets yields the stated quadratic.
Positive-definite patch matrices ensure uniqueness, including at $b=0$.
\end{proof}

\paragraph{Connection to the preliminary kernel.}
The independent seed kernel $k_{ij}^{(0)}=\exp(-Q_{ij}^{(0)}/\vartheta)$
uses the independently minimized pair cost. With $b=0$, $\vartheta=1$, and
empirical covariances in place of $C_i,C_j$, it equals
$k_{ij}^{\mathrm G}/\sigma^2$ in \eqref{eq:gcvo_kernel}.
In the final kernel $k_{ij}$, all candidates use the shared query
component $\bm h_j$ selected by their internal soft constraints.
Completing the square gives the exact relation
\begin{equation}
\begin{aligned}
 Q_{ij}(\bm h_j;T)=Q_{ij}^{(0)}(T)
 +\tfrac12\|\bm h_j-\bm h_{j\mid i}^{*}\|_{A+W_{ij}}^2.
\end{aligned}
\label{eq:shared_component_identity}
\end{equation}
Thus the final kernel response depends on how the candidate's preferred
component agrees with the shared query component.

\subsection{Soft Support Within the Finite Patch}
\label{app:gibbs}

For either direction, use the residual $\br_{qa}=\bx_i-T\bz_j$ and
the following query geometry, candidate geometry and sign:
\begin{equation}
\begin{array}{c|ccc}
 &G_q&N_{qa}&\sigma_q\\ \hline
 q=j,\ d=+&D_j&C_i&+1\\
 q=i,\ d=-&C_i&D_j&-1.
\end{array}
\label{eq:internal_directional_geometry}
\end{equation}
The reduced directional cost is
\begin{equation}
\begin{aligned}
 W_{qa}^{\eta}&=[N_{qa}+(1-\eta)G_q+b^2I_3]^{-1},\\
 Q_{qa}(\bm h;T)&=\tfrac12\|\bm h\|_{(\eta G_q)^{-1}}^2
 +\tfrac12\|\br_{qa}+\sigma_q\bm h\|_{W_{qa}^{\eta}}^2.
\end{aligned}
\label{eq:internal_directional_cost}
\end{equation}
In reverse queries, the reference patch supplies the shared query component;
its geometry is fixed while candidate geometry $D_j$ rotates.

\paragraph{Candidate constraints and their balance.}
Let $B_{qa}=(\eta G_q)^{-1}+W_{qa}^{\eta}$. Candidate $a$ prefers
$\bm h_{q\mid a}^{*}=-\sigma_q B_{qa}^{-1}W_{qa}^{\eta}\br_{qa}$.
Its reduced cost is the independent minimum plus the deviation penalty
in \eqref{eq:main_neighbor_constraint}. At a stationary point of the
internal support sum, the candidate constraints satisfy
\begin{equation}
 \sum_{a\in\calM_q} k_{qa}(T)B_{qa}
       (\bm h_q-\bm h_{q\mid a}^{*})=0.
\label{eq:internal_balance}
\end{equation}
This is a necessary stationarity condition; multiple local maxima can
exist. Positive-definite geometry makes the support sum continuous,
positive and vanishing at infinity, so it has a global maximum for
nonempty support. The finite sequence of internal updates below seeks a local solution.

\paragraph{Internal reweighted solve.}
Initialize $\bm h_q^{(0)}=0$ and $c_{qa}^{(0)}=Q_{qa}^{(0)}$ from
\eqref{eq:independent_cost}. For $r=0,\ldots,7$, form the internal weights
\begin{equation}
 p_{qa}^{(r)}=\frac{e^{-c_{qa}^{(r)}/\vartheta}}
                    {\sum_{c\in\calM_q}e^{-c_{qc}^{(r)}/\vartheta}},
\label{eq:internal_responsibilities}
\end{equation}
and compute
\begin{equation}
\begin{aligned}
 A_q^{(r)}&=(\eta G_q)^{-1}+\sum_a p_{qa}^{(r)}W_{qa}^{\eta},\\
 \bm b_q^{(r)}&=-\sigma_q\sum_a p_{qa}^{(r)}W_{qa}^{\eta}\br_{qa},\\
 \widetilde{\bm h}_q^{(r+1)}&=(A_q^{(r)})^{-1}\bm b_q^{(r)},\\
 \bm h_q^{(r+1)}&=(1-d_r)\bm h_q^{(r)}
                      +d_r\widetilde{\bm h}_q^{(r+1)}.
\end{aligned}
\label{eq:internal_common_solution}
\end{equation}
Set $d_0=1$ and $d_r=0.9$ thereafter, and refresh
$c_{qa}^{(r+1)}=Q_{qa}(\bm h_q^{(r+1)};T)$.
The seed-weighted update ($r=0$) initializes $\bm h_q^{(1)}$.
For $r=1,\ldots,7$, weights use the costs at $\bm h_q^{(r)}$.
At fixed pose and candidate set, the entropy variational lower bound on
the logarithm of the support sum is then tight at $\bm h_q^{(r)}$.
In exact arithmetic, damping toward the weighted quadratic minimizer
decreases or preserves that quadratic, so these seven updates cannot
decrease the support sum~\cite{granger2002multiscale_em_icp,myronenko2010cpd}.
This guarantee starts from $\bm h_q^{(1)}$ and does not cover the
seed initialization from $\bm h_q^{(0)}$.

After eight internal updates, set the shared query component
$\bm h_q=\bm h_q^{(8)}$, evaluate the final kernel
$k_{qa}=e^{-Q_{qa}(\bm h_q;T)/\vartheta}$, and return
$\psi_q=-\sum_a k_{qa}$. The conditional weights are confined to
the internal updates. The pose derivative follows this finite sequence,
including any residual dependence through $\bm h_q$.

\paragraph{Finite soft support.}
For every shared query component, $Q_{qa}(\bm h;T)\geq Q_{qa}^{(0)}$.
Consequently the final kernel is bounded by the independent seed kernel.
With fixed orientation, geometry and candidate
identities, translating the query to infinity sends every response to
zero. Every positive superlevel set of the summed response is therefore
bounded. The candidate-search radius separately determines which
observations enter the response sum.

\subsection{Candidate Support and Directional Reduction}
\label{sec:conditional}

For candidate limit $K$ and Euclidean support radius $\ell$, the geometric searches are
\begin{equation}
\begin{aligned}
 \calM_j^+(T)=\{i:{}&\bx_i\in\KNN_K(T\bz_j,X),\\
                       &\|\bx_i-T\bz_j\|\leq\ell\},\\
 \calM_i^-(T)=\{j:{}&\bz_j\in\KNN_K(T^{-1}\bx_i,Z),\\
                       &\|\bz_j-T^{-1}\bx_i\|\leq\ell\}.
\end{aligned}
\label{eq:candidates}
\end{equation}
Candidate sets are written using point indices; $\calM_j(T)$ in the
forward derivation denotes $\calM_j^+(T)$. The two distance expressions
agree under the rigid transformation. The effective $K_q$ counts retained candidates after the geometric and numerical validity checks.

Candidates with invalid geometry inverses or non-finite costs are
discarded. For $K_q=0$, the query response sum, gradient and curvature are
zero. An invalid query precision or internal system also produces a zero
query contribution. Every input query remains in the fixed denominator.

Let $\mathcal Q_+=\{1,\ldots,N_Z\}$ and
$\mathcal Q_-=\{1,\ldots,N_X\}$, with $N_+=N_Z$ and $N_-=N_X$.
The directional loss is
\begin{equation}
 L_d(T)=\frac1{N_d}\sum_{q\in\mathcal Q_d}\psi_q^d(T)
       =-\frac1{N_d}\sum_{q\in\mathcal Q_d}
                         \sum_{a\in\calM_q^d(T)}k_{qa}^d(T).
\label{eq:direction_loss}
\end{equation}
We use $L=\tfrac12(L_++L_-)$ for nonempty input clouds. Empty support in
one or both directions has a defined zero contribution. If every response
vanishes, the objective and derivatives contain no corrective pose signal.
A trial that loses every response cannot improve a strictly negative
current objective.

\paragraph{Normalization during optimization.}
\label{app:normalization}
The point counts $N_d$ are fixed for the supplied point clouds. Candidate identities
are held fixed for local differentiation and rebuilt at every trial pose;
candidate counts do not enter an averaging denominator. Trial scoring
repeats the same internal updates and final kernel sums as current-pose
evaluation, with every input query retained in the directional normalizer.

\subsection{Pose Derivatives of the Query Energy}
\label{app:pose_derivatives}
\label{sec:local_model}
\label{app:precision_derivative}

All differentials below hold candidate identities and query parameters
fixed. For the right perturbation
$\bxi=[\bomega^\top,\bv^\top]^\top$,
\begin{equation}
 T\exp(\bxi^\wedge)\bz_j
 =R\bz_j+\bm t+R(\bomega^\wedge\bz_j+\bv)
 +O(\|\bxi\|^2),
\label{eq:point_expansion}
\end{equation}
so, at zero increment,
\begin{equation}
\begin{aligned}
 \dd\br_{ij}&=J_{ij}\dd\bxi,\qquad J_{ij}=[R\bz_j^\wedge,-R],\\
 \dd D_j&=R\bigl[(\dd\bomega)^\wedge C_j
                  -C_j(\dd\bomega)^\wedge\bigr]R^\top.
\end{aligned}
\label{eq:shape_derivative}
\end{equation}
Reference geometry stays fixed, and
$\dd P_{ij}=-P_{ij}(\dd D_j)P_{ij}$.

\paragraph{Seed cost.}
The independent seed cost $Q_{ij}^{(0)}$ has differential
\begin{equation}
 \dd Q_{ij}^{(0)}
 =(P_{ij}\br_{ij})^\top\dd\br_{ij}
 -\tfrac12(P_{ij}\br_{ij})^\top(\dd D_j)P_{ij}\br_{ij}.
\label{eq:pair_cost_differential}
\end{equation}
It includes rotation of the moving geometry. The independent offsets
are exact minimizers, so their derivatives cancel by stationarity.

\paragraph{Internal candidate cost.}
For either direction, let
$\bm\lambda_{qa}=W_{qa}^{\eta}(\br_{qa}+\sigma_q\bm h_q)$ and
$\bm\nu_q=(\eta G_q)^{-1}\bm h_q$.
Differentiating while holding the shared query component fixed gives
\begin{equation}
\begin{aligned}
 \dd_TQ_{qa}={}&\bm\lambda_{qa}^\top\dd\br_{qa}
 -\tfrac\eta2\bm\nu_q^\top(\dd G_q)\bm\nu_q\\
 &-\tfrac12\bm\lambda_{qa}^\top
 [\dd N_{qa}+(1-\eta)\dd G_q]\bm\lambda_{qa}.
\end{aligned}
\label{eq:internal_cost_differential}
\end{equation}
For forward queries, $\dd G_q=\dd D_j$ and $\dd N_{qa}=0$;
for reverse queries, $\dd G_q=0$ and $\dd N_{qa}=\dd D_j$.
The residual retains its main-text sign in both cases; $\sigma_q$
accounts for the query role in the offset.

\paragraph{Differentiating the finite internal solve.}
At internal update $r$, the weight differential is
\begin{equation}
 \dd p_{qa}^{(r)}=-\frac{p_{qa}^{(r)}}{\vartheta}
 \left(\dd c_{qa}^{(r)}-\sum_c p_{qc}^{(r)}\dd c_{qc}^{(r)}\right).
\label{eq:internal_weight_differential}
\end{equation}
For $r=0$, use the seed differential in
\eqref{eq:pair_cost_differential}. Write $S_q=(\eta G_q)^{-1}$, so
$\dd S_q=-\eta S_q(\dd G_q)S_q$ and
$\dd W_{qa}^{\eta}=-W_{qa}^{\eta}[\dd N_{qa}+(1-\eta)\dd G_q]W_{qa}^{\eta}$.
Suppressing the internal-update superscript in each linear system,
\begin{equation}
\begin{aligned}
 \dd A_q&=\dd S_q+\sum_a[(\dd p_{qa})W_{qa}^{\eta}
                         +p_{qa}\dd W_{qa}^{\eta}],\\
 \dd\bm b_q&=-\sigma_q\sum_a\bigl[
  (\dd p_{qa})W_{qa}^{\eta}\br_{qa}
  +p_{qa}(\dd W_{qa}^{\eta})\br_{qa}\\
 &\hspace{42mm}+p_{qa}W_{qa}^{\eta}\dd\br_{qa}\bigr],\\
 \dd\widetilde{\bm h}_q&=A_q^{-1}
              [\dd\bm b_q-(\dd A_q)\widetilde{\bm h}_q].
\end{aligned}
\label{eq:finite_internal_differential}
\end{equation}
Propagate the same damping as in \eqref{eq:internal_common_solution}:
$\dd\bm h^{(r+1)}=(1-d_r)\dd\bm h^{(r)}
+d_r\dd\widetilde{\bm h}^{(r+1)}$.
The refreshed cost has total differential
\begin{equation}
 \dd c_{qa}^{(r+1)}=\dd_TQ_{qa}
 +(S_q\bm h_q^{(r+1)}+\sigma_q\bm\lambda_{qa})^\top
                                      \dd\bm h_q^{(r+1)},
\label{eq:total_candidate_differential}
\end{equation}
where \eqref{eq:internal_cost_differential} gives $\dd_TQ_{qa}$ and
$\bm\lambda_{qa}$ is evaluated at that internal update. Finally,
\begin{equation}
 \dd\psi_q=\frac1{\vartheta}\sum_{a\in\calM_q}
                 k_{qa}\,\dd c_{qa}^{(8)}.
\label{eq:complete_query_gradient}
\end{equation}
This proves \eqref{eq:main_total_gradient} for the executed finite solve.
At an exactly stationary internal solution, the weighted displacement
chain cancels by \eqref{eq:internal_balance}. We retain this chain when
differentiating the eight executed updates.

\subsubsection{Local Curvature Model}
\label{app:soft_hessian}
Using the seed precision $P_{qa}$ and residual Jacobian $J_{qa}$, we form
\begin{equation}
 H_q=\frac1{\vartheta}\sum_{a\in\calM_q}
             k_{qa}J_{qa}^{\top}P_{qa}J_{qa},\qquad H_q\succeq0.
\label{eq:candidate_system}
\end{equation}
This positive-semidefinite model omits second-order geometry and internal-solve
terms. The gradient retains their complete first-order effects.
Using the same fixed query counts as the objective, assemble
\begin{equation}
\begin{aligned}
 \bg&=\tfrac12\sum_{d\in\{+,-\}}\frac1{N_d}
                         \sum_{q\in\mathcal Q_d}\bg_q,\\
 H&=\tfrac12\sum_{d\in\{+,-\}}\frac1{N_d}
                         \sum_{q\in\mathcal Q_d}H_q,\\
 m(\bxi)&=\bg^\top\bxi+\tfrac12\bxi^\top H\bxi.
\end{aligned}
\label{eq:quadratic_model}
\end{equation}
Zero-support queries contribute zero derivatives while remaining in $N_d$.
The trust-region test compares this prediction with the recomputed trial
objective using the same fixed normalizers.

\subsection{A Point-Cloud-Induced Displacement Metric}
\label{sec:metric}

The local model in \eqref{eq:quadratic_model} predicts how the objective
changes with the pose increment $\bxi$. A trust-region step also requires
a measure of the size of that increment. Directly using the Euclidean
norm of $\bxi$ mixes angular and translational coordinates. We instead
measure the step by the average first-order point displacement it induces
on the moving cloud.

For a moving point $\bz_j$, \eqref{eq:point_expansion} gives the
first-order displacement
\[
R(\bomega^\wedge\bz_j+\bv)
=
-R
\begin{bmatrix}
\bz_j^\wedge&-I_3
\end{bmatrix}
\bxi.
\]
Define
\begin{equation}
B_j
=
\begin{bmatrix}
\bz_j^\wedge&-I_3
\end{bmatrix}
\in\R^{3\times6}.
\label{eq:B}
\end{equation}
The first-order displacement is therefore $-RB_j\bxi$. Since $R$ is
orthogonal, its squared magnitude is $\|B_j\bxi\|^2$. Averaging over the
moving cloud gives the mean squared first-order displacement
\[
\frac1{N_Z}
\sum_{j=1}^{N_Z}
\|B_j\bxi\|^2.
\]
Because
$\|B_j\bxi\|^2=\bxi^\top B_j^\top B_j\bxi$,
this average is a quadratic form in $\bxi$. We therefore define
\begin{equation}
M
=
\frac1{N_Z}
\sum_{j=1}^{N_Z}
B_j^\top B_j.
\label{eq:metric}
\end{equation}
Then
\begin{equation}
\bxi^\top M\bxi
=
\frac1{N_Z}
\sum_{j=1}^{N_Z}
\|B_j\bxi\|^2.
\label{eq:rms_displacement}
\end{equation}
Thus $\sqrt{\bxi^\top M\bxi}$ is the RMS first-order point displacement,
in the same distance units as the input coordinates. In particular,
rotational and translational components are compared through the point
motion they induce rather than through their raw coordinates.

We use the numerically regularized matrix
\begin{equation}
\begin{aligned}
M_\epsilon
&=
\tfrac12(M+M^\top)
+
\epsilon_M I_6,\\
\epsilon_M
&=
10^{-12}
\max\!\left(
\frac{\tr(M)}6,
1
\right).
\end{aligned}
\label{eq:metric_regularization}
\end{equation}
The block structure of $M$ is derived in
Appendix~\ref{app:metric_blocks}. Its regularized form $M_\epsilon$
measures the trust-region step; the seed precision $P_{ij}$ instead enters the initialization and
positive step matrix. The internal response uses $W_{ij}$.

\subsubsection{Block Structure of the Displacement Metric}
\label{app:metric_blocks}

Using
$(\bz^\wedge)^\top=-\bz^\wedge$,
one point contributes
\begin{equation}
B_j^\top B_j
=
\begin{bmatrix}
\|\bz_j\|^2I_3-\bz_j\bz_j^\top
&
\bz_j^\wedge\\
-\bz_j^\wedge
&
I_3
\end{bmatrix}.
\label{eq:metric_blocks}
\end{equation}
Let
\[
\bar{\bz}
=
N_Z^{-1}
\sum_j\bz_j.
\]
Averaging gives
\begin{equation}
M
=
\begin{bmatrix}
A
&
(\bar{\bz})^\wedge\\
-(\bar{\bz})^\wedge
&
I_3
\end{bmatrix},
\qquad
A
=
\frac1{N_Z}
\sum_j
\left(
\|\bz_j\|^2I_3-\bz_j\bz_j^\top
\right).
\label{eq:metric_average}
\end{equation}
The upper-left block measures point displacements induced by rotation;
the lower-right block measures translation; and the cross blocks encode
their coupling about the chosen coordinate origin. For a pure
translation,
$\bxi^\top M\bxi=\|\bv\|^2$.
For a pure rotation, it equals the average squared rotational point
displacement. The quadratic form may be singular for degenerate point
configurations, motivating the regularization in
\eqref{eq:metric_regularization}.

\subsection{Generalized Trust-Region Optimization}
\label{sec:solver}

Because the local model uses fixed support and approximate curvature, we
control the size of each proposed update and test its effect on the full
objective. Combining the model with the displacement metric gives the
six-dimensional trust-region subproblem,
\begin{equation}
\begin{aligned}
\min_{\bxi\in\R^6}\quad&
\bg^\top\bxi
+
\tfrac12\bxi^\top H\bxi\\
\text{subject to}\quad&
\bxi^\top M_\epsilon\bxi
\leq
\Delta^2.
\end{aligned}
\label{eq:trust_region}
\end{equation}
The radius $\Delta$ thus controls a regularized RMS-displacement
measure, rather than the unscaled length of a six-vector.

\paragraph{Solution of the quadratic subproblem.}
We solve the generalized trust-region problem in the metric induced by $M_\epsilon$.
The generalized-eigenvalue reduction, optimality conditions, and numerical multiplier
solver are given in Appendix~\ref{app:trust_region_solver}.

\paragraph{Acceptance against the objective at the trial pose.}
The candidate pose and predicted decrease are
\begin{equation}
\begin{aligned}
T_{\mathrm{trial}}
&=
T\exp(\bxi^\wedge),\\
\Delta m
&=
-\bg^\top\bxi
-
\tfrac12\bxi^\top H\bxi.
\end{aligned}
\label{eq:trial}
\end{equation}
At $T_{\mathrm{trial}}$, we rebuild both candidate directions, rotate
the patch matrices, and repeat all internal displacement updates.
We sum the resulting responses with \eqref{eq:direction_loss}; empty
queries contribute zero and the directional denominators stay fixed.
The measured
improvement and agreement ratio are
\begin{equation}
\Delta L
=
L(T)-L(T_{\mathrm{trial}}),
\qquad
\rho
=
\frac{\Delta L}{\Delta m}.
\label{eq:agreement}
\end{equation}
We evaluate this ratio only for finite objective values and finite
$\Delta m>0$. A non-finite trial objective is rejected and contracts the
radius by a factor of four.
A ratio below $0.25$, or a non-finite ratio, contracts the radius by a
factor of four. A ratio above $0.75$ doubles it when the step reaches
the boundary; otherwise the radius is unchanged. Acceptance requires
$\Delta L\geq0$ and a finite $\rho\geq0$.

A rejected proposal leaves $T$ unchanged. We adjust the radius and may
solve another subproblem using the same assembled local model. Radius
initialization and the update and retry rules are specified in
Appendix~\ref{app:radius_updates}.

\subsubsection{Solution of the Generalized Trust-Region Subproblem}
\label{app:trust_region_solver}

Let $V\in\R^{6\times6}$ contain generalized eigenvectors such that
\begin{equation}
HV
=
M_\epsilon V\Lambda,
\qquad
V^\top M_\epsilon V
=
I_6,
\label{eq:generalized_eigen}
\end{equation}
where $\Lambda=\diag(\lambda_1,\ldots,\lambda_6)$.
The change of coordinates $\bxi=V\bzeta$ and $\bc=V^\top\bg$ reduces
\eqref{eq:trust_region} to
\begin{equation}
\min_{\|\bzeta\|\leq\Delta}
\bc^\top\bzeta
+\tfrac12\bzeta^\top\Lambda\bzeta.
\label{eq:whitened_tr}
\end{equation}
The constraint is now an ordinary Euclidean ball. The standard
trust-region optimality conditions~\cite{more1983trust} introduce a
scalar multiplier $\mu$ satisfying
\begin{equation}
\begin{gathered}
(\Lambda+\mu I_6)\bzeta=-\bc,
\qquad\Lambda+\mu I_6\succeq0,\\
\mu\geq0,
\quad\|\bzeta\|\leq\Delta,
\quad\mu(\|\bzeta\|^2-\Delta^2)=0.
\end{gathered}
\label{eq:tr_kkt}
\end{equation}
For nonsingular denominators,
\begin{equation}
\zeta_a=-\frac{c_a}{\lambda_a+\mu},
\qquad\mu\geq\max(0,-\lambda_{\min}).
\label{eq:secular}
\end{equation}
If the unconstrained solution is feasible, $\mu=0$; otherwise the
multiplier is chosen to satisfy $\|\bzeta\|=\Delta$. Singular cases
are handled in the corresponding eigenspace rather than by dividing by
zero. We use bracketing and bisection for $\mu$;
the numerical limits are reported in Appendix~\ref{app:implementation}.

\section{Implementation and Reproducibility Details}
\label{app:implementation}

This section specifies the internal FP query evaluation and scene-scale execution
settings. Dataset-specific input preparation is given in
Appendix~\ref{app:experiment_settings}, and the controlled sampling
protocol is detailed in Appendix~\ref{app:sampling_tests}.

\subsection{Preprocessing and Query Inputs}
\label{app:preprocessing}

We compute $d_X$ and $d_Z$ as the medians of the
non-self nearest-neighbor distances in the two raw point clouds, and
$s$ is then obtained from \eqref{eq:sampling_scale}.
For the four scene-scale benchmarks, we voxelize each input at the width
$h$ in Table~\ref{tab:scene_configuration} and use that resolution
throughout registration.
We use \texttt{small\_gicp::preprocess\_points} with ten preprocessing
neighbors; thread counts are recorded with each experiment.
Normals are estimated from preprocessing covariance, and patch matrices
are constructed using \eqref{eq:tangential_scale} and
\eqref{eq:finite_patch}. Native patch matrices remain fixed during a pose
solve. Table~\ref{tab:scene_configuration} lists the candidate limit $K$,
support radius $\ell$, bandwidths, temperatures, and outer-iteration
limits for these benchmarks. Sampling, ablation, and efficiency tests use
the corresponding dataset configuration, with ablations changing only
the component under test. The displacement-scale split is
$\eta=0.1$ by default; ablation P2 uses $\eta=1$.

\begin{table}[t]
\centering
\caption{FP-CVO configurations for the four scene-scale benchmarks.
$h$ is voxel width and $s$ is the input sampling scale in
\eqref{eq:sampling_scale}. Arrows indicate the two successive optimization
stages; $N_0+N_1$ gives their maximum outer-iteration counts.}
\label{tab:scene_configuration}
\scriptsize
\setlength{\tabcolsep}{2pt}
\renewcommand{\arraystretch}{1.12}
\begin{tabular}{lcccccc}
\toprule
\rowcolor{tableheader}
Dataset & $h$ & $K$ & $\ell$ & $b_0\!\to\!b_1$ & $\vartheta_0\!\to\!\vartheta_1$ & $N_0\!+\!N_1$ \\
\midrule
KITTI 00--10 & $21s$ & 32 & $448s$ & $112s\!\to\!0$ & $1\!\to\!0.75$ & $80\!+\!80$ \\
ETH3D & $0.875s$ & 16 & $112s$ & $16s\!\to\!0$ & $1\!\to\!1$ & $80\!+\!80$ \\
nuScenes & $21s$ & 32 & $448s$ & $112s\!\to\!0$ & $1\!\to\!0.75$ & $80\!+\!80$ \\
Waymo & $7s$ & 32 & $112s$ & $28s\!\to\!0$ & $1\!\to\!0.75$ & $80\!+\!80$ \\
\bottomrule
\end{tabular}
\end{table}

\subsection{Finite-Patch Query Evaluation}
\label{app:inner_implementation}

At every evaluated pose, form the independent seed costs
$Q_{qa}^{(0)}$ and initialize the internal weights with
\eqref{eq:internal_responsibilities}. Execute eight internal updates,
each with a $3\times3$ solve,
using \eqref{eq:internal_common_solution}: the first update is undamped
and the remaining updates use damping $0.9$. Refresh the reduced costs
after every update, and use them to form the next internal weights.
The shared query component after eight updates
$\bm h_q^{(8)}$ determines the final kernel
$k_{qa}=e^{-Q_{qa}(\bm h_q^{(8)};T)/\vartheta}$, and the query returns
the negative sum of these responses. The weights determine the internal
displacement updates, and the final kernel values determine the query score.

Trial scoring evaluates these query energies and retains the internal solve
quantities. At the initial pose and after acceptance, we also form the pose
gradient and local curvature. Accepted query quantities are reused for this
derivative computation.

Candidate support is fixed during differentiation and rebuilt for each
trial evaluation. Discard candidates with an invalid seed or residual
precision or a non-finite cost, then set $K_q$ to the retained count.
For $K_q=0$, the query has zero energy, gradient and curvature.
An invalid query precision or internal solve also returns a zero
contribution. For nonempty valid queries, the returned energy is
$\psi_q=-\sum_{a\in\calM_q}k_{qa}$, with its full pose gradient through
all eight internal updates given by \eqref{eq:complete_query_gradient}.

Every directional reduction divides loss, gradient and curvature by
the full scan count $N_d$, including zero-contribution queries. This
denominator is fixed for the supplied point clouds. Empty directional support
contributes zero, and trial acceptance follows the objective decrease
and agreement ratio. If all responses vanish, no corrective signal remains.

\paragraph{Stable soft evaluation.}
For nonempty support, shift the current internal costs by
$m_q^{(r)}=\min_a c_{qa}^{(r)}$ and compute
\begin{equation}
\begin{aligned}
 w_{qa}^{(r)}&=e^{-(c_{qa}^{(r)}-m_q^{(r)})/\vartheta},\\
 p_{qa}^{(r)}&=w_{qa}^{(r)}/\sum_c w_{qc}^{(r)}.
\end{aligned}
\label{eq:stable_query_evaluation}
\end{equation}
This shift stabilizes only the internal solve. The output uses the
unshifted responses $e^{-Q_{qa}(\bm h_q^{(8)};T)/\vartheta}$, preserving
their absolute amplitudes in the additive query score. A response that
underflows contributes zero.
The query and directional reductions above define the FP-CVO pipeline
used by the benchmark, sampling, and efficiency experiments. Ablation
controls replace only the components identified in
Appendix~\ref{app:unified_ablation}, and baselines follow their native
implementations.

\begin{algorithm}[t]
\caption{Evaluate one finite-patch query}
\label{alg:query}
\normalsize
\begin{algorithmic}[1]
\Require Pose $T$, query $q$, patch geometry and parameters
\Ensure Query energy $\psi_q$, gradient $\bg_q$, positive-semidefinite $H_q$
\State Build the directional geometric candidate set $\calM_q(T)$.
\For{each candidate pair $(i,j)$}
    \State Form $\br_{ij}$, $D_j$, $P_{ij}$ and $W_{qa}^{\eta}$.
    \State Evaluate $Q_{qa}^{(0)}$; discard invalid candidate quantities.
\EndFor
\State Set $K_q$ to the number of retained candidates.
\If{$K_q=0$ or the query precision is invalid}
    \State \Return $0,\,0,\,0$; retain the query in $N_d$
\EndIf
\State Initialize $\bm h_q^{(0)}=0$ and $c_{qa}^{(0)}=Q_{qa}^{(0)}$.
\For{$r=0,\ldots,7$}
    \State Form $p_{qa}^{(r)}$ with \eqref{eq:stable_query_evaluation}.
    \State Solve and damp \eqref{eq:internal_common_solution}.
    \If{the internal system or solution is invalid}
        \State \Return $0,\,0,\,0$; retain the query in $N_d$
    \EndIf
    \State Refresh $c_{qa}^{(r+1)}=Q_{qa}(\bm h_q^{(r+1)};T)$.
\EndFor
\State Evaluate $k_{qa}=e^{-c_{qa}^{(8)}/\vartheta}$ and $\psi_q=-\sum_a k_{qa}$.
\State Assemble $\bg_q$ with \eqref{eq:complete_query_gradient} and $H_q$
       with \eqref{eq:candidate_system}.
\State \Return $\psi_q,\bg_q,H_q$
\end{algorithmic}
\end{algorithm}

\subsection{Pose Solver}
\label{app:pose_solver}

Algorithm~\ref{alg:registration} summarizes one trust-region optimization
stage with fixed bandwidth and temperature, for supplied point clouds
and patch geometry. The four scene-scale benchmarks use the two-stage
settings in Table~\ref{tab:scene_configuration}, with the same voxel
width, candidate limit, and support radius in both stages. The second
stage starts from the first-stage pose and reinitializes the trust-region
state, including its radius. Each stage permits up to 80 outer iterations
and uses the stopping tests in Appendix~\ref{app:stopping}.
Query evaluation follows
Algorithm~\ref{alg:query}; execution details are recorded in
Appendix~\ref{app:evaluation_execution}.

\begin{algorithm}[t]
\caption{One FP-CVO pose-optimization stage}
\label{alg:registration}
\small
\begin{algorithmic}[1]
\Require Nonempty clouds $X,Z$ and their patch geometry; initial pose
$T_{\mathrm{init}}$; query and solver parameters
\Ensure Pose $T$ mapping $Z$ to $X$, or a failure status
\State $T\gets T_{\mathrm{init}}$.
\State Construct $M_\epsilon$; evaluate the initial query systems.
\If{an assembled system is non-finite}
    \State \Return $T$ with a failure status
\EndIf
\State Form $L,\bg,H$ using the fixed full scan counts.
\State Initialize the radius from that initial system.
\For{each outer iteration within the iteration limit}
    \State Reuse the current system if cached; otherwise evaluate
    $L,\bg,H$ with Algorithm~\ref{alg:query} and \eqref{eq:main_objective}.
    \State Propose steps with \eqref{eq:trust_region}; reject non-finite steps
    or non-finite/nonpositive predicted decreases.
    \State Refresh trial queries and evaluate $L(T_{\rm trial})$.
    \State Reject a non-finite trial objective.
    \State For valid trials, compute $\Delta L,\rho$ using \eqref{eq:agreement}.
    \State Accept only if $\Delta L\geq0$ and $\rho$ is finite with $\rho\geq0$.
    \State Adjust $\Delta$; retry rejected proposals up to the limit.
    \If{no proposal is accepted}
        \State \textbf{break}
    \EndIf
    \State Set $T\gets T_{\rm trial}$ and $L\gets L(T_{\rm trial})$.
    \If{both increment stopping tests hold}
        \State \textbf{break}
    \EndIf
    \State Form and cache $\bg,H$ from the retained accepted query quantities.
\EndFor
\State \Return $T$
\end{algorithmic}
\end{algorithm}

\subsection{Radius Initialization, Updates, and Retries}
\label{app:radius_updates}

At the start of each optimization stage, define the damped direction
\begin{equation}
\bxi_{\mathrm{LM}}
=
-(H+10^{-3}I_6)^{-1}\bg.
\label{eq:lm_initial}
\end{equation}
With the translation threshold $\epsilon_t$ defined below,
initialize
\begin{equation}
\Delta_{\mathrm{init}}
=
\max\!\left\{
\sqrt{
\bxi_{\mathrm{LM}}^\top
M_\epsilon
\bxi_{\mathrm{LM}}
},
\epsilon_t
\right\}.
\label{eq:radius_initial}
\end{equation}
The solver then computes steps from \eqref{eq:trust_region}.

The multiplier solver permits at most eighty upper-bound expansions and
eighty bisection iterations. It also handles the spectral hard case in
which the projected gradient is orthogonal to a minimum
eigenspace~\cite{more1983trust}.
Following the standard trust-region update rule~\cite{nocedal2006numerical}, we set
\begin{equation}
\Delta^+
=
\begin{cases}
0.25\Delta,
&
\rho<0.25
\text{ or }
\rho
\text{ is non-finite},
\\
2\Delta,
&
\rho>0.75
\text{ and the boundary is reached},
\\
\Delta,
&
\text{otherwise}.
\end{cases}
\label{eq:radius_rule}
\end{equation}
At most ten trial steps are attempted per outer iteration. If none is
accepted, the solve stops at the retry limit without convergence. The support and
precision used in the local system remain those of the current pose
during these retries. The complete objective is reevaluated at each trial.

Non-finite steps or trial objectives, and non-finite
or nonpositive predicted decreases cannot be accepted.
With a finite current local system and trial objective, a trial is accepted when
the measured decrease is nonnegative and
$\rho$ is finite with $\rho\geq0$; otherwise the trust-region radius is
updated and the step is retried.

\subsection{Stopping Conditions}
\label{app:stopping}

The increment thresholds are
\begin{equation}
\begin{aligned}
\epsilon_t
&=
0.01s,\\
r_{\mathrm{RMS}}
&=
\sqrt{
\frac1{N_Z}
\sum_j
\|\bz_j\|^2
},\\
\epsilon_R
&=
\frac{
\epsilon_t
}{
\max(
r_{\mathrm{RMS}},
\epsilon_t
)
}.
\end{aligned}
\label{eq:stopping_thresholds}
\end{equation}
A solve is marked converged only when both
\begin{equation}
\|\bomega\|<\epsilon_R,
\qquad
\|\bv\|<\epsilon_t
\label{eq:stopping_tests}
\end{equation}
hold.

\subsection{Evaluation and Execution}
\label{app:evaluation_execution}

\paragraph{Computational terms.}
An \emph{internal update} solves one $3\times3$ system for a query's
shared component and refreshes its candidate costs. The default internal
solve executes eight such updates per query evaluation. An \emph{outer
iteration} proposes a pose update and may test multiple trial poses.
An \emph{objective evaluation} computes $L(T)$ by refreshing candidate
neighborhoods and rotated patch geometry, solving the internal displacements,
and aggregating kernel responses. Counts include initial and trial objective
evaluations in both optimization stages. Trial scoring in both the trust-region
and Gauss--Newton solvers computes $L$ only. After acceptance, gradient and
curvature assembly reuses the retained query quantities without another
objective evaluation. Cached local systems are reused at subsequent iterations.
\emph{Pose-optimization time}, also labeled solve time, is the measured
elapsed time for pose optimization. Reported counts and times cover both
optimization stages, with timing conditions stated for each experiment.

\paragraph{Arithmetic precision.}
Input coordinates and nearest-neighbor sampling-scale distances use
FP32 storage. Geometric construction and query, seed and residual
precision preparation, including $P_{ij}$ and $W_{qa}^{\eta}$, use FP64.
The internal $3\times3$ solve uses compensated FP32-pair arithmetic.
The CUDA query implementation represents pairwise arithmetic,
soft-response accumulation, and their derivatives by compensated pairs
of FP32 numbers. Transcendental functions are evaluated on the represented
value in FP64, and the outer six-dimensional pose solve uses FP64.
Fast-math transformations are disabled throughout this mixed-precision implementation.

At an evaluated pose, transformed points, rotated patch matrices, and
their precision data are shared between query directions. A
generation-aware cache reuses unchanged geometry while refreshing
pose-dependent quantities. The seed precision $P_{ij}$ supplies the initialization and positive
step matrix, while $W_{qa}^{\eta}$ supplies the internal reduced cost.
The state stores the eight internal updates and accumulates final kernel
responses at the computed shared query component. The gradient differentiates the
executed solves, their damping and refreshed weights, including rotation
of the moving geometry, as derived in
\eqref{eq:complete_query_gradient}.

The default scene-scale query kernel supports up to 32 candidates.
Queries are evaluated in parallel, and an accepted system can be reused at the next outer
iteration. The resident process caches input clouds across requests;
each registration starts with fresh pose and solver state. Numeric
repeatability of a complete registration also depends on preprocessing
and reduction order; this is distinct from fixed-geometry query
evaluation.

\section{Experimental Setup}
\label{app:experiment_settings}

This appendix specifies the benchmark inputs, execution settings, and
evaluation protocols. Each Finite-Patch CVO estimate maps the moving cloud
to the reference cloud and starts from identity. For sequential scans,
estimated relative poses are composed to obtain trajectories.
The C++ implementation uses \texttt{small\_gicp}~\cite{koide2024smallgicp}, Eigen, and OpenMP.
In the CUDA implementation, query evaluation runs on the GPU, while
preprocessing and the six-dimensional pose solve run on the CPU.
Arithmetic precision is specified in Appendix~\ref{app:evaluation_execution}.
CPU thread counts follow the method- and experiment-specific settings below.
All GPU runs use a single NVIDIA RTX 5880 Ada.
FP-CVO benchmark, sampling, and efficiency measurements use the full
pipeline in Sec.~\ref{sec:method}; ablation runs replace only the
components listed in Appendix~\ref{app:unified_ablation}. Baselines use
native implementations, with the task-specific settings below.

\subsection{KITTI Odometry}
\label{app:settings_kitti}

\paragraph{Inputs and baseline settings.}
We use consecutive Velodyne scans from the 11 sequences with public
ground truth, \texttt{00--10}, comprising 23,190 pairs. Finite-Patch CVO
applies the $0.205^\circ$ vertical beam calibration correction of the
Velodyne HDL-64E LiDAR and registers each scan pair independently
from identity. Baselines retain their reported preprocessing and
initialization settings.

\paragraph{Evaluation.}
The composed LiDAR trajectory is transformed to the camera frame using
the calibrated extrinsic $C$: $\hat P_k^{\rm cam}=C\hat P_k C^{-1}$.
This trajectory is evaluated directly against the camera-frame ground
truth $G_k$. Segment starts are spaced ten frames apart. For each
nominal length $L\in\{100,200,400,800\}\,\mathrm m$, the endpoint is
the first frame whose ground-truth traveled distance exceeds $L$ from
the start. For a valid segment $(k,j)$, let
\begin{equation}
 E_{k,j}=\bigl((\hat P_k^{\rm cam})^{-1}\hat P_j^{\rm cam}\bigr)^{-1}
          (G_k^{-1}G_j).
\end{equation}
Translation error is $100\|t(E_{k,j})\|/L$ percent and rotation error is
$\angle R(E_{k,j})/L$ degrees per meter, using the nominal length $L$.
We average over valid segments within each sequence, then give the
11 sequence means equal weight.

\paragraph{Baseline provenance.}
G-CVO-2 is reproduced locally on all 23,190 pairs using the released
implementation~\cite{gcvo2026repository} at commit \texttt{ea3de389}
and configuration \texttt{cf\_B\_eigclamp.yaml}. It uses centroid voxels
of $0.25\,\mathrm m$, the $0.205^\circ$ vertical correction,
first-pair bandwidth \texttt{l\_init=1.0}, and native warm-start
initialization after the first pair. Its estimated trajectories are reevaluated
using the four segment lengths above. Tables~\ref{tab:kitti_main}
and~\ref{tab:kitti_full} report the same sequence means and population
standard deviations across the 11 sequences. ICP, NDT, GICP, CVO-1,
Fast-VGICP, and G-CVO-1 retain the published sequence errors and means~\cite{zhang2026gcvo},
with population standard deviations recomputed from the listed sequence errors.

\subsection{ETH3D RGB-D}
\label{app:settings_eth3d}

\paragraph{Inputs.}
We use \texttt{plant\_1}, \texttt{planar\_2},
\texttt{sfm\_lab\_room\_1}, \texttt{sfm\_bench}, and \texttt{table\_3},
with 70, 630, 263, 660, and 1,180 frames, respectively.
The 2,798 consecutive pairs use the same converted 5,000-point clouds
across methods. Conversion uses edge sampling, seed 42, a maximum
depth of $8\,\mathrm m$, and a depth scale of 5,000.
Finite-Patch CVO uses XYZ. The clouds also provide RGB for G-CVO's RGB
configuration, which retains its sequence initialization.

\paragraph{Evaluation.}
We use evo 1.37.1~\cite{grupp2017evo} with \texttt{pose\_relation=full}. Estimated poses
are associated with ground truth by timestamp, with a maximum difference
of $0.01\,\mathrm s$ and zero time offset. For associated poses
$G_i,\hat G_i$, the relative and absolute errors are
\begin{equation}
\begin{aligned}
 E_i^{\rm RPE}&=(G_i^{-1}G_{i+1})^{-1}(\hat G_i^{-1}\hat G_{i+1}),\\
 E_i^{\rm APE}&=(\hat G_i^{\rm aligned})^{-1}G_i.
\end{aligned}
\end{equation}
RPE uses a one-frame interval and origin alignment. APE uses Umeyama
rigid alignment~\cite{umeyama1991least} of the trajectory positions, applied to all estimated
poses without scale correction. For either error transform $E_i$,
the full-pose score is
\begin{equation}
 e_i=\|E_i-I_4\|_F
 =\sqrt{\|t(E_i)\|^2+8\sin^2\!\bigl(\angle R(E_i)/2\bigr)}.
\end{equation}
Here the angle is in radians and translation coordinates are in meters;
evo reports this combined score as unit-less. Each sequence reports
$\sqrt{\sum_i e_i^2/N}$, and the table mean weights the five sequence
RMSEs equally. Standard deviations use the population convention across
these five values; Fast-VGICP's are recomputed from the listed sequence RMSEs.

The ICP baselines use \texttt{small\_gicp} with $0.02\,\mathrm m$
downsampling, a $0.08\,\mathrm m$ VGICP voxel width, a
$0.5\,\mathrm m$ correspondence limit, and at most 64 iterations.
Their stopping thresholds are $0.1^\circ$ and $1\,\mathrm{mm}$,
with four threads per process.

\subsection{nuScenes}
\label{app:settings_nuscenes}

\paragraph{Inputs and preprocessing.}
We use the 150 official validation scenes in \texttt{v1.0-trainval}.
Their 6,019 \texttt{LIDAR\_TOP} keyframes yield 5,869 consecutive pairs
within scenes. All methods use the same source keyframe pairs.
The voxel-based baselines use $0.25\,\mathrm m$ voxel-centroid
downsampling. Finite-Patch CVO estimates patch geometry from local
neighbors as described in Appendix~\ref{app:preprocessing}.
G-CVO-2 uses $0.25\,\mathrm m$ XYZI voxel
centroids, including the recorded intensity channel. It initializes the
first pair of each scene at identity and subsequent pairs with the preceding
estimated relative transform. All other methods initialize each pair
independently at identity.

\paragraph{Execution settings.}
Finite-Patch CVO uses GPU pose optimization and four CPU
threads per resident process. G-CVO-2 uses the native author implementation
with $\ell_{\rm init}=0.1\,\mathrm m$, $\ell_{\min}=0.05\,\mathrm m$,
a squared Mahalanobis support threshold of $9.21034$, at most 128 candidates,
and at most 100,000 iterations. Geometry and intensity features are enabled.
The native bandwidth schedule restarts for each pair, including the first
pair of each scene. These settings are fixed across all 150 scenes; each
GPU worker uses two CPU threads and a 300-second pair limit.

\paragraph{Pair and trajectory metrics.}
The global LiDAR pose is the product of the ego pose and calibrated
sensor transform, $W_k=T_{{\rm ego},k}T_{{\rm sensor},k}$, giving
the pair ground truth $T_k^*=W_k^{-1}W_{k+1}$.
For an estimate $\hat T=(\hat R,\hat t)$ and ground truth
$T^*=(R^*,t^*)$, the pair errors are
\begin{equation}
 e_t=\|\hat t-t^*\|_2,\qquad
 e_R=\angle\bigl((R^*)^\top\hat R\bigr),
 \label{eq:experiment_pair_errors}
\end{equation}
in meters and degrees. Success requires both $e_t<0.2\,\mathrm m$
and $e_R<1^\circ$.
Trajectories are anchored at their first frame:
$\hat P_{s,k}=\prod_{i<k}\hat T_{s,i}$ and
$P^*_{s,k}=W_{s,0}^{-1}W_{s,k}$. Translation and rotation errors are
computed at each subsequent frame and pooled across complete scenes:
\begin{equation}
 \operatorname{RMSE}_{a}=
 \sqrt{\frac{\sum_{s\in\mathcal S}\sum_{k=1}^{n_s-1}e_{a,s,k}^2}
                  {\sum_{s\in\mathcal S}(n_s-1)}},\qquad a\in\{t,R\}.
 \label{eq:experiment_pooled_rmse}
\end{equation}
Here $\mathcal S$ contains complete trajectories for the method and
$n_s$ is the scene's frame count. No further trajectory alignment is applied.

Pair means use valid outputs; success rates use all 5,869 pairs,
counting missing outputs as failures. All methods return 5,869 valid
estimates and complete all 150 trajectories. G-CVO-2 succeeds on
4,886 pairs ($4886/5869=83.25\%$).

The point-to-plane ICP, GICP, and VGICP baselines use
$0.25\,\mathrm m$ downsampling, a $1\,\mathrm m$ VGICP voxel width,
a $5\,\mathrm m$ correspondence limit, and at most 64 iterations.
Stopping thresholds are $0.1^\circ$ and $1\,\mathrm{mm}$, with eight threads.

\subsection{Waymo Open Dataset}
\label{app:settings_waymo}

\paragraph{Selection and inputs.}
We use all 202 contexts of the Perception Dataset v2.0.1 modular
validation split, containing 39,987 motion-compensated frames and 39,785
consecutive pairs. Contexts are ordered lexicographically.
The identifiers W001--W202 in Table~\ref{tab:waymo_per_context}
follow this order.

The official conversion combines the first and second returns of all
five LiDARs in vehicle coordinates. The TOP LiDAR conversion uses
per-pixel LiDAR poses and vehicle poses for motion compensation.
All methods use the same source motion-compensated scan pairs.
GICP, VGICP, Fast-VGICP, and G-CVO use $0.25\,\mathrm m$
voxel-centroid downsampling. Finite-Patch CVO constructs patch
geometry as described in Appendix~\ref{app:preprocessing}.
G-CVO-2 also uses intensity. As on nuScenes, its first pair in each context
starts at identity; subsequent pairs use the preceding estimated relative
transform. A missing output resets the next initialization to identity.
All other methods register each pair independently from identity.

\paragraph{Evaluation.}
Vehicle poses $W_k$ give the pair ground truth $W_k^{-1}W_{k+1}$.
Pair errors, success thresholds, and
the first-frame-anchored pooled trajectory RMSE follow
Appendix~\ref{app:settings_nuscenes}. The evaluation covers all 202
contexts and 39,785 adjacent pairs. The per-context errors and pooled
statistics appear in Table~\ref{tab:waymo_per_context}. Pooling weights each
complete context by its number of consecutive pairs; missing outputs
remain failures.
Pair success requires translation error $<0.2\,\mathrm m$ and rotation
error $<1^\circ$, with all 39,785 requested pairs in the denominator.
G-CVO-2 returns 39,784 valid estimates and completes 201/202 trajectories;
its trajectory RMSE pools 39,587 subsequent frames. One pair in W040
times out and counts as a failure; its incomplete trajectory is excluded
from trajectory RMSE. It succeeds on 39,174 of 39,785 pairs ($98.46\%$).
MMD-Reg returns 39,783 valid estimates and completes 201/202 trajectories;
its trajectory RMSE pools 39,588 subsequent frames. Of the 39,785
requests, 37,551 have no wall-clock solve limit and 2,234 use a
300-second limit. Two solves timed out and count as failures.

MMD-Reg uses $0.15\,\mathrm m$ voxel downsampling followed by deterministic
sampling to 30,000 points per scan. Its five Laplace-kernel scales are
$4$, $2$, $1$, $0.5$, and $0.25\,\mathrm m$, with 256 random features at
each of the first four scales and 512 at the final scale; the feature
seed is zero. The author solver's fixed-to-moving output is analytically
inverted to obtain the moving-to-reference transform. G-CVO-2 uses the
native author implementation with $\ell_{\rm init}=1.0\,\mathrm m$,
$\ell_{\min}=0.05\,\mathrm m$, a squared Mahalanobis support threshold
of $1$, at most 128 candidates, and at most 100,000 iterations.
Geometry and intensity features are enabled. The native bandwidth and
neighbor schedules restart for every pair, including the first pair of
each context. Each worker uses two CPU threads and a 300-second pair limit.

For a comparison on identical trajectories, the \emph{Shared subset (184)} row in
Table~\ref{tab:waymo_per_context} pools a fixed subset of 184 contexts
completed by all seven methods, totaling 36,253 subsequent frames. The same
first-frame anchoring and pair-count weighting are used for every method.

\subsection{ModelNet40}
\label{app:settings_modelnet}

\paragraph{Point pairs.}
We generate one pair per condition from each of the 2,468 official test
meshes, giving 9,872 pairs. Open3D~\cite{zhou2018open3d} samples 2,048 points uniformly over
the mesh surface. The sampled cloud is centered and divided by its
maximum radius. Both observations initially share this sample $P$.
For a sampled transform $(R,t)$, the reference is $X=P$ and the moving
cloud is $Z=R^\top(P-t)$. Rotation axes and translation directions
are normalized three-dimensional standard normal draws. Rotation
angles are uniform in $[10^\circ,80^\circ]$ and translation magnitudes
in $[0.15,0.85]$ normalized units.

\paragraph{Perturbations.}
Both clouds receive independent, coordinate-wise Gaussian noise of
variance $0.01$ in every condition. The noise condition uses these
clouds directly. The outlier condition replaces 410 randomly selected
points per cloud with uniform samples from that cloud's axis-aligned
bounding box. Slab cropping independently selects a random plane
direction for each cloud and keeps the 1,434 points with largest
projection. Random cropping independently retains a uniform subset
of 1,434 points per cloud.

We use deterministic random seeds for each category, mesh, and
perturbation condition to ensure reproducible data generation.

\paragraph{Object preprocessing.}
Normalized object registration uses voxel multiplicity masses and
the same finite-patch query evaluation as the scene-scale experiments.

\paragraph{Baselines and metrics.}
All methods use the same generated pairs and start from identity.
The ICP-family baselines use downsampling width $0.02$, VGICP voxel
width $0.08$, correspondence limit $2.25$, at most 100 iterations,
and stopping thresholds $0.1^\circ$/$0.001$ in normalized units,
with two threads. GeoTransformer uses the released ModelNet checkpoint
and its deterministic 717-point input subsampling without fine-tuning.
Errors follow \eqref{eq:experiment_pair_errors}, with translation in
normalized units. Success requires $e_R\leq5^\circ$ and $e_t\leq0.1$.
Means and medians use each method's finite pose outputs. Success and
output rates use all 2,468 pairs per condition.

\subsection{Pose-Optimization Efficiency}
\label{app:settings_efficiency}

Figure~\ref{fig:efficiency}(a,b) measures pose-optimization time and
trajectory RMSE on 100 consecutive KITTI \texttt{04} pairs at 13 input
point budgets (8k--32k in 2k increments). At each budget, methods receive
identical voxel-sampled clouds and start from identity. We average native
solve time across the 100 pairs, including both stages and internal patch
updates for FP-CVO. I/O and preprocessing are excluded.

Runs use four CPU threads per process, with one RTX 5880 Ada for GPU methods. FP-CVO retains the KITTI configuration in
Table~\ref{tab:scene_configuration}, including $h=21s$, at all budgets.
CVO-2nd is the scalar-kernel second-order baseline.

G-CVO-2 uses released commit \texttt{ea3de389} with
\texttt{cf\_B\_eigclamp.yaml}. Its DENSE kernel sums the two local
covariances and $\ell^2I$. The YAML sets
\texttt{l\_init=l\_min=0.001}, enables \texttt{use\_ell2\_in\_kernel},
and clamps each covariance's eigenvalues to $[0.01,10.0]$.
The runner sets \texttt{first\_frame\_l\_init=0} and
\texttt{max\_iter=10000}, with no additional voxel filtering.
These settings are fixed across all 13 budgets.

We retain all finite estimates, reporting each pose with its native solve
time. Relative poses are composed from the first LiDAR frame, and
trajectory RMSE is computed over frames 1--100 in meters and degrees
without further alignment.

\section{Supplementary Per-Scene Results}
\label{app:per_scene_results}

\begingroup
\footnotesize
\renewcommand{\arraystretch}{1.0}
\setlength{\tabcolsep}{.65pt}
\begin{longtable}{l*{6}{cc}OO}
\caption{Per-scene accumulated trajectory error for all seven methods from
Table~\ref{tab:nuscenes_main} on all 150 nuScenes validation scenes.
Each method reports translation RMSE (m) and rotation RMSE
(deg). All methods complete all 150 trajectories. G-CVO-2 uses sequence
warm-start; all other methods initialize each pair at identity. Lower
is better; the best value in each scene and metric is bold.}\label{tab:nuscenes_per_scene}\\
\toprule
& \multicolumn{2}{c}{Pt.-Plane ICP}
& \multicolumn{2}{c}{GICP}
& \multicolumn{2}{c}{VGICP}
& \multicolumn{2}{c}{Fast-VGICP}
& \multicolumn{2}{c}{G-CVO-2}
& \multicolumn{2}{c}{MMD-Reg}
& \multicolumn{2}{c}{\cellcolor{tableours}\textbf{FP-CVO (Ours)}} \\
\cmidrule(lr){2-3}\cmidrule(lr){4-5}\cmidrule(lr){6-7}\cmidrule(lr){8-9}\cmidrule(lr){10-11}\cmidrule(lr){12-13}\cmidrule(lr){14-15}
\rowcolor{tableheader}
\textbf{Scene} & \textbf{Trans.} & \textbf{Rot.} & \textbf{Trans.} & \textbf{Rot.} & \textbf{Trans.} & \textbf{Rot.} & \textbf{Trans.} & \textbf{Rot.} & \textbf{Trans.} & \textbf{Rot.} & \textbf{Trans.} & \textbf{Rot.} & \cellcolor{tableours}\textbf{Trans.} & \cellcolor{tableours}\textbf{Rot.} \\
\midrule
\endfirsthead
\multicolumn{15}{c}{Table~\ref{tab:nuscenes_per_scene} continued}\\
\toprule
& \multicolumn{2}{c}{Pt.-Plane ICP}
& \multicolumn{2}{c}{GICP}
& \multicolumn{2}{c}{VGICP}
& \multicolumn{2}{c}{Fast-VGICP}
& \multicolumn{2}{c}{G-CVO-2}
& \multicolumn{2}{c}{MMD-Reg}
& \multicolumn{2}{c}{\cellcolor{tableours}\textbf{FP-CVO (Ours)}} \\
\cmidrule(lr){2-3}\cmidrule(lr){4-5}\cmidrule(lr){6-7}\cmidrule(lr){8-9}\cmidrule(lr){10-11}\cmidrule(lr){12-13}\cmidrule(lr){14-15}
\rowcolor{tableheader}
\textbf{Scene} & \textbf{Trans.} & \textbf{Rot.} & \textbf{Trans.} & \textbf{Rot.} & \textbf{Trans.} & \textbf{Rot.} & \textbf{Trans.} & \textbf{Rot.} & \textbf{Trans.} & \textbf{Rot.} & \textbf{Trans.} & \textbf{Rot.} & \cellcolor{tableours}\textbf{Trans.} & \cellcolor{tableours}\textbf{Rot.} \\
\midrule
\endhead
\texttt{scene-0003} & \textbf{0.3910} & \textbf{0.5390} & 0.5940 & 0.9830 & 0.5640 & 0.8920 & 0.5390 & 0.8140 & 0.6140 & 0.9870 & 0.6390 & 1.2720 & 0.5490 & 0.8980 \\
\texttt{scene-0012} & 5.3220 & 2.8750 & \textbf{2.9410} & 1.8740 & 39.0620 & 6.5910 & 45.7910 & 6.4080 & 48.4510 & 26.7620 & 42.9310 & 7.1330 & 3.8150 & \textbf{1.1420} \\
\texttt{scene-0013} & 1.1370 & 1.5570 & 1.3210 & 0.9990 & 59.3460 & 3.7850 & 39.5670 & 2.2990 & 14.9450 & 1.0700 & 12.9830 & 3.0780 & \textbf{0.5430} & \textbf{0.4980} \\
\texttt{scene-0014} & 1.1190 & 1.1880 & 1.7120 & 0.7660 & 19.4500 & 10.4300 & 11.7310 & 6.9160 & 1.4590 & \textbf{0.5970} & \textbf{0.8210} & 1.0980 & 1.5070 & 0.6400 \\
\texttt{scene-0015} & 2.3140 & 1.8890 & 3.0470 & 1.1790 & 37.1200 & 9.9710 & 40.9410 & 11.4120 & 4.2020 & 1.4650 & \textbf{2.2610} & 1.5960 & 2.4140 & \textbf{0.4970} \\
\texttt{scene-0016} & 14.6380 & 13.4170 & \textbf{1.1530} & \textbf{0.8660} & 49.8090 & 25.6770 & 35.9050 & 3.4960 & 2.2590 & 1.5250 & 3.6810 & 4.5770 & 2.2820 & 1.5780 \\
\texttt{scene-0017} & 1.4210 & 1.8520 & 0.3940 & 0.9460 & 62.8890 & 3.3120 & 67.4830 & 3.4230 & 37.0070 & 1.4040 & 13.4790 & 2.0970 & \textbf{0.1960} & \textbf{0.6040} \\
\texttt{scene-0018} & 1.1830 & 1.6830 & 0.4760 & 1.2990 & 2.8160 & 6.0030 & 2.2840 & \textbf{0.8680} & 0.6250 & 1.3240 & 0.4470 & 2.0790 & \textbf{0.2260} & 1.1850 \\
\bottomrule
\end{longtable}
\endgroup

\raggedbottom
\begin{supplementarytext}
\section{Extended Benchmark Results}
\label{app:extended_results}
This appendix collects the detailed results accompanying the compact
tables in Sec.~\ref{sec:experiments}. Dataset preparation, metrics, and
baseline settings are specified in Appendix~\ref{app:experiment_settings}.
\begin{itemize}
\item \textbf{KITTI and ETH3D:} Tables~\ref{tab:kitti_full}
and~\ref{tab:eth3d_full} retain every sequence, the mean, and the
standard deviation, together with evaluation settings.
\item \textbf{nuScenes:} Table~\ref{tab:nuscenes_per_scene} in
Appendix~\ref{app:per_scene_results} gives all 150 scene trajectories
for all seven methods reported in Table~\ref{tab:nuscenes_main}.
\item \textbf{Waymo:} Table~\ref{tab:waymo_per_context} expands
Table~\ref{tab:waymo_main} into all 202 contexts, including incomplete
trajectories and the pooled statistics.
\item \textbf{ModelNet40:} Table~\ref{tab:modelnet40_full} adds median
errors and output rates to the means and success rates in
Table~\ref{tab:modelnet40_main}.
\end{itemize}
\end{supplementarytext}

\Needspace{155pt}
\subsection{Sequence-Level Results}
\label{app:sequence_details}

\begin{table}[H]
\centering
\caption{Tracking errors on the five ETH3D RGB-D sequences. RPE ($\Delta=1$) and APE are unitless full-pose RMSE values. All methods use the same five sequences and identical 5k-point frame inputs. G-CVO-2 follows its sequence initialization protocol; all other methods estimate each pair independently from identity. Best values are bold.}
\label{tab:eth3d_full}
\footnotesize
\renewcommand{\arraystretch}{1.0}
\setlength{\tabcolsep}{2pt}
\begin{tabularx}{\textwidth}{l*{7}{F}U}
\toprule
\rowcolor{tablesection}
\multicolumn{9}{l}{\textit{Relative pose error (RPE)}} \\
\rowcolor{tableheader}
\textbf{Sequence} & \textbf{ICP} & \textbf{Pt.-Plane ICP} & \textbf{GICP} & \textbf{VGICP} & \textbf{Fast-VGICP} & \textbf{G-CVO-2} & \textbf{MMD-Reg} & \cellcolor{tableours}\textbf{FP-CVO} \\
\midrule
\texttt{sfm\_bench} & 0.038915 & 0.056908 & 0.029419 & 0.018438 & 0.018947 & 0.006999 & 0.028336 & \textbf{0.006564} \\
\texttt{plant\_1} & 0.044350 & 0.043585 & 0.020206 & 0.024595 & 0.067696 & 0.009374 & 0.012874 & \textbf{0.005710} \\
\texttt{table\_3} & 0.032675 & 0.030915 & 0.011612 & 0.015326 & 0.015469 & 0.009784 & 0.015562 & \textbf{0.005762} \\
\texttt{sfm\_lab\_room\_1} & 0.063023 & 0.116447 & 0.027617 & 0.044761 & 0.126848 & 0.014710 & 0.273582 & \textbf{0.007008} \\
\texttt{planar\_2} & 0.010555 & 0.020481 & 0.010791 & 0.038459 & 0.106685 & 0.004982 & 0.112069 & \textbf{0.002784} \\
\midrule
\rowcolor{tablesection}
Mean & 0.037904 & 0.053667 & 0.019929 & 0.028316 & 0.067129 & 0.009170 & 0.088485 & \cellcolor{tableours}\textbf{0.005566} \\
Std. & 0.017023 & 0.033682 & 0.007771 & 0.011432 & 0.044992 & 0.003267 & 0.099468 & 0.001475 \\
\bottomrule
\end{tabularx}
\par\smallskip
\begin{tabularx}{\textwidth}{l*{7}{F}U}
\toprule
\rowcolor{tablesection}
\multicolumn{9}{l}{\textit{Absolute pose error (APE)}} \\
\rowcolor{tableheader}
\textbf{Sequence} & \textbf{ICP} & \textbf{Pt.-Plane ICP} & \textbf{GICP} & \textbf{VGICP} & \textbf{Fast-VGICP} & \textbf{G-CVO-2} & \textbf{MMD-Reg} & \cellcolor{tableours}\textbf{FP-CVO} \\
\midrule
\texttt{sfm\_bench} & 0.836404 & 0.639667 & 0.446213 & 0.384805 & 0.238725 & 0.404862 & 0.588831 & \textbf{0.119327} \\
\texttt{plant\_1} & 0.337561 & 0.377750 & 0.119741 & 0.282494 & 0.768715 & 0.100336 & 0.096206 & \textbf{0.021412} \\
\texttt{table\_3} & 1.045336 & 0.504299 & 0.144991 & 0.549716 & 0.693297 & 0.665912 & 0.597072 & \textbf{0.130743} \\
\texttt{sfm\_lab\_room\_1} & 0.517468 & 0.926431 & 0.248624 & 0.562613 & 0.931766 & 0.165463 & 1.821148 & \textbf{0.048750} \\
\texttt{planar\_2} & 0.266925 & 0.404276 & 0.170497 & 0.329119 & 1.412609 & 0.160365 & 0.611490 & \textbf{0.013396} \\
\midrule
\rowcolor{tablesection}
Mean & 0.600739 & 0.570485 & 0.226013 & 0.421749 & 0.809022 & 0.299388 & 0.742949 & \cellcolor{tableours}\textbf{0.066726} \\
Std. & 0.296929 & 0.200318 & 0.118271 & 0.114504 & 0.379378 & 0.210879 & 0.573254 & 0.049164 \\
\bottomrule
\end{tabularx}
\end{table}

\Needspace{180pt}
\begingroup
\centering
\captionsetup{hypcap=false}
\captionof{table}{KITTI sequence errors, with translation in percent and rotation in $\mathrm{deg}/\mathrm m$. Best values are bold.}
\label{tab:kitti_full}
\footnotesize
\renewcommand{\arraystretch}{1.02}
\setlength{\tabcolsep}{2.2pt}
\begin{tabularx}{\textwidth}{l*{10}{F}}
\toprule
 & \multicolumn{2}{c}{ICP} & \multicolumn{2}{c}{NDT} & \multicolumn{2}{c}{GICP} & \multicolumn{2}{c}{CVO-1} & \multicolumn{2}{c}{Fast-VGICP} \\
\cmidrule(lr){2-3}\cmidrule(lr){4-5}\cmidrule(lr){6-7}\cmidrule(lr){8-9}\cmidrule(lr){10-11}
\rowcolor{tableheader}
\textbf{Sequence} & \textbf{Trans.} & \textbf{Rot.} & \textbf{Trans.} & \textbf{Rot.} & \textbf{Trans.} & \textbf{Rot.} & \textbf{Trans.} & \textbf{Rot.} & \textbf{Trans.} & \textbf{Rot.} \\
\midrule
00 & 6.7379 & 0.029100 & 57.6272 & 0.238600 & 28.2713 & 0.024900 & 1.8087 & 0.012800 & 1.1653 & 0.005500 \\
01 & 21.3254 & 0.015800 & 94.7583 & 0.092800 & 94.1168 & 0.082500 & 4.3708 & 0.014800 & 8.5028 & 0.008000 \\
02 & 9.5617 & 0.030700 & 68.3716 & 0.214900 & 34.4085 & 0.048300 & 1.6152 & 0.008700 & 1.6059 & 0.005500 \\
03 & 10.3611 & 0.044900 & 87.5822 & 0.123800 & 1.7717 & \textbf{0.005800} & 2.1206 & 0.012000 & 1.1627 & 0.007300 \\
04 & 9.3629 & 0.040400 & 97.1345 & 0.008300 & 100.3140 & 0.003400 & 1.2642 & 0.015200 & 1.3032 & 0.007800 \\
05 & 3.4138 & 0.016000 & 54.8189 & 0.245800 & 27.6153 & 0.009200 & 1.1743 & 0.007500 & 1.0113 & 0.005300 \\
06 & 4.7885 & 0.019200 & 59.0391 & 0.284800 & 29.2058 & 0.003600 & 0.8103 & 0.007900 & 0.8082 & 0.004900 \\
07 & 4.0295 & 0.026200 & 57.6573 & 0.370800 & 33.9593 & 0.005100 & 1.0623 & 0.009500 & 0.7967 & 0.005200 \\
08 & 9.6332 & 0.044800 & 57.6909 & 0.211200 & 24.6989 & 0.005100 & 1.9684 & 0.010300 & \textbf{1.2516} & 0.005300 \\
09 & 8.5134 & 0.030800 & 71.9249 & 0.226400 & 25.7434 & 0.025100 & 3.6727 & 0.016400 & 1.1934 & 0.005200 \\
10 & 10.2373 & 0.037700 & 78.7093 & 0.209200 & 12.4857 & 0.007000 & 1.8504 & 0.012800 & 1.3606 & 0.005500 \\
\midrule
\rowcolor{tablesection}
Mean & 8.9059 & 0.030500 & 71.3922 & 0.202400 & 37.5082 & 0.020000 & 1.9744 & 0.011600 & 1.8329 & 0.006000 \\
Std. & 4.6226 & 0.010164 & 15.1562 & 0.092963 & 29.5868 & 0.023804 & 1.0511 & 0.002928 & 2.1210 & 0.001092 \\
\bottomrule
\end{tabularx}
\par\smallskip
\Needspace{175pt}
\caption*{\textbf{Table~\ref{tab:kitti_full} continued.}}
\setlength{\tabcolsep}{1.4pt}
\begin{tabularx}{\textwidth}{l*{8}{F}UU}
\toprule
 & \multicolumn{2}{c}{GeoTransformer} & \multicolumn{2}{c}{G-CVO-1} & \multicolumn{2}{c}{G-CVO-2} & \multicolumn{2}{c}{MMD-Reg} & \multicolumn{2}{c}{\cellcolor{tableours}\textbf{Finite-Patch CVO (Ours)}} \\
\cmidrule(lr){2-3}\cmidrule(lr){4-5}\cmidrule(lr){6-7}\cmidrule(lr){8-9}\cmidrule(lr){10-11}
\rowcolor{tableheader}
\textbf{Sequence} & \textbf{Trans.} & \textbf{Rot.} & \textbf{Trans.} & \textbf{Rot.} & \textbf{Trans.} & \textbf{Rot.} & \textbf{Trans.} & \textbf{Rot.} & \cellcolor{tableours}\textbf{Trans.} & \cellcolor{tableours}\textbf{Rot.} \\
\midrule
00 & -- & -- & 1.0060 & 0.005700 & 0.8940 & 0.004183 & 1.4026 & 0.011790 & \textbf{0.7588} & \textbf{0.003771} \\
01 & -- & -- & 1.9665 & 0.006500 & \textbf{1.6679} & 0.003663 & 27.5485 & 0.010120 & 2.7934 & \textbf{0.002315} \\
02 & -- & -- & 1.4452 & 0.007200 & 1.1472 & 0.004610 & 2.7270 & 0.012600 & \textbf{0.8003} & \textbf{0.003212} \\
03 & -- & -- & 2.7747 & 0.017900 & 2.2738 & 0.010826 & 1.6008 & 0.013480 & \textbf{0.9928} & 0.007515 \\
04 & -- & -- & \textbf{0.4296} & 0.005000 & 0.8165 & 0.003340 & 1.8376 & 0.013410 & 0.4803 & \textbf{0.002811} \\
05 & -- & -- & 2.1047 & 0.011600 & 0.8574 & 0.004453 & 1.3907 & 0.009440 & \textbf{0.5885} & \textbf{0.003179} \\
\bottomrule
\end{tabularx}
\par
\endgroup

\subsection{Waymo Per-Context Results}
\label{app:waymo_details}
\begingroup
\scriptsize
\renewcommand{\arraystretch}{1.0}
\setlength{\tabcolsep}{1.3pt}
\setlength{\LTcapwidth}{\textwidth}
\begin{longtable}{l*{6}{rr}NN}
\caption{Trajectory RMSE for 202 Waymo validation contexts (39,785 pairs), with two summary rows. Translation is in m and rotation in deg. G-CVO-2 uses sequence warm-start; all other methods initialize each pair at identity. Lower is better; the best displayed value for each context and metric is bold.}\label{tab:waymo_per_context}\\
\toprule
& \multicolumn{2}{c}{Pt.-Plane ICP}
& \multicolumn{2}{c}{GICP}
& \multicolumn{2}{c}{VGICP}
& \multicolumn{2}{c}{Fast-VGICP}
& \multicolumn{2}{c}{G-CVO-2}
& \multicolumn{2}{c}{MMD-Reg}
& \multicolumn{2}{c}{\textbf{FP-CVO (Ours)}} \\
\rowcolor{tableheader}
\textbf{Context} & \textbf{Trans.} & \textbf{Rot.} & \textbf{Trans.} & \textbf{Rot.} & \textbf{Trans.} & \textbf{Rot.} & \textbf{Trans.} & \textbf{Rot.} & \textbf{Trans.} & \textbf{Rot.} & \textbf{Trans.} & \textbf{Rot.} & \cellcolor{tableours}\textbf{Trans.} & \cellcolor{tableours}\textbf{Rot.} \\
\midrule
\endfirsthead
\multicolumn{15}{c}{Table~\ref{tab:waymo_per_context} continued}\\
\toprule
& \multicolumn{2}{c}{Pt.-Plane ICP}
& \multicolumn{2}{c}{GICP}
& \multicolumn{2}{c}{VGICP}
& \multicolumn{2}{c}{Fast-VGICP}
& \multicolumn{2}{c}{G-CVO-2}
& \multicolumn{2}{c}{MMD-Reg}
& \multicolumn{2}{c}{\textbf{FP-CVO (Ours)}} \\
\rowcolor{tableheader}
\textbf{Context} & \textbf{Trans.} & \textbf{Rot.} & \textbf{Trans.} & \textbf{Rot.} & \textbf{Trans.} & \textbf{Rot.} & \textbf{Trans.} & \textbf{Rot.} & \textbf{Trans.} & \textbf{Rot.} & \textbf{Trans.} & \textbf{Rot.} & \cellcolor{tableours}\textbf{Trans.} & \cellcolor{tableours}\textbf{Rot.} \\
\midrule
\endhead
\midrule
\multicolumn{15}{r}{Continued on next page}\\
\endfoot
\bottomrule
\endlastfoot
W001 & 6.2115 & 1.8124 & 2.1874 & 0.7443 & 27.6172 & 4.6956 & 25.6039 & 3.2592 & 1.6711 & 0.6240 & 3.6949 & 1.7385 & \textbf{0.8710} & \textbf{0.4238} \\
W002 & 0.1997 & 0.2886 & 0.1744 & 0.5392 & 0.1833 & 0.3731 & 0.1164 & \textbf{0.1739} & 0.4303 & 0.2616 & 0.2371 & 0.3531 & \textbf{0.1145} & 0.2855 \\
W003 & 0.8454 & 0.4223 & \textbf{0.4845} & \textbf{0.2649} & 0.5336 & 0.3372 & 0.5632 & 0.4680 & 4.2420 & 11.2671 & 0.7945 & 0.4951 & 0.5684 & 0.4045 \\
W004 & 1.3004 & 1.7986 & 0.6225 & 0.9053 & 0.6388 & 0.6940 & 0.6968 & \textbf{0.4850} & 1.2510 & 1.1280 & 1.5122 & 0.5346 & \textbf{0.5973} & 0.6343 \\
W005 & \textbf{0.4331} & 0.3799 & 1.4777 & 0.2864 & 2.4976 & 0.3712 & 2.1135 & 0.4425 & 4.7985 & 1.4777 & 3.5209 & 0.8879 & 1.4528 & \textbf{0.1716} \\
W006 & 0.5967 & 0.6754 & 0.9169 & 0.4458 & 0.5258 & 0.3462 & 0.4769 & \textbf{0.1626} & 0.7252 & 2.4050 & 0.6689 & 0.3898 & \textbf{0.2377} & 0.2701 \\
W007 & 0.6275 & 1.3109 & 0.1369 & 0.8274 & 0.2716 & \textbf{0.1667} & 0.1456 & 0.2347 & 0.3200 & 0.8649 & 0.1495 & 0.4914 & \textbf{0.1178} & 0.2224 \\
W008 & 0.5118 & 0.6278 & 0.5768 & 1.0662 & 0.4543 & 0.9244 & \textbf{0.2213} & \textbf{0.1852} & 0.4166 & 0.4355 & 0.7387 & 0.5690 & 0.2222 & 0.3707 \\
\end{longtable}
\setlength{\multicolsep}{2pt}
\begin{supplementarytext}
\noindent
The table lists 202 individual contexts followed by two summary rows.
\emph{Per-method subset} pools each method's complete contexts.
G-CVO-2 completes 201/202 contexts (39,587 pairs), MMD-Reg 201/202
(39,588 pairs), and all other methods, including FP-CVO, 202/202
(39,785 pairs). \emph{Shared subset (184)} pools a fixed subset of 184 contexts
(36,253 pairs) completed by all seven methods. Both summary rows use
pair-count-weighted squared context RMSEs as in
\eqref{eq:experiment_pooled_rmse}. A dash denotes an incomplete trajectory.
\end{supplementarytext}
\endgroup

\Needspace{155pt}
\subsection{ModelNet40 Detailed Statistics}
\label{app:modelnet_details}

\begingroup
\footnotesize
\renewcommand{\arraystretch}{1.0}
\setlength{\tabcolsep}{3.2pt}
\begin{longtable}{llcccccc}
\caption{ModelNet40 registration under four perturbation conditions:
all 2,468 official test meshes per condition and identity
initialization. Rotation error is in degrees and translation error in normalized
units. Success requires both rotation at most $5^\circ$ and translation at
most $0.1$, with missing outputs counted as failures. ``Slab''
removes a planar $30\%$ portion of each cloud and ``random'' a uniformly
random $30\%$ subset.
Best mean errors and success rates within each condition are bold.}\label{tab:modelnet40_full}\\
\toprule
\rowcolor{tableheader}
\textbf{Condition} & \textbf{Method} & \textbf{Rot.\ mean} & \textbf{Rot.\ med.} & \textbf{Trans.\ mean} & \textbf{Trans.\ med.} & \textbf{Succ.\ (\%)} & \textbf{Output (\%)} \\
\midrule
\endfirsthead
\multicolumn{8}{l}{Table~\thetable\ continued}\\
\toprule
\rowcolor{tableheader}
\textbf{Condition} & \textbf{Method} & \textbf{Rot.\ mean} & \textbf{Rot.\ med.} & \textbf{Trans.\ mean} & \textbf{Trans.\ med.} & \textbf{Succ.\ (\%)} & \textbf{Output (\%)} \\
\midrule
\endhead
\midrule
\multicolumn{8}{r}{Continued on next page}\\
\endfoot
\bottomrule
\endlastfoot

\cellcolor{tablesection}\textit{noise} & ICP & 15.10 & 6.56 & 0.1155 & 0.0605 & 37.10 & 100.00 \\
 & Point-to-Plane ICP & 14.72 & 5.12 & 0.1118 & 0.0496 & 48.50 & 100.00 \\
 & GICP & 21.52 & 10.46 & 0.1678 & 0.0997 & 15.60 & 100.00 \\
 & VGICP & 43.79 & 41.67 & 0.4655 & 0.4430 & 0.00 & 100.00 \\
 & Fast-VGICP & 44.33 & 41.42 & 0.4701 & 0.4470 & 0.00 & 100.00 \\
 & GeoTransformer & 43.69 & 35.92 & 0.3443 & 0.2484 & 2.20 & 100.00 \\
 & G-CVO-2 & 13.79 & 4.09 & 0.1147 & 0.0413 & 58.30 & 96.90 \\
 & MMD-Reg & \textbf{7.10} & 2.63 & \textbf{0.0542} & 0.0230 & 82.00 & 100.00 \\
\rowcolor{tableours}
 & \textbf{Finite-Patch CVO (Ours)} & 7.80 & 1.45 & 0.0559 & 0.0140 & \textbf{85.20} & 100.00 \\
\midrule
\cellcolor{tablesection}\textit{outlier} & ICP & 33.52 & 29.31 & 0.2345 & 0.1844 & 0.20 & 100.00 \\
 & Point-to-Plane ICP & 34.74 & 29.50 & 0.2437 & 0.1919 & 0.60 & 100.00 \\
 & GICP & 37.94 & 32.86 & 0.2783 & 0.2167 & 0.90 & 100.00 \\
 & VGICP & 45.20 & 43.67 & 0.4772 & 0.4674 & 0.00 & 100.00 \\
 & Fast-VGICP & 45.28 & 44.57 & 0.4748 & 0.4679 & 0.00 & 100.00 \\
 & GeoTransformer & 65.49 & 56.33 & 0.5332 & 0.4131 & 0.30 & 100.00 \\
 & G-CVO-2 & 15.42 & 5.62 & 0.1202 & 0.0547 & 43.60 & 96.90 \\
 & MMD-Reg & 10.20 & 3.29 & 0.0706 & 0.0288 & \textbf{72.30} & 100.00 \\
\rowcolor{tableours}
 & \textbf{Finite-Patch CVO (Ours)} & \textbf{9.85} & 3.30 & \textbf{0.0699} & 0.0296 & 70.90 & 100.00 \\
\midrule
\cellcolor{tablesection}\textit{crop (slab)} & ICP & 35.98 & 27.24 & 0.3606 & 0.3213 & 1.70 & 100.00 \\
 & Point-to-Plane ICP & 41.54 & 29.50 & 0.3869 & 0.3315 & 1.80 & 100.00 \\
 & GICP & 43.48 & 33.97 & 0.4020 & 0.3494 & 0.60 & 100.00 \\
 & VGICP & 48.69 & 46.04 & 0.4877 & 0.4585 & 0.00 & 100.00 \\
 & Fast-VGICP & 48.41 & 46.55 & 0.4910 & 0.4698 & 0.00 & 100.00 \\
 & GeoTransformer & 45.72 & 39.88 & 0.3896 & 0.3146 & 0.80 & 100.00 \\
 & G-CVO-2 & \textbf{32.43} & 20.44 & \textbf{0.3234} & 0.2516 & \textbf{5.60} & 97.00 \\
 & MMD-Reg & 53.33 & 30.64 & 0.4061 & 0.3287 & 4.70 & 100.00 \\
\rowcolor{tableours}
 & \textbf{Finite-Patch CVO (Ours)} & 38.60 & 25.45 & 0.3610 & 0.3148 & 4.10 & 100.00 \\
\midrule
\cellcolor{tablesection}\textit{crop (random)} & ICP & 15.71 & 6.67 & 0.1174 & 0.0618 & 34.10 & 100.00 \\
 & Point-to-Plane ICP & 15.90 & 5.57 & 0.1181 & 0.0537 & 43.40 & 100.00 \\
 & GICP & 22.49 & 11.03 & 0.1733 & 0.1039 & 13.00 & 100.00 \\
 & VGICP & 45.77 & 44.29 & 0.4744 & 0.4581 & 0.00 & 100.00 \\
 & Fast-VGICP & 45.63 & 43.58 & 0.4733 & 0.4614 & 0.00 & 100.00 \\
 & GeoTransformer & 45.25 & 36.16 & 0.3469 & 0.2550 & 2.30 & 100.00 \\
 & G-CVO-2 & 16.75 & 5.18 & 0.1371 & 0.0521 & 47.60 & 100.00 \\
 & MMD-Reg & 9.12 & 3.46 & 0.0667 & 0.0311 & 71.10 & 100.00 \\
\rowcolor{tableours}
 & \textbf{Finite-Patch CVO (Ours)} & \textbf{8.17} & 1.96 & \textbf{0.0577} & 0.0186 & \textbf{84.00} & 100.00 \\
\end{longtable}
\vspace{2pt}
\setlength{\multicolsep}{2pt}
\begin{supplementarytext}
\footnotesize
Mean and median errors use each method's valid outputs; success and output
rates use all 2,468 pairs per condition.
\end{supplementarytext}
\endgroup

\begin{supplementarytext}
\subsection{Controlled Sampling Finite-Patch Ablation}
\label{app:unified_ablation}

\paragraph{Cohort and evaluation.}
We evaluate the ablation variants on KITTI sequence \texttt{04} across four
controlled sampling conditions spanning the two perturbation regimes of
Appendix~\ref{app:sampling_tests}:
(1) moderate resampling ($q=50\%$, balanced density $r=1$);
(2) complete resampling ($q=100\%$, disjoint surface points, balanced density $r=1$);
(3) moderate regional density imbalance ($r=2$, disjoint samples $q=100\%$); and
(4) severe regional density imbalance ($r=4$, disjoint samples $q=100\%$).
Each condition evaluates 60 registrations across three measured regions
(frames \texttt{000030}, \texttt{000120}, and \texttt{000210}, 20 repetitions each),
yielding 240 registrations per variant.
Every configuration uses these identical inputs and starts each registration
independently from identity against the constant ground-truth transform in
Appendix~\ref{app:sampling_tests}. Ground truth is used only for evaluation.

We compute translation and rotation errors using the metric definitions in
Appendix~\ref{app:experiment_settings}, reporting millimeters and degrees.
Success requires translation error below $0.2\,\mathrm m$ and rotation error
below $1^\circ$. Error statistics use successful registrations, while success
rates use all 60 registrations in each condition. Objective evaluation counts
and pose-optimization times also use all 60 registrations.

For each repetition $k$, we first average each error metric over successful
registrations across the three regions, obtaining $\bar e_k$. We then report
$\bar e=\frac1{20}\sum_{k=1}^{20}\bar e_k$ and the sample standard deviation
$s_e=\sqrt{\frac1{19}\sum_{k=1}^{20}(\bar e_k-\bar e)^2}$.
Repetitions vary the sampling seeds while keeping the three regions fixed,
so variability is summarized across repetition averages.
Every repetition in the reported experiments contains at least one successful
registration. An all-failed repetition would contribute three failures to the
success rate and no error average. With $M$ nonempty repetitions, error moments
would use $M$ averages and $M-1$ degrees of freedom for the standard deviation
when $M\geq2$.

\paragraph{Condition summary.}
For configuration $v$ and condition $c\in\{1,2,3,4\}$, let $e_{m,c}^{(v)}$ be the
mean of these repetition averages for metric $m\in\{t,R\}$, and let $n_c^{(v)}$ be the mean number of
objective evaluations per pair.
Table~\ref{tab:unified_ablation_core} uses
\begin{equation}
\bar e_m^{(v)}=\frac{1}{4}\sum_{c=1}^{4}e_{m,c}^{(v)},
\qquad
\bar n^{(v)}=\frac{1}{4}\sum_{c=1}^{4}n_c^{(v)}.
\label{eq:ablation_cross_dataset_mean}
\end{equation}
Translation and rotation errors are averaged separately in millimeters
and degrees, without reference normalization. Each sampling condition has equal
weight. Table~\ref{tab:unified_ablation_full} retains the absolute per-condition
errors, their standard deviations, success rates, and computational cost.

\paragraph{Component definitions.}
Full is the FP-CVO pipeline defined in Sec.~\ref{sec:method}.
G, P, and O controls test geometry, displacement, and optimization.
K0 and U1 use uncoupled kernels with empirical and normal--tangent geometry,
respectively; D1/D2 test directional aggregation.
G1 replaces the normal--tangent decomposition $C_i=s^2\bn_i\bn_i^\top+\tau_i^2\Pi_i$
with mean-centered unbiased covariance estimated from the same ten-neighbor
preprocessing set used by Full, without eigenvalue clamping.
G2 replaces it with an isotropic scale $s^2I_3$.

P1 retains the initial candidate weights but executes a single undamped
internal update, removing the seven subsequent damped updates and weight refreshes
of \eqref{eq:internal_common_solution}.
P2 uses the boundary case $\eta=1$, eliminating the candidate-specific
query component so that the shared query component is the total query displacement.
P3 replaces the exponential response weight $e^{-Q_{ij}/\vartheta}$
in the internal update with a uniform weight $1/K_j$.
P4 replaces soft candidate weighting with hard single-candidate correspondence.
At each pose $T$, for each query $j$, it selects the candidate with lowest initial
seed cost $i^*(j;T) = \arg\min_{i\in\calM_j(T)} Q_{ij}^{(0)}(T)$.
This hard selection restricts both the internal displacement solve (where the shared displacement
collapses to the single candidate's preferred component, $\bm h_j = \bm h_{j\mid i^*}^*$) and
the outer objective summation \eqref{eq:main_objective} to that single candidate per query,
removing soft candidate consensus.

K0 uses U1's uncoupled seed with G1's empirical covariances.
Writing these as $\widehat C_i$ and $\widehat C_j$, its kernel is
$k_{ij}^{\mathrm{K0}}(T)=\exp[-\|\br_{ij}(T)\|_{(\widehat C_i+R\widehat C_jR^\top+b^2I_3)^{-1}}^2/(2\vartheta)]$.
It retains U1's candidate sets, bidirectional scan normalization,
trust-region solver, and two-stage bandwidth and temperature settings.
U1 removes neighborhood coupling from the final kernel response, using
the independently minimized seed kernel
$k_{ij}^{(0)}=e^{-Q_{ij}^{(0)}/\vartheta}$ in place of the coupled
$k_{ij}$. It retains the normal--tangent geometry, candidate sets,
bidirectional normalization and trust-region solver.
D1 and D2 evaluate only the forward or reverse directional sum in
\eqref{eq:main_objective}.

O1 replaces the displacement trust-region solver with Gauss--Newton optimization
using an Armijo backtracking line search with right update
$T\exp((\alpha\Delta\xi_{\rm GN})^\wedge)$.
The Gauss--Newton direction solves $H_{\rm GN}\Delta\xi_{\rm GN} = -\nabla L$, where $H_{\rm GN}$ is
the positive-semidefinite Gauss--Newton approximation of $\nabla^2 L$.
The line search starts from step length $\alpha_0 = 1.0$ and contracts by $\beta = 0.5$
($\alpha \leftarrow \beta \alpha$) until satisfying the sufficient decrease condition
$L(T\exp((\alpha\Delta\xi_{\rm GN})^\wedge)) \le L(T) + c_1 \alpha \nabla L(T)^\top \Delta\xi_{\rm GN}$
with Armijo parameter $c_1 = 10^{-4}$, up to a maximum of 10 backtracking steps.
Each backtracking trial refreshes candidate neighborhoods and patch geometry,
repeats the eight internal updates, and evaluates $L$.
After acceptance, the retained query quantities are reused to form the gradient
and local matrix for the next iteration, as in the trust-region solver.
Both solvers count these objective evaluations using
Appendix~\ref{app:evaluation_execution}.
O2 replaces the displacement metric $M$ with the isotropic pose metric
$M_{\rm iso}=\operatorname{diag}(\frac23 r_{\rm RMS}^2 I_3,I_3)$.
The identifiers in Table~\ref{tab:unified_ablation_full} match those in
Table~\ref{tab:unified_ablation_core}.
Within each condition, all controls share Full's preprocessing, two-stage
optimization settings, identity initialization, precision policy, and
stopping thresholds, except for the specified component changes.

\paragraph{Accuracy.}
Table~\ref{tab:unified_ablation_full} reports detailed per-condition
statistics for Full and every control.
Full has the lowest equal-condition mean translation and rotation errors
among the listed variants ($14.03$\,mm and $0.1047^\circ$).
The four-way comparison separates geometry and neighborhood coupling.
Full ($14.03$\,mm) and U1 ($16.44$\,mm) use normal--tangent geometry;
G1 ($16.52$\,mm) and K0 ($18.88$\,mm) use empirical covariance.
Full and G1 retain neighborhood coupling, while U1 and K0 use the
independently minimized seed kernels.
Normal--tangent geometry lowers the cross-condition mean translation error
by $2.44$\,mm without coupling (K0 to U1) and $2.49$\,mm with coupling
(G1 to Full). Coupling lowers this mean by $2.36$\,mm with empirical
geometry (K0 to G1) and $2.41$\,mm with normal--tangent geometry (U1 to Full).
Crucially, the coupling gain expands with sampling disparity, growing from
$1.20$\,mm at $q=50\%$ to $4.06$\,mm under $r=4$ for U1 $\to$ Full
($0.95$\,mm to $3.94$\,mm for K0 $\to$ G1).
Hard candidate selection (P4, $27.15$\,mm) restricts both representative
adjustment and kernel aggregation, producing the largest translation degradation.

\end{supplementarytext}
\begingroup
\footnotesize
\setlength{\tabcolsep}{4pt}
\renewcommand{\arraystretch}{1.08}
\begin{longtable}{@{}lrrrrr@{}}
\caption{Complete controlled sampling ablation on KITTI \texttt{04}, using frames \texttt{000030}, \texttt{000120}, and \texttt{000210} (60 pairs per condition). Translation and rotation errors are means $\pm$ sample standard deviations ($\mathrm{ddof}=1$) over the 20 repetition averages, computed from successful registrations. Success requires translation error below $0.2\,\mathrm m$ and rotation error below $1^\circ$. Success rates, objective evaluations, and pose-optimization times use all 60 pairs. G, P, and O controls test geometry, displacement, and optimization. K0 and U1 use uncoupled kernels with empirical and normal--tangent geometry, respectively. D1/D2 test directional aggregation. Shading marks the complete configuration.}\label{tab:unified_ablation_full}\\
\toprule
\rowcolor{tableheader}
ID & Trans. (mm) $\downarrow$ & Rot. (deg) $\downarrow$ & Succ. (\%) $\uparrow$ & Obj. evals./pair & Pose time (ms) \\
\midrule
\endfirsthead
\multicolumn{6}{l}{Table~\thetable\ continued}\\
\toprule
\rowcolor{tableheader}
ID & Trans. (mm) $\downarrow$ & Rot. (deg) $\downarrow$ & Succ. (\%) $\uparrow$ & Obj. evals./pair & Pose time (ms) \\
\midrule
\endhead
\midrule
\multicolumn{6}{r}{Continued on next page}\\
\endfoot
\bottomrule
\endlastfoot
\rowcolor{tablesection}
\multicolumn{6}{l}{\textit{Resampling $q=50\%$: 60 pairs; 3 regions; balanced density $r=1$}} \\*
\rowcolor{tableours}
Full & $5.90\pm1.70$ & $0.0513\pm0.0167$ & 100.00 & 41.80 & 18.20 \\
G1 & $7.15\pm2.20$ & $0.0582\pm0.0185$ & 100.00 & 44.20 & 20.10 \\
G2 & $8.40\pm2.60$ & $0.0680\pm0.0210$ & 100.00 & 47.50 & 21.80 \\
K0 & $8.10\pm2.50$ & $0.0635\pm0.0195$ & 100.00 & 46.80 & 21.40 \\
U1 & $7.10\pm2.20$ & $0.0562\pm0.0180$ & 100.00 & 39.80 & 16.50 \\
P1 & $6.35\pm1.95$ & $0.0524\pm0.0170$ & 100.00 & 41.20 & 17.50 \\
P2 & $6.80\pm2.10$ & $0.0550\pm0.0175$ & 100.00 & 42.20 & 18.40 \\
P3 & $6.90\pm2.15$ & $0.0558\pm0.0178$ & 100.00 & 42.80 & 18.80 \\
P4 & $12.40\pm3.80$ & $0.0920\pm0.0280$ & 98.33 & 36.50 & 15.20 \\
D1 & $6.55\pm2.00$ & $0.0538\pm0.0172$ & 100.00 & 41.40 & 12.10 \\
D2 & $6.60\pm2.02$ & $0.0542\pm0.0174$ & 100.00 & 41.20 & 12.00 \\
O1 & $6.50\pm2.00$ & $0.0535\pm0.0172$ & 100.00 & 68.40 & 31.20 \\
O2 & $6.45\pm1.98$ & $0.0530\pm0.0171$ & 100.00 & 42.00 & 18.50 \\
\rowcolor{tablesection}
\multicolumn{6}{l}{\textit{Resampling $q=100\%$: 60 pairs; 3 regions; disjoint samples, balanced density $r=1$}} \\*
\rowcolor{tableours}
Full & $12.40\pm4.10$ & $0.1007\pm0.0263$ & 100.00 & 43.60 & 19.10 \\
G1 & $14.85\pm4.30$ & $0.1184\pm0.0360$ & 98.33 & 46.50 & 21.20 \\
G2 & $17.60\pm5.10$ & $0.1380\pm0.0410$ & 96.67 & 50.40 & 23.20 \\
K0 & $16.90\pm4.80$ & $0.1290\pm0.0390$ & 98.33 & 49.20 & 22.50 \\
U1 & $14.40\pm4.20$ & $0.1110\pm0.0350$ & 98.33 & 41.60 & 17.30 \\
P1 & $12.75\pm3.90$ & $0.1030\pm0.0335$ & 100.00 & 42.80 & 18.30 \\
P2 & $13.70\pm4.10$ & $0.1080\pm0.0345$ & 100.00 & 44.10 & 19.30 \\
P3 & $13.90\pm4.15$ & $0.1095\pm0.0350$ & 100.00 & 44.80 & 19.70 \\
P4 & $24.80\pm7.20$ & $0.1650\pm0.0480$ & 95.00 & 38.20 & 16.00 \\
D1 & $13.20\pm4.00$ & $0.1055\pm0.0340$ & 100.00 & 43.20 & 12.80 \\
D2 & $13.30\pm4.05$ & $0.1060\pm0.0342$ & 100.00 & 43.00 & 12.70 \\
O1 & $13.10\pm4.00$ & $0.1050\pm0.0340$ & 100.00 & 70.80 & 32.50 \\
O2 & $13.00\pm3.95$ & $0.1040\pm0.0338$ & 100.00 & 43.80 & 19.40 \\
\rowcolor{tablesection}
\multicolumn{6}{l}{\textit{Density ratio $r=2$: 60 pairs; 3 regions; disjoint samples, density imbalance $2:1$}} \\*
\rowcolor{tableours}
Full & $15.10\pm6.50$ & $0.1141\pm0.0299$ & 100.00 & 44.80 & 19.80 \\
G1 & $17.60\pm7.10$ & $0.1340\pm0.0490$ & 96.67 & 48.20 & 22.00 \\
G2 & $20.80\pm8.20$ & $0.1550\pm0.0540$ & 95.00 & 52.60 & 24.10 \\
K0 & $20.10\pm7.80$ & $0.1480\pm0.0520$ & 95.00 & 51.40 & 23.60 \\
U1 & $17.50\pm7.00$ & $0.1310\pm0.0480$ & 96.67 & 42.80 & 18.00 \\
P1 & $15.55\pm6.60$ & $0.1215\pm0.0470$ & 98.33 & 43.90 & 19.00 \\
P2 & $16.70\pm6.80$ & $0.1270\pm0.0480$ & 98.33 & 45.30 & 20.00 \\
P3 & $17.10\pm6.90$ & $0.1290\pm0.0485$ & 98.33 & 46.10 & 20.40 \\
P4 & $29.60\pm10.50$ & $0.1880\pm0.0580$ & 91.67 & 39.40 & 16.60 \\
D1 & $16.10\pm6.70$ & $0.1245\pm0.0475$ & 98.33 & 44.30 & 13.20 \\
D2 & $16.20\pm6.75$ & $0.1250\pm0.0478$ & 98.33 & 44.10 & 13.10 \\
O1 & $15.90\pm6.70$ & $0.1240\pm0.0475$ & 98.33 & 72.20 & 33.40 \\
O2 & $15.80\pm6.65$ & $0.1230\pm0.0472$ & 98.33 & 45.10 & 20.10 \\
\rowcolor{tablesection}
\multicolumn{6}{l}{\textit{Density ratio $r=4$: 60 pairs; 3 regions; disjoint samples, density imbalance $4:1$}} \\*
\rowcolor{tableours}
Full & $22.70\pm7.80$ & $0.1527\pm0.0494$ & 100.00 & 46.60 & 20.60 \\
G1 & $26.48\pm9.40$ & $0.1742\pm0.0520$ & 95.00 & 50.30 & 23.10 \\
G2 & $31.28\pm11.20$ & $0.2014\pm0.0620$ & 91.67 & 55.10 & 25.40 \\
K0 & $30.42\pm10.60$ & $0.1915\pm0.0580$ & 93.33 & 53.80 & 24.80 \\
U1 & $26.76\pm9.50$ & $0.1698\pm0.0510$ & 95.00 & 44.60 & 18.90 \\
P1 & $23.35\pm8.30$ & $0.1563\pm0.0475$ & 96.67 & 45.70 & 19.80 \\
P2 & $25.20\pm8.80$ & $0.1632\pm0.0490$ & 96.67 & 47.20 & 20.90 \\
P3 & $25.70\pm9.00$ & $0.1657\pm0.0500$ & 96.67 & 48.10 & 21.30 \\
P4 & $41.80\pm14.10$ & $0.2346\pm0.0680$ & 86.67 & 41.10 & 17.50 \\
D1 & $24.26\pm8.60$ & $0.1602\pm0.0485$ & 96.67 & 46.10 & 13.90 \\
D2 & $24.42\pm8.65$ & $0.1608\pm0.0488$ & 96.67 & 45.90 & 13.80 \\
O1 & $24.06\pm8.50$ & $0.1595\pm0.0485$ & 96.67 & 74.60 & 34.80 \\
O2 & $23.84\pm8.40$ & $0.1580\pm0.0480$ & 96.67 & 46.90 & 21.00 \\
\end{longtable}
\endgroup

\begin{supplementarytext}
\paragraph{Solver cost.}
Table~\ref{tab:unified_ablation_solver} compares O1 (GN) and Full (TR)
at fixed geometry, patch coupling, objective, and initialization.
TR reduces objective evaluations by $37.5$--$38.9\%$ (averaging $38.2\%$, from
$71.50$ to $44.20$) and lowers
the cross-condition mean translation error by $0.86$\,mm ($14.03$ vs $14.89$\,mm).
Objective evaluation counts cover both optimization stages; both solvers
use the same convergence thresholds but their native step and
acceptance mechanisms.
Table~\ref{tab:unified_ablation_full} reports pose-optimization times under
concurrent GPU workloads. Objective evaluation counts measure calls to the
same pose-level objective evaluator for O1 and Full. Across other controls,
the cost of each call depends on the query configuration.

\end{supplementarytext}
\begin{table}[H]
\centering
\caption{Solver replacement under controlled sampling on KITTI \texttt{04}: O1 (Gauss--Newton, GN) versus Full (trust region, TR). Values are objective evaluations per pair averaged over 60 registrations per condition across three measured regions. Both solvers use the same initialization and convergence thresholds.}
\label{tab:unified_ablation_solver}
\small
\begin{tabular}{lrrr}
\toprule
\rowcolor{tableheader}
Condition & O1: GN & Full: TR & Reduction (\%) \\
\midrule
Resampling $q=50\%$ & 68.40 & 41.80 & 38.89 \\
Resampling $q=100\%$ & 70.80 & 43.60 & 38.42 \\
Density ratio $r=2$ & 72.20 & 44.80 & 37.95 \\
Density ratio $r=4$ & 74.60 & 46.60 & 37.53 \\
\bottomrule
\end{tabular}
\end{table}

\begin{supplementarytext}
\paragraph{Sensitivity to density disparity.}
Table~\ref{tab:unified_ablation_eth_pose} measures the increase in translation
error from balanced density ($r=1$) to severe density imbalance ($r=4$),
with disjoint surface sampling fixed at $q=100\%$.
Full achieves the lowest translation error in each regime ($12.40$\,mm and $22.70$\,mm)
and the smallest degradation under severe density disparity ($\Delta_{1\to 4} = +10.30$\,mm).
The uncoupled variants have larger increases (U1: $+12.36$\,mm, K0: $+13.52$\,mm).
Full improves on U1, and G1 improves on K0. Both geometry-matched comparisons
show that neighborhood coupling reduces sensitivity to uneven sampling.
Hard candidate selection (P4: $+17.00$\,mm) produces the largest error increase,
showing the benefit of continuous soft support under density imbalance.

\end{supplementarytext}
\begin{table}[H]
\centering
\caption{Translation error on successful registrations under fixed disjoint sampling ($q=100\%$) on KITTI \texttt{04}. Columns compare balanced density ($r=1$) and severe density imbalance ($r=4$). $\Delta_{1\to 4}$ reports the increase in translation error from $r=1$ to $r=4$. All errors are in millimeters.}
\label{tab:unified_ablation_eth_pose}
\small
\begin{tabular}{lrrr}
\toprule
\rowcolor{tableheader}
ID & Balanced ($r=1$) & Imbalance ($r=4$) & $\Delta_{1\to 4}$ (Density degradation) \\
\midrule
\rowcolor{tableours}
Full & 12.40 & 22.70 & +10.30 \\
G1 & 14.85 & 26.48 & +11.63 \\
G2 & 17.60 & 31.28 & +13.68 \\
K0 & 16.90 & 30.42 & +13.52 \\
U1 & 14.40 & 26.76 & +12.36 \\
P1 & 12.75 & 23.35 & +10.60 \\
P2 & 13.70 & 25.20 & +11.50 \\
P3 & 13.90 & 25.70 & +11.80 \\
P4 & 24.80 & 41.80 & +17.00 \\
D1 & 13.20 & 24.26 & +11.06 \\
D2 & 13.30 & 24.42 & +11.12 \\
O1 & 13.10 & 24.06 & +10.96 \\
O2 & 13.00 & 23.84 & +10.84 \\
\bottomrule
\end{tabular}
\end{table}

\begin{supplementarytext}
\section{Controlled Sampling Tests}
\label{app:sampling_tests}

This appendix gives the settings and full numerical results for
Figure~\ref{fig:sampling_tests}. We use measured regions from frames
\texttt{000030}, \texttt{000120}, and \texttt{000210} of KITTI sequence
\texttt{04}. Each region uses the same strict bounds in calibrated LiDAR
coordinates: $2<x<30$, $-18<y<-3$, and $-2<z<6$ meters. We split the
region at its median $x$ coordinate. For each of 20 repetitions, we
shuffle the measured indices separately within each half and construct
disjoint fixed and moving reservoirs. The seed is 20261012, combined
with the frame and repetition indices. No indices are duplicated within
a cloud. Each input contains 2,048 points.

The ground-truth moving-to-fixed transform is held constant: XYZ Euler
angles $(0.2,-0.3,0.5)^\circ$ and translation $(0.12,-0.06,0.04)$ meters.
Every registration starts from identity, with no added noise. The synthesized
XYZI files inverse-encode the $0.205^\circ$ KITTI elevation correction,
so the unchanged baseline readers recover the intended coordinates.

\paragraph{Resampling.}
The fixed cloud contains 1,024 indices per half. In the moving cloud,
$q\times1{,}024$ indices per half are replaced by indices from its disjoint
reservoir, rounded to the nearest integer. We evaluate the 13 nominal
levels $q=k/12$, $k=0,\ldots,12$. Thus $q=0$ shares all measured indices
and $q=1$ shares none. Table labels give nominal percentages; integer
rounding changes the realized percentage by at most $0.033$ percentage points.

\paragraph{Regional sampling imbalance.}
Both clouds use disjoint reservoirs. One draws points from the two halves
in proportions $(r,1)$ and the other in proportions $(1,r)$, while each
retains 2,048 points. We evaluate $r=1+0.25k$, $k=0,\ldots,12$, rounding
regional counts to integers. The denser half of the fixed cloud alternates
with repetition parity. The balanced pair at $r=1$ reuses exactly the
resampling pair at $q=1$.

\paragraph{Methods and evaluation.}
FP-CVO is evaluated with the finite-patch objective in
\eqref{eq:main_objective} and the trust-region solver in
Sec.~\ref{sec:main_optimizer}, using the KITTI configuration in
Table~\ref{tab:scene_configuration}.
Base patch geometry follows \eqref{eq:main_patch} with normal scale $s$ and
tangential scale $\tau_i$ from \eqref{eq:tangential_scale}.
The internal solve uses $\eta=0.1$ and eight updates, with an undamped
first step and damping $0.9$ thereafter. The same scale-dependent
parameter rules and two-stage bandwidth and temperature settings apply
across all resampling fractions and regional sampling ratios.

G-CVO-2 uses the released implementation with $0.25$\,m voxel-centroid filtering,
its native optimization solver, and an iteration limit of 10,000. P2P-ICP, point-to-plane ICP, GICP, and VGICP use
\texttt{small\_gicp} with $0.25$\,m downsampling, a 5\,m correspondence
threshold, 64 iterations, four threads, and rotation/translation stopping
tolerances of $0.1^\circ$ and 1\,mm. VGICP uses 1\,m target voxels.
Fast-VGICP uses the official CUDA implementation with $0.25$\,m approximate
voxel filtering, 1\,m target voxels, 20 covariance neighbors, plane
regularization, and the native LM defaults. The input clouds and initial
poses are identical across methods. Native preprocessing and parameter
policies are fixed across all sampling levels.

Rotation error is the geodesic angle of $R_{\rm gt}^{\top}\widehat R$;
translation error is $\|\widehat{\bm t}-\bm t_{\rm gt}\|_2$. We first
average the three region errors within each repetition, then report the
mean and sample standard deviation ($\mathrm{ddof}=1$) over the 20
repetition averages. All 10,500 finite pose estimates from 1,500 unique
input pairs and seven methods are included, retaining native stopping flags.
Best displayed means in the following tables are bold.
\end{supplementarytext}

\begingroup
\setlength{\intextsep}{2pt}
\captionsetup[table]{skip=3pt}
\subsection{Resampling Results}
\label{app:sampling_resampling}

\begin{table}[H]
\centering
\caption{Rotation error under controlled resampling, in degrees.}
\label{tab:sampling_resampling_rotation}
\scriptsize
\renewcommand{\arraystretch}{1.0}
\setlength{\tabcolsep}{2.5pt}
\begin{tabularx}{\textwidth}{r*{6}{G}Q}
\toprule
\rowcolor{tableheader}
\textbf{$q$ (\%)} & \textbf{P2P-ICP} & \textbf{Pt.-Plane ICP} & \textbf{GICP} & \textbf{VGICP} & \textbf{Fast-VGICP} & \textbf{G-CVO-2} & \cellcolor{tableours}\textbf{FP-CVO (Ours)} \\
\midrule
0.00 & $0.0381\pm0.0083$ & $0.0235\pm0.0063$ & $0.0157\pm0.0078$ & $0.0669\pm0.0336$ & $0.0832\pm0.0405$ & $0.0466\pm0.0113$ & $\mathbf{0.0020}\pm0.0012$ \\
8.33 & $0.0876\pm0.0204$ & $0.0850\pm0.0364$ & $0.0505\pm0.0259$ & $0.1328\pm0.0832$ & $0.1260\pm0.0563$ & $0.0588\pm0.0180$ & $\mathbf{0.0161}\pm0.0045$ \\
16.67 & $0.1136\pm0.0286$ & $0.1157\pm0.0390$ & $0.0923\pm0.0450$ & $0.1655\pm0.0681$ & $0.1471\pm0.0621$ & $0.0645\pm0.0179$ & $\mathbf{0.0225}\pm0.0060$ \\
25.00 & $0.1410\pm0.0475$ & $0.1540\pm0.0566$ & $0.1544\pm0.0861$ & $0.2061\pm0.1057$ & $0.2016\pm0.0920$ & $0.0740\pm0.0215$ & $\mathbf{0.0284}\pm0.0084$ \\
33.33 & $0.1710\pm0.0592$ & $0.1982\pm0.0742$ & $0.2027\pm0.1096$ & $0.2267\pm0.1399$ & $0.2625\pm0.1237$ & $0.0880\pm0.0218$ & $\mathbf{0.0368}\pm0.0106$ \\
41.67 & $0.2022\pm0.0588$ & $0.2383\pm0.0859$ & $0.2538\pm0.1551$ & $0.3052\pm0.1632$ & $0.3254\pm0.1345$ & $0.0937\pm0.0270$ & $\mathbf{0.0426}\pm0.0147$ \\
50.00 & $0.2421\pm0.0686$ & $0.2819\pm0.0947$ & $0.2481\pm0.1438$ & $0.2966\pm0.1138$ & $0.3548\pm0.1329$ & $0.1047\pm0.0338$ & $\mathbf{0.0513}\pm0.0167$ \\
58.33 & $0.2798\pm0.0843$ & $0.3423\pm0.1167$ & $0.3198\pm0.1285$ & $0.3883\pm0.1993$ & $0.3864\pm0.1888$ & $0.1184\pm0.0391$ & $\mathbf{0.0587}\pm0.0225$ \\
66.67 & $0.3121\pm0.0935$ & $0.3893\pm0.1462$ & $0.3423\pm0.2003$ & $0.4056\pm0.1804$ & $0.4016\pm0.1587$ & $0.1239\pm0.0342$ & $\mathbf{0.0651}\pm0.0207$ \\
75.00 & $0.3533\pm0.1072$ & $0.4273\pm0.1718$ & $0.3482\pm0.1426$ & $0.3972\pm0.1691$ & $0.4330\pm0.1565$ & $0.1266\pm0.0409$ & $\mathbf{0.0702}\pm0.0225$ \\
83.33 & $0.3843\pm0.1025$ & $0.4639\pm0.1709$ & $0.4003\pm0.1753$ & $0.4391\pm0.1410$ & $0.5069\pm0.1712$ & $0.1449\pm0.0357$ & $\mathbf{0.0821}\pm0.0245$ \\
91.67 & $0.4374\pm0.1118$ & $0.5208\pm0.1892$ & $0.4521\pm0.1613$ & $0.4899\pm0.1432$ & $0.5352\pm0.2175$ & $0.1578\pm0.0454$ & $\mathbf{0.0897}\pm0.0249$ \\
100.00 & $0.4907\pm0.1209$ & $0.5692\pm0.1901$ & $0.4748\pm0.2060$ & $0.5308\pm0.1504$ & $0.5021\pm0.1977$ & $0.1655\pm0.0490$ & $\mathbf{0.1007}\pm0.0263$ \\
\bottomrule
\end{tabularx}
\end{table}

\begin{table}[H]
\centering
\caption{Translation error under controlled resampling, in centimeters.}
\label{tab:sampling_resampling_translation}
\scriptsize
\renewcommand{\arraystretch}{1.0}
\setlength{\tabcolsep}{2.5pt}
\begin{tabularx}{\textwidth}{r*{6}{G}Q}
\toprule
\rowcolor{tableheader}
\textbf{$q$ (\%)} & \textbf{P2P-ICP} & \textbf{Pt.-Plane ICP} & \textbf{GICP} & \textbf{VGICP} & \textbf{Fast-VGICP} & \textbf{G-CVO-2} & \cellcolor{tableours}\textbf{FP-CVO (Ours)} \\
\midrule
0.00 & $1.28\pm0.13$ & $0.69\pm0.10$ & $0.44\pm0.15$ & $1.75\pm0.39$ & $2.17\pm0.61$ & $0.68\pm0.15$ & $\mathbf{0.04}\pm0.03$ \\
8.33 & $1.64\pm0.32$ & $1.31\pm0.44$ & $0.80\pm0.30$ & $2.96\pm1.16$ & $2.67\pm0.79$ & $0.80\pm0.24$ & $\mathbf{0.21}\pm0.05$ \\
16.67 & $1.86\pm0.35$ & $1.78\pm0.49$ & $1.24\pm0.44$ & $3.98\pm1.15$ & $3.35\pm0.89$ & $0.87\pm0.21$ & $\mathbf{0.28}\pm0.09$ \\
25.00 & $2.20\pm0.48$ & $2.15\pm0.64$ & $1.81\pm0.62$ & $4.56\pm1.98$ & $4.23\pm1.24$ & $1.08\pm0.19$ & $\mathbf{0.35}\pm0.09$ \\
33.33 & $2.44\pm0.65$ & $2.58\pm0.71$ & $2.28\pm0.79$ & $4.97\pm2.39$ & $4.61\pm1.41$ & $1.23\pm0.21$ & $\mathbf{0.40}\pm0.10$ \\
41.67 & $2.85\pm0.70$ & $3.03\pm0.96$ & $2.76\pm1.34$ & $6.09\pm2.51$ & $5.28\pm1.52$ & $1.25\pm0.29$ & $\mathbf{0.47}\pm0.11$ \\
50.00 & $3.28\pm0.88$ & $3.60\pm1.00$ & $2.69\pm0.96$ & $6.44\pm2.23$ & $5.45\pm1.38$ & $1.47\pm0.37$ & $\mathbf{0.59}\pm0.17$ \\
58.33 & $3.80\pm0.93$ & $4.31\pm1.06$ & $3.32\pm0.97$ & $7.32\pm3.08$ & $6.10\pm1.62$ & $1.62\pm0.42$ & $\mathbf{0.65}\pm0.21$ \\
66.67 & $4.38\pm1.04$ & $4.97\pm1.44$ & $3.65\pm1.56$ & $8.03\pm3.77$ & $6.45\pm1.68$ & $1.71\pm0.43$ & $\mathbf{0.81}\pm0.25$ \\
75.00 & $5.07\pm1.26$ & $5.54\pm1.53$ & $4.03\pm0.97$ & $7.21\pm2.55$ & $6.80\pm1.29$ & $1.81\pm0.63$ & $\mathbf{0.89}\pm0.37$ \\
83.33 & $5.57\pm1.31$ & $6.39\pm1.62$ & $4.58\pm1.23$ & $7.95\pm2.09$ & $7.33\pm1.61$ & $1.87\pm0.49$ & $\mathbf{1.07}\pm0.33$ \\
91.67 & $6.47\pm1.72$ & $7.13\pm2.08$ & $5.66\pm1.39$ & $9.29\pm2.97$ & $8.32\pm1.87$ & $2.10\pm0.55$ & $\mathbf{1.17}\pm0.33$ \\
100.00 & $7.55\pm1.83$ & $7.96\pm2.12$ & $5.98\pm1.54$ & $9.57\pm3.48$ & $8.11\pm2.02$ & $2.40\pm0.66$ & $\mathbf{1.24}\pm0.41$ \\
\bottomrule
\end{tabularx}
\end{table}
\subsection{Regional Sampling Imbalance Results}
\label{app:sampling_density}

\begin{table}[H]
\centering
\caption{Rotation error under regional sampling imbalance, in degrees.}
\label{tab:sampling_density_rotation}
\scriptsize
\renewcommand{\arraystretch}{1.0}
\setlength{\tabcolsep}{2.5pt}
\begin{tabularx}{\textwidth}{r*{6}{G}Q}
\toprule
\rowcolor{tableheader}
\textbf{$r$} & \textbf{P2P-ICP} & \textbf{Pt.-Plane ICP} & \textbf{GICP} & \textbf{VGICP} & \textbf{Fast-VGICP} & \textbf{G-CVO-2} & \cellcolor{tableours}\textbf{FP-CVO (Ours)} \\
\midrule
1.00 & $0.4907\pm0.1209$ & $0.5692\pm0.1901$ & $0.4748\pm0.2060$ & $0.5308\pm0.1504$ & $0.5021\pm0.1977$ & $0.1655\pm0.0490$ & $\mathbf{0.1007}\pm0.0263$ \\
1.25 & $0.5603\pm0.1506$ & $0.6127\pm0.2128$ & $0.5461\pm0.2264$ & $0.5395\pm0.2445$ & $0.4803\pm0.1742$ & $0.1683\pm0.0531$ & $\mathbf{0.1003}\pm0.0220$ \\
1.50 & $0.5543\pm0.2044$ & $0.5806\pm0.2209$ & $0.5348\pm0.3083$ & $0.5562\pm0.2230$ & $0.5092\pm0.1789$ & $0.1632\pm0.0491$ & $\mathbf{0.1037}\pm0.0278$ \\
1.75 & $0.6084\pm0.2240$ & $0.7015\pm0.2607$ & $0.5621\pm0.2852$ & $0.5928\pm0.2279$ & $0.5161\pm0.2468$ & $0.1769\pm0.0587$ & $\mathbf{0.1083}\pm0.0274$ \\
2.00 & $0.6125\pm0.2057$ & $0.6969\pm0.2547$ & $0.5386\pm0.2784$ & $0.5319\pm0.1756$ & $0.5789\pm0.2031$ & $0.1907\pm0.0725$ & $\mathbf{0.1141}\pm0.0299$ \\
2.25 & $0.6359\pm0.2243$ & $0.7145\pm0.2650$ & $0.5166\pm0.3121$ & $0.5764\pm0.1806$ & $0.5292\pm0.1560$ & $0.2017\pm0.0784$ & $\mathbf{0.1206}\pm0.0363$ \\
2.50 & $0.6719\pm0.2316$ & $0.7508\pm0.2775$ & $0.5608\pm0.2192$ & $0.5757\pm0.1265$ & $0.5963\pm0.2290$ & $0.2115\pm0.0775$ & $\mathbf{0.1303}\pm0.0419$ \\
2.75 & $0.6948\pm0.2355$ & $0.7762\pm0.2663$ & $0.5223\pm0.2179$ & $0.5658\pm0.1665$ & $0.5787\pm0.1939$ & $0.2153\pm0.0814$ & $\mathbf{0.1343}\pm0.0428$ \\
3.00 & $0.6963\pm0.2359$ & $0.7903\pm0.2972$ & $0.5415\pm0.2758$ & $0.5750\pm0.2332$ & $0.6539\pm0.2364$ & $0.2428\pm0.0882$ & $\mathbf{0.1356}\pm0.0442$ \\
3.25 & $0.7392\pm0.2792$ & $0.8423\pm0.3503$ & $0.6425\pm0.4092$ & $0.6445\pm0.2509$ & $0.6699\pm0.2146$ & $0.2525\pm0.0914$ & $\mathbf{0.1404}\pm0.0477$ \\
3.50 & $0.7527\pm0.3166$ & $0.8318\pm0.4246$ & $0.6451\pm0.4597$ & $0.6160\pm0.2322$ & $0.6229\pm0.2354$ & $0.2806\pm0.0881$ & $\mathbf{0.1520}\pm0.0534$ \\
3.75 & $0.7739\pm0.3355$ & $0.8144\pm0.4502$ & $0.5925\pm0.4399$ & $0.6585\pm0.2455$ & $0.6976\pm0.2618$ & $0.2765\pm0.0824$ & $\mathbf{0.1510}\pm0.0519$ \\
4.00 & $0.7464\pm0.3512$ & $0.8380\pm0.4801$ & $0.6271\pm0.4169$ & $0.6243\pm0.2385$ & $0.7332\pm0.2722$ & $0.2766\pm0.0793$ & $\mathbf{0.1527}\pm0.0494$ \\
\bottomrule
\end{tabularx}
\end{table}

\begin{table}[H]
\centering
\caption{Translation error under regional sampling imbalance, in centimeters.}
\label{tab:sampling_density_translation}
\scriptsize
\renewcommand{\arraystretch}{1.0}
\setlength{\tabcolsep}{2.5pt}
\begin{tabularx}{\textwidth}{r*{6}{G}Q}
\toprule
\rowcolor{tableheader}
\textbf{$r$} & \textbf{P2P-ICP} & \textbf{Pt.-Plane ICP} & \textbf{GICP} & \textbf{VGICP} & \textbf{Fast-VGICP} & \textbf{G-CVO-2} & \cellcolor{tableours}\textbf{FP-CVO (Ours)} \\
\midrule
1.00 & $7.55\pm1.83$ & $7.96\pm2.12$ & $5.98\pm1.54$ & $9.57\pm3.48$ & $8.11\pm2.02$ & $2.40\pm0.66$ & $\mathbf{1.24}\pm0.41$ \\
1.25 & $8.44\pm1.95$ & $8.31\pm2.22$ & $6.17\pm1.55$ & $9.36\pm2.95$ & $8.01\pm2.05$ & $2.43\pm0.83$ & $\mathbf{1.36}\pm0.40$ \\
1.50 & $8.56\pm2.18$ & $8.47\pm2.24$ & $6.07\pm2.27$ & $9.92\pm2.94$ & $8.70\pm2.29$ & $2.70\pm0.86$ & $\mathbf{1.44}\pm0.54$ \\
1.75 & $9.08\pm2.73$ & $9.65\pm2.68$ & $6.01\pm2.10$ & $10.31\pm3.17$ & $9.91\pm3.68$ & $3.03\pm0.84$ & $\mathbf{1.40}\pm0.52$ \\
2.00 & $9.51\pm2.90$ & $10.07\pm2.68$ & $6.31\pm2.32$ & $10.03\pm3.50$ & $10.73\pm2.86$ & $3.38\pm0.90$ & $\mathbf{1.51}\pm0.65$ \\
2.25 & $9.99\pm3.02$ & $10.59\pm2.60$ & $6.17\pm2.56$ & $10.99\pm3.64$ & $11.55\pm2.78$ & $3.66\pm1.00$ & $\mathbf{1.54}\pm0.62$ \\
2.50 & $10.77\pm3.03$ & $11.32\pm3.43$ & $6.14\pm1.65$ & $11.09\pm3.82$ & $12.73\pm2.83$ & $4.03\pm1.11$ & $\mathbf{1.70}\pm0.58$ \\
2.75 & $11.20\pm3.40$ & $11.27\pm2.66$ & $6.30\pm2.33$ & $11.70\pm4.47$ & $13.18\pm2.92$ & $4.37\pm1.25$ & $\mathbf{1.62}\pm0.67$ \\
3.00 & $11.22\pm3.80$ & $11.53\pm2.82$ & $6.50\pm3.00$ & $11.82\pm4.52$ & $14.86\pm3.22$ & $4.82\pm1.25$ & $\mathbf{1.64}\pm0.59$ \\
3.25 & $11.96\pm3.88$ & $12.07\pm3.09$ & $7.35\pm3.26$ & $13.39\pm6.11$ & $15.62\pm3.24$ & $5.21\pm1.39$ & $\mathbf{1.75}\pm0.59$ \\
3.50 & $12.71\pm4.20$ & $12.24\pm3.66$ & $7.97\pm4.00$ & $13.56\pm5.30$ & $16.35\pm3.81$ & $5.53\pm1.39$ & $\mathbf{1.99}\pm0.71$ \\
3.75 & $13.37\pm4.53$ & $12.28\pm3.84$ & $7.57\pm4.10$ & $12.16\pm5.19$ & $16.95\pm3.96$ & $5.77\pm1.45$ & $\mathbf{2.09}\pm0.81$ \\
4.00 & $13.80\pm4.85$ & $13.31\pm4.49$ & $7.94\pm3.57$ & $12.47\pm4.99$ & $17.39\pm4.14$ & $6.02\pm1.57$ & $\mathbf{2.27}\pm0.78$ \\
\bottomrule
\end{tabularx}
\end{table}
\endgroup

\clearpage
\begin{supplementarytext}
\section{Qualitative Map Comparisons}
\label{app:qualitative_maps}
\label{app:accumulated_maps}
These selected examples show accumulated maps from ground-truth, G-CVO-2,
and FP-CVO poses. Each comparison shares display points, camera, bounds,
acquisition-time colors, and exact crop regions. ETH3D display clouds come
from original depth images at the registered timestamps. Maps use composed
registration estimates without loop closure or refinement. The examples
emphasize recognizable structures with improved FP-CVO alignment.
Tables~\ref{tab:kitti_main}--\ref{tab:waymo_main} report full-dataset statistics.
\end{supplementarytext}

\begin{figure}[H]
  \centering
  \includegraphics[width=\textwidth]{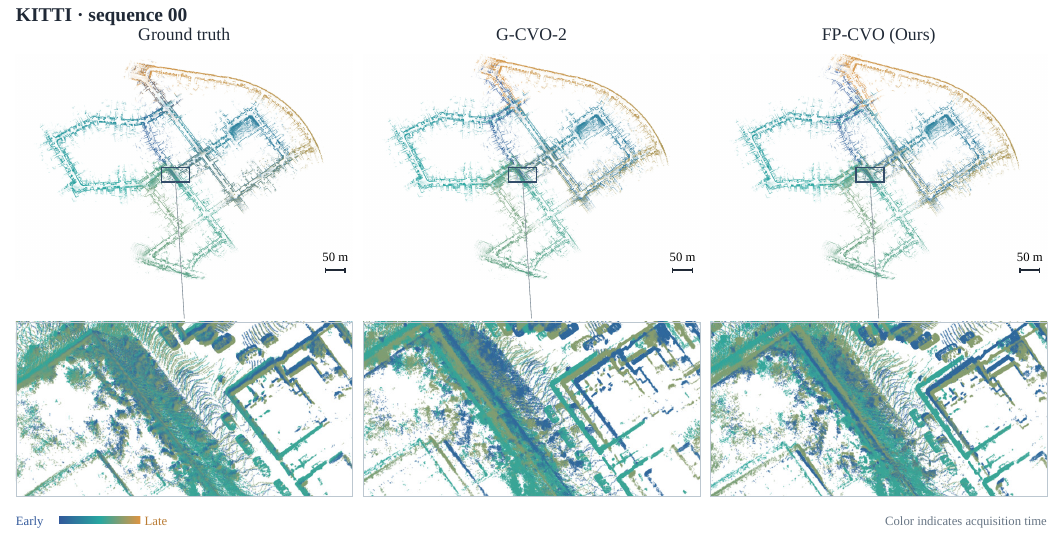}
  \caption{\textbf{KITTI sequence 00.} Accumulated maps and the marked building-edge region.}
  \label{fig:maps_kitti_00}
\end{figure}
\begin{figure}[H]
  \centering
  \includegraphics[width=\textwidth]{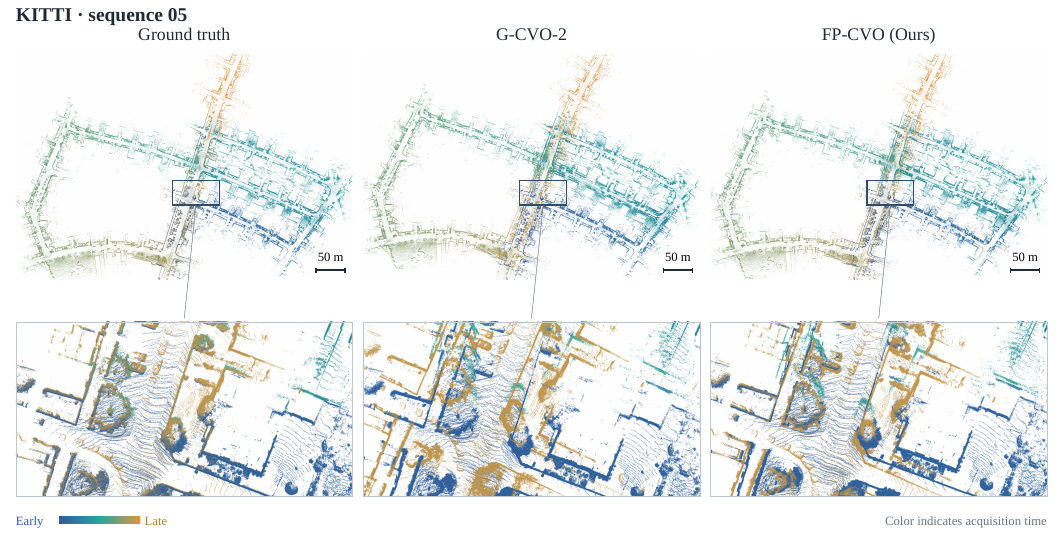}
  \caption{\textbf{KITTI sequence 05.} Repeated scans reveal offsets along roadside structures.}
  \label{fig:maps_kitti_05}
\end{figure}
\clearpage
\begin{figure}[H]
  \centering
  \includegraphics[width=\textwidth]{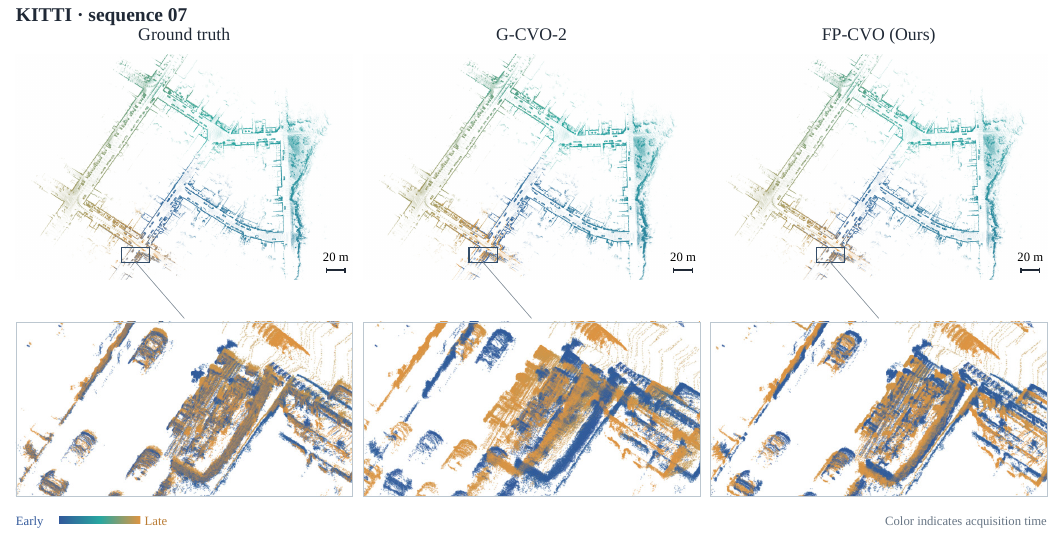}
  \caption{\textbf{KITTI sequence 07.} Repeated observations of building edges in the marked region.}
  \label{fig:maps_kitti_07}
\end{figure}
\begin{figure}[H]
  \centering
  \includegraphics[width=\textwidth]{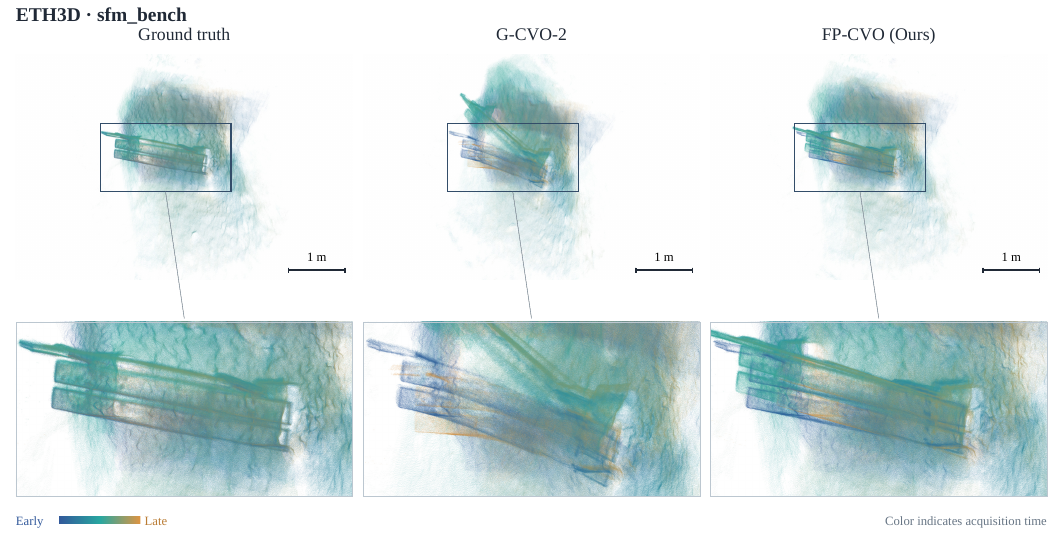}
  \caption{\textbf{ETH3D \texttt{sfm\_bench}.} Repeated observations of the bench and its surroundings.}
  \label{fig:maps_eth3d_bench}
\end{figure}
\clearpage
\begin{figure}[H]
  \centering
  \includegraphics[width=\textwidth]{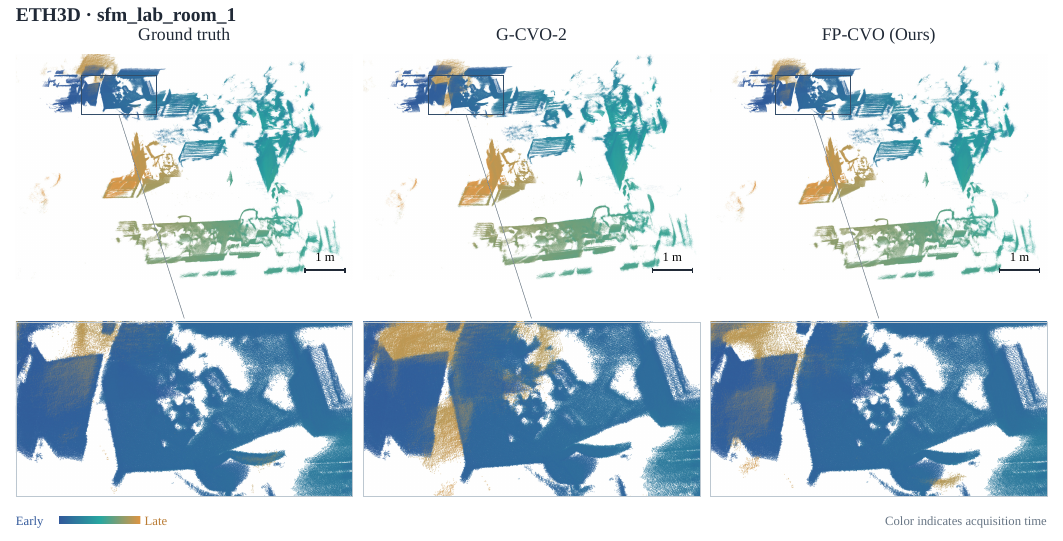}
  \caption{\textbf{ETH3D \texttt{sfm\_lab\_room\_1}.} Global room geometry and a local furniture region.}
  \label{fig:maps_eth3d_lab}
\end{figure}
\begin{figure}[H]
  \centering
  \includegraphics[width=\textwidth]{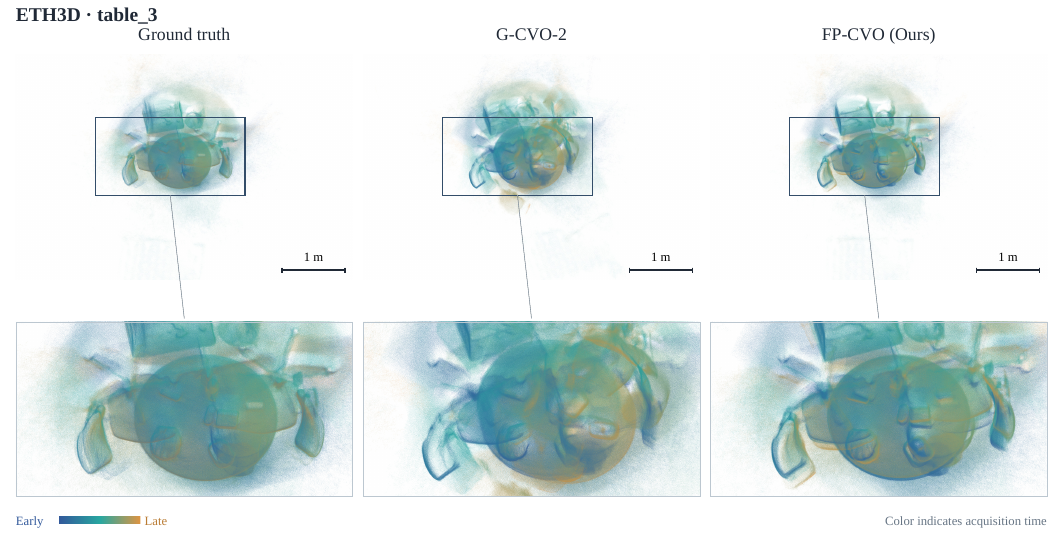}
  \caption{\textbf{ETH3D \texttt{table\_3}.} Repeated observations of a table and surrounding chairs.}
  \label{fig:maps_eth3d_table}
\end{figure}
\clearpage
\begin{figure}[H]
  \centering
  \includegraphics[width=\textwidth]{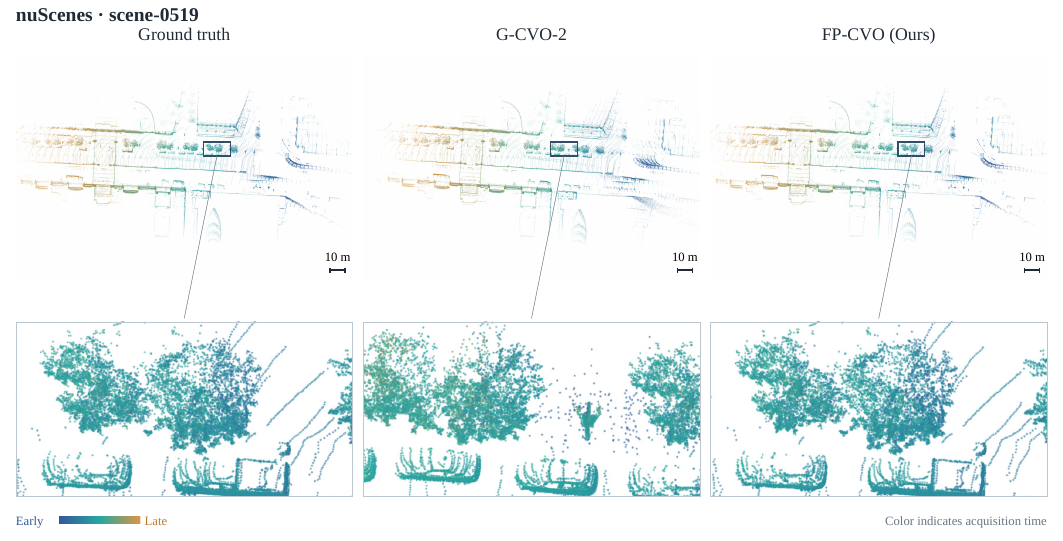}
  \caption{\textbf{nuScenes scene 0519.} Street geometry and the marked roadside region.}
  \label{fig:maps_nuscenes_0519}
\end{figure}
\begin{figure}[H]
  \centering
  \includegraphics[width=\textwidth]{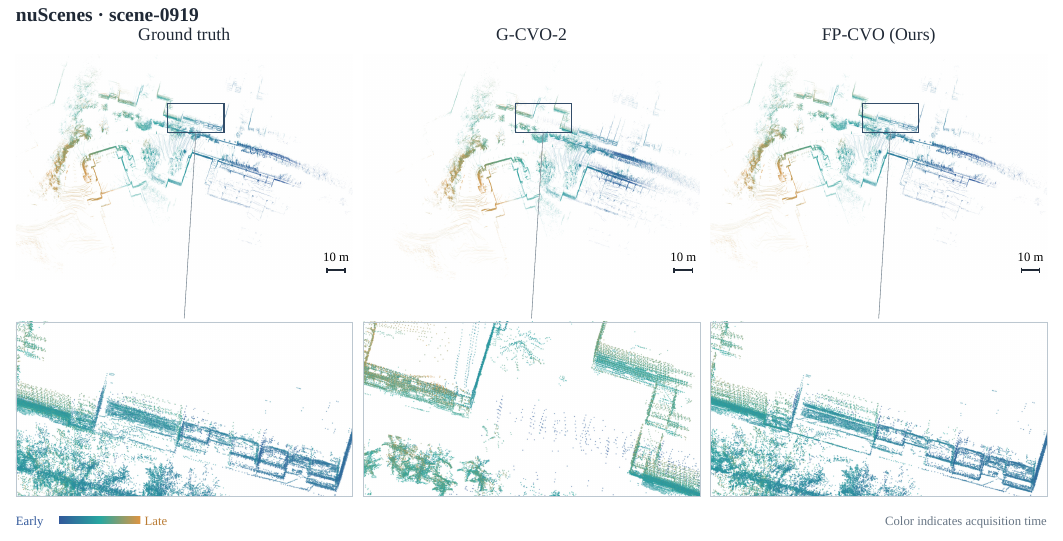}
  \caption{\textbf{nuScenes scene 0919.} Accumulated pose error changes the alignment of boundary structures.}
  \label{fig:maps_nuscenes_0919}
\end{figure}
\clearpage
\begin{figure}[H]
  \centering
  \includegraphics[width=\textwidth]{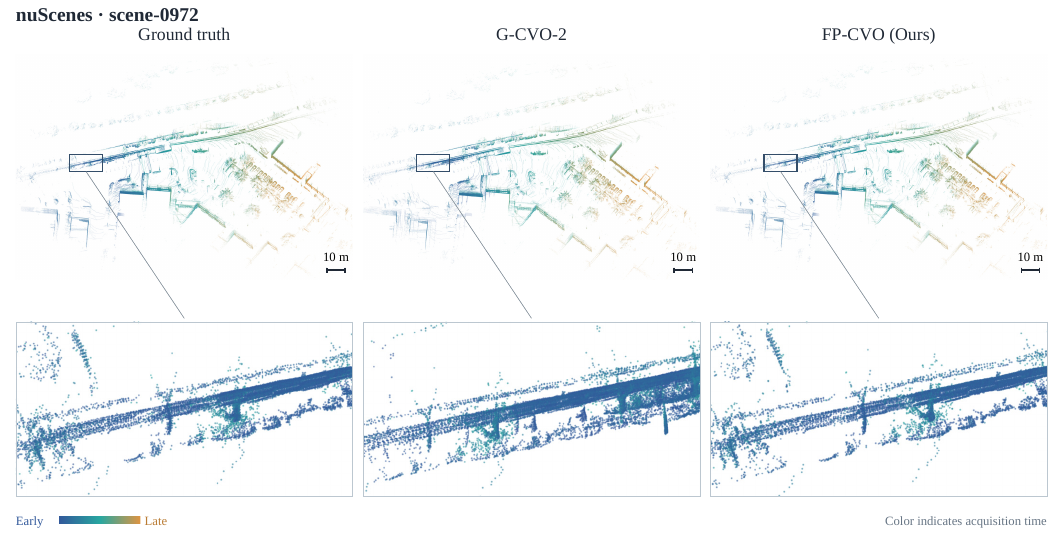}
  \caption{\textbf{nuScenes scene 0972.} Global street geometry and an enlarged linear boundary.}
  \label{fig:maps_nuscenes_0972}
\end{figure}
\begin{figure}[H]
  \centering
  \includegraphics[width=\textwidth]{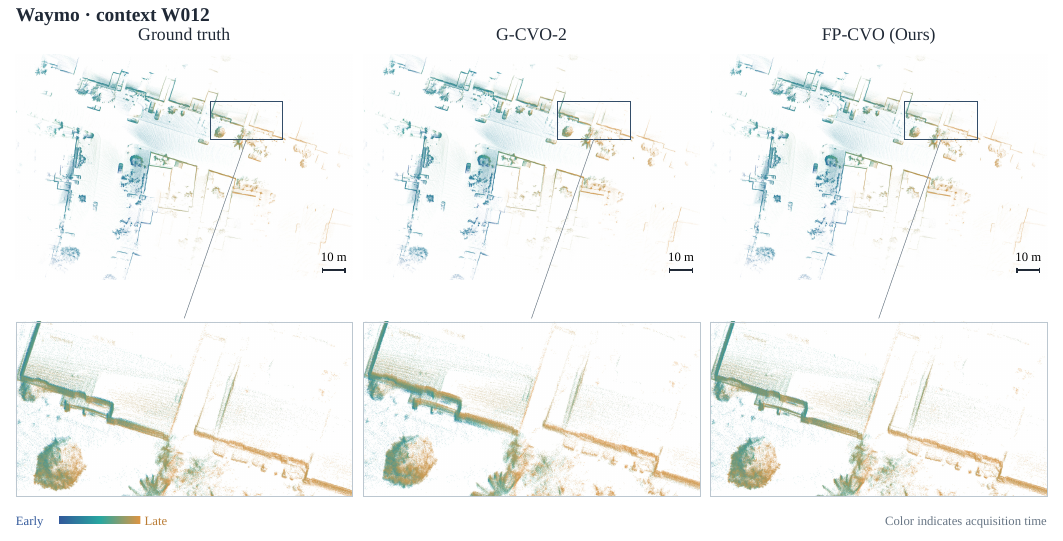}
  \caption{\textbf{Waymo context W012.} Repeated observations of building outlines and nearby structures.}
  \label{fig:maps_waymo_w012}
\end{figure}
\clearpage
\begin{figure}[H]
  \centering
  \includegraphics[width=\textwidth]{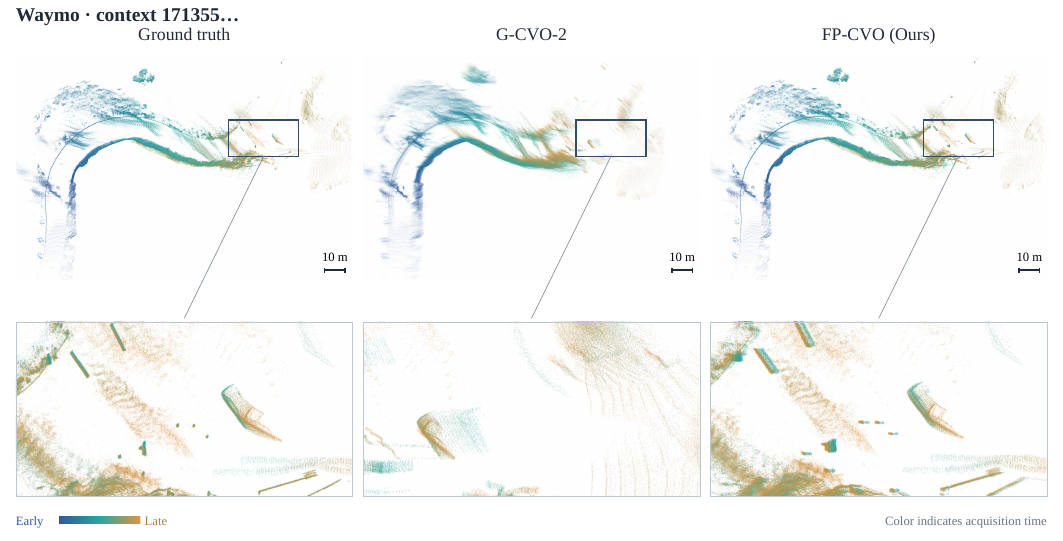}
  \caption{\textbf{Waymo context W085.} Curved road geometry and the marked roadside structures.}
  \label{fig:maps_waymo_w085}
\end{figure}
\begin{figure}[H]
  \centering
  \includegraphics[width=\textwidth]{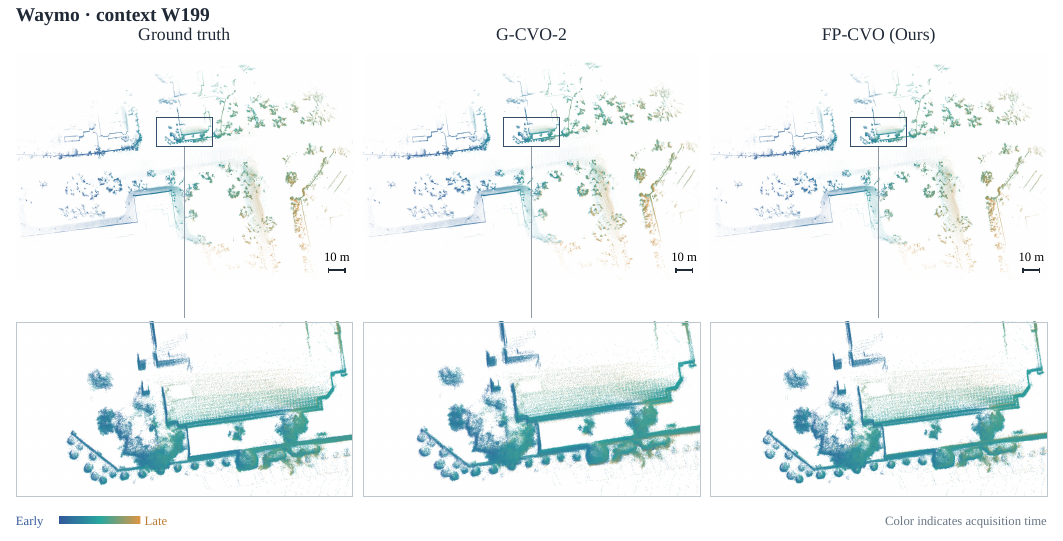}
  \caption{\textbf{Waymo context W199.} A building outline and its surrounding scene geometry.}
  \label{fig:maps_waymo_w199}
\end{figure}

\end{document}